\documentclass[]{fairmeta}
\microtypesetup{expansion=false}
\usepackage[utf8]{inputenc}
\usepackage{url,array,makecell,colortbl,amsfonts,amsmath,amssymb,mathtools}
\usepackage{pifont}
\newcommand{\cmark}{\ding{51}}
\newcommand{\xmark}{\ding{55}}
\usepackage{algorithm,algorithmic,newfloat,listings,paracol,titletoc,enumitem,chngcntr,tabularx}
\usepackage{float,caption,graphicx,hyperref}
\usepackage{svg}
\svgpath{{assets/}}

\DeclareCaptionStyle{ruled}{labelfont=normalfont,labelsep=colon,strut=off}
\floatstyle{ruled}\newfloat{listing}{tb}{lst}{}\floatname{listing}{Listing}

\title{ORIGIN-0: Embracing Action-Centric Physical AI Pretraining}

\author[]{ZYT AI Team}

\date{December 24,\,2026}
\metadata[Project Page]{\url{https://zyt-aim.github.io/ORIGIN-0}}
\abstract{While multimodal large language models (MLLMs) have unlocked the power of scaling and reshaped the digital world, the path toward physical intelligence remains fragmented across vision-language-action models, world-action models, action-conditioned world models, and visual-geometric foundation models. These models come and go, championed as the prevailing route by their proponents while simultaneously dismissed as a ``dead end'' by their critics. Beneath this turbulence lies a foundational question: what learning objective and model architecture possibly make Physical AI scalable? Just as language-centric next-token prediction underpins MLLMs, this research explores the same rationale for physical intelligence, i.e., \textit{action-centric} pretraining as the learning principle. Through self-supervised next-latent prediction over physical interaction sequences while decoding actions alone without pixel generation, a self-contained joint-embedding predictive objective unifies representation learning, world modeling, and policy pretraining, all in latent space and in service of action---the thing that ultimately matters. We term this new paradigm \textbf{Representation-Action-World (RAW)} learning. Realizing this principle demands a \textit{physics-native} architecture built for the physical world rather than constrained by the abstractions of Digital AI. We introduce \textbf{World Transformer (WoT)}, a foundational space--time--action backbone designed for native 4D modeling across arbitrary sensor configurations, equipped with ViT-free multimodal latent fusion towards scalable token processing, and adaptable to arbitrary-dimensional, variable-length action chunk generation for heterogeneous robotic embodiments. Together, they give rise to \textbf{ORIGIN-0}, the first physics-native foundation model pretrained in a truly end-to-end regime---learning vision-action representations \textit{entirely from scratch, in a single stage, without knowledge distillation}. Our end-to-end system is powered by a universal data protocol and processing pipeline, which unify 28,000 hours of driving, manipulation, navigation, and egocentric data for joint pretraining. At a compact 1B-parameter scale, ORIGIN-0 learns unified representations that transfer seamlessly across autonomous driving and embodied tasks. To our knowledge, it is the first end-to-end Joint-Embedding Predictive Architecture (JEPA) to achieve frontier performance across non-toy, multi-domain Physical AI benchmarks, establishing a shared System-1 foundation for diverse tasks and embodiments.}

\correspondence{\email{jacky.zhou@zyt.com}, \email{peiliang.li@zyt.com}}

\begin{document}
\maketitle
\section{Introduction}
\label{sec:introduction}

\begin{quote}
\emph{It is comparatively easy to make computers exhibit adult level performance on intelligence tests or playing checkers, and difficult or impossible to give them the skills of a one-year-old when it comes to perception and mobility.}
\begin{flushright}
--- Hans Moravec (1988), \emph{Mind Children}
\end{flushright}
\end{quote}

\definecolor{originblue}{HTML}{E5EFF5}

\begin{table*}[t]
    \centering
    \caption{%
        \textbf{Conceptual comparison of Physical AI paradigms.}
        Here, $v_t$ denotes visual observations, $\mathcal{I}_t$ denotes task instructions, $s_t$ and $a_t$ denote latent states and latent actions, and $u_t$ denotes physical control.
        Compared with Vision-Language-Action (VLA) models, World-Action Models (WAM), and existing action-conditioned Joint-Embedding Predictive Architectures (JEPA-AC), \textbf{Representation-Action-World (RAW)} learning is action-native and action-centric, which unifies representation learning, world modeling, and policy pretraining within a single pixel-free, from-scratch, end-to-end joint-embedding predictive objective---supporting training on action-free video data, direct System-1 policy execution across embodiments, and optional trajectory rollout.%
    }
    \label{tab:paradigm_comparison}
    \resizebox{\textwidth}{!}{%
    \setlength{\tabcolsep}{4pt}
    \renewcommand{\arraystretch}{1.25}
    \begin{tabular}{@{}l l c c c c c c c c c c@{}}
        \toprule
        \textbf{Paradigm} &
        \textbf{Core Formulation} &
        \shortstack{\textbf{Pixel-}\\\textbf{Free}} &
        \shortstack{\textbf{From}\\\textbf{Scratch}} &
        \shortstack{\textbf{Repr.}\\\textbf{Learning}} &
        \shortstack{\textbf{World}\\\textbf{Modeling}} &
        \shortstack{\textbf{Action-Cond.}\\\textbf{Dynamics}} &
        \shortstack{\textbf{Action-}\\\textbf{Native}} &
        \shortstack{\textbf{Action-Free}\\\textbf{Video}} &
        \shortstack{\textbf{Direct}\\\textbf{Policy}} &
        \shortstack{\textbf{Trajectory}\\\textbf{Rollout}} &
        \shortstack{\textbf{Cross-}\\\textbf{Embodiment}} \\
        \midrule
        VLA &
        $p(u_t \mid v_t, \mathcal{I}_t)$ &
        \cmark &
        \xmark &
        \xmark &
        \xmark &
        \xmark &
        \xmark &
        \xmark &
        \cmark &
        \xmark &
        Partial \\
        WAM &
        $p(v_{t+1}, u_t \mid v_t, \mathcal{I}_t)$ &
        \xmark &
        \xmark &
        \xmark &
        \cmark &
        \xmark &
        \xmark &
        \cmark &
        \cmark &
        \xmark &
        Partial \\
        JEPA-AC &
        $p(s_{t+1} \mid s_t, u_t)$ &
        \cmark &
        Partial &
        Partial &
        \cmark &
        \cmark &
        Partial &
        \xmark &
        \xmark &
        \cmark &
        \xmark \\
        \rowcolor{originblue}
        \textbf{RAW (Ours)} &
        \begin{tabular}[c]{@{}l@{}}$p(u_t \mid s_t, a_t)$\\$p(s_{t+1} \mid s_t, a_t)$\\$p(a_t \mid s_t)$\end{tabular} &
        \textbf{\cmark} &
        \textbf{\cmark} &
        \textbf{\cmark} &
        \textbf{\cmark} &
        \textbf{\cmark} &
        \textbf{\cmark} &
        \textbf{\cmark} &
        \textbf{\cmark} &
        \textbf{\cmark} &
        \textbf{\cmark} \\
        \bottomrule
    \end{tabular}%
    }
\end{table*}

Artificial intelligence has transformed how we create, communicate, and reason in the digital world, yet its promise extends far beyond generating the next digital token. A defining ambition of AI is to act in the physical world: to navigate through unfamiliar environments, manipulate objects with purpose, and ultimately relieve human beings from tedious, repetitive, and physically demanding work. Despite remarkable progress in multimodal large language models (MLLMs)~\citep{gpt4,kimik3,deepseekv4,qwen3}, the field continues to confront Moravec’s paradox~\citep{moravec}---tasks that demand extraordinary intellectual effort from humans can be tractable for AI, while behaviors that humans perform almost effortlessly remain difficult or require excessive reasoning capability for machines.
% A system may explain the mechanics of grasping in exquisite detail and still fail to pick up an unfamiliar object; the distance between describing the world and acting within it remains one of the central frontiers.

What, then, should serve as the foundation of Physical AI? The field currently offers a growing collection of answers: vision-language-action models (VLAs)~\citep{rt2,pi0,pi05,openvla}, world-action models (WAMs)~\citep{dreamzero,fastwam,vpp2}, and policies built upon visual or geometric representations~\citep{lda1b,lawam}. Embarrassingly, the debate over Physical AI’s technical route largely reduces to a choice of which open-source foundation model to inherit: VLAs build on vision-language models like Qwen-VL~\citep{qwen3}; WAMs adapt video generation models like Wan~\citep{wan}; and representation-driven approaches draw upon pretrained encoders like DINO~\citep{dinov1,dinov2,dinov3}, V-JEPA~\citep{vjepa1,vjepa2,vjepa21}, or VGGT~\citep{vggt}. These backbones offer powerful priors, but the best available starting point is rarely the right destination. For instance, VLAs inherit broad semantic knowledge to ground instructions, yet language-centric pretraining does not establish a learning objective for action-conditioned physical dynamics. Conversely, WAMs anticipate rich visual futures, but video generation objectives expend substantial capacity on appearance details irrelevant to action. Neither limitation invalidates these routes; rather, they expose a fundamental tension: \textbf{the objectives that drive success in a source domain do not necessarily yield a global optimum for action.} This tension sharpens in real-world Physical AI systems. Far from processing single-frame, single-view images at 256$\times$256 resolution, physical agents must contend with high-resolution, multi-view video streams (sometimes seven or more cameras) across varying frame rates, sensor layouts, and embodiments. Naive architectures tied to fixed camera configurations or specific action spaces severely limit the scope of cross-embodiment pretraining. Physical intelligence therefore demands more than attaching an action head to a repurposed backbone---it calls for a unified architecture that jointly organizes space, time, and action.

% The deeper question, however, is what that framework should learn. Exhaustively grounding every pixel and reproducing every visual detail is neither a practical prerequisite nor the ultimate purpose of embodied intelligence. A robot does not need a perfect digital replica of reality before it can act. It needs an internal representation that retains what matters for deciding, anticipating, and controlling. What we seek is therefore not merely a model that reconstructs the world, but a model that recognizes its actionable structure—a grounded “mind palace” in which an agent can organize experience, anticipate consequences, and determine its next move. The objective is not to reproduce everything the agent can see, but to learn what the agent needs in order to act.

Rather than delivering yet another solution on top of open-source foundation models, this work approaches Physical AI from a core premise: its foundation should be \textit{action-centric} in learning objective and \textit{physics-native} in architecture. Just as language-centric next-token prediction unified multimodal language modeling, we seek an analogous principle built around action and introduce \textbf{Representation-Action-World (RAW)} learning---a paradigm that unifies representation learning, world modeling, and policy pretraining to serve physical interaction natively. Our RAW paradigm factorizes observation--action sequences autoregressively and formulates its training objective as the joint optimization of latent action prediction, latent state prediction conditioned on latent actions, and physical action reconstruction from the learned latents. Through this continuous latent state--action prediction with explicit decoding reserved for actions alone, the essential capabilities of a physical agent---to perceive, predict, and plan---are driven to emerge completely without pixel generation or explicit supervision over geometric or semantic labels. See~\autoref{tab:paradigm_comparison} for a comparison between RAW and other paradigms. We instantiate the RAW principle with \textbf{World Transformer (WoT)}, a foundational space--time--action architecture tailored for Physical AI. WoT realizes native 4D modeling by compressing multimodal streams---spanning video, proprioception, and diverse instructions (e.g., language, navigation maps, and goal points)---into a fixed number of latent state tokens via ViT-free early fusion, confining spatiotemporal self-attention to the multimodal latent space and eliminating costly computation over raw inputs. Coupled with 3D-spatial and physical-time positional encodings that ground heterogeneous data into a unified coordinate system, and sequence packing that seamlessly accommodates arbitrary token lengths, image resolutions, and aspect ratios, WoT provides a scalable, unified backbone across embodiments and sensor configurations. On top of WoT, a generalist action interface unifies mobility and manipulation across heterogeneous action spaces of varying dimensionalities, execution frequencies, and action chunk lengths, removing the final architectural barrier to large-scale cross-domain pretraining.

% RAW specifies the learning principle; WoT provides the structure through which that principle can operate.

% RAW does not dismiss perception or world prediction in favor of a purely reactive policy. Its premise is the opposite: perception and prediction become more valuable when they are learned together with the behavior they support. Nor is its defining ambition simply to place a world-model loss beside a policy loss. It is to establish a common pretraining formulation in which the representation of the world, its predicted evolution, and the generation of actions are learned jointly, without requiring visual reconstruction as the organizing objective. This shifts the emphasis from building a world model and subsequently asking how to use it, toward learning a model of the world through the requirements of action.

The synergy of RAW and WoT culminates in \textbf{ORIGIN-0}, a physics-native foundation model pretrained in a truly end-to-end manner, i.e., learning representations for vision and action \textit{entirely from scratch, without knowledge distillation, and in a single stage}. Through a universal data protocol and processing pipeline, we curate about 28,000 hours of data---spanning driving, manipulation, navigation, and egocentric video---into a cross-domain pretraining corpus. Instead of constructing an isolated foundation for each domain, ORIGIN-0 utilizes heterogeneous data sources to learn a unified pretrained prior that transfers effectively across diverse Physical AI applications. Notably, with a compact footprint of merely 1B parameters, it achieves broad generalization across tasks, scenarios, and embodiments, validating the prospect of a shared foundation for forms of physical intelligence typically studied in isolation. For autonomous driving, ORIGIN-0 achieves outstanding performance on both open-loop and closed-loop benchmarks, securing an RFS score of $8.22$ on the Waymo WOD-E2E benchmark~\citep{wode2e} via open-loop finetuning and an average scene score of $85.2$ on the NVIDIA AlpaSim benchmark~\citep{alpasim, alpasim_challenge} in a zero-shot manner. For embodied manipulation, our model attains competitive success rates (SR) after post-training: $78.1\%$ SR on LIBERO-Plus~\citep{libero, liberoplus}, an average SR of $77.28\%$ across the clean and random settings of RoboTwin 2.0~\citep{robotwin}, and $23.72\%$ SR with an average score of $28.84$ on RoboDojo~\citep{robodojo}---matching the performance of GPT-6 Astra.

Our contributions are fourfold:

\begin{itemize}
  \item \textbf{An action-centric pretraining paradigm.} We introduce \textbf{Representation-Action-World (RAW)} pretraining, a unified self-supervised learning paradigm that integrates representation learning, world modeling, and policy pretraining into a joint latent state-action prediction objective, prioritizing physical interaction over pixel reconstruction and thus enabling perception and prediction to serve action generation from the very beginning of pretraining.
  
  \item \textbf{A physics-native architecture.} We propose \textbf{World Transformer (WoT)}, a space-time-action architecture designed for Physical AI. It enables native 4D modeling of multimodal streams (spanning vision, proprioception, and instruction) via ViT-free, spatiotemporal latent fusion, grounded by 3D-spatial and physical-time positional encodings to accommodate arbitrary sensor configurations and integrated with a generalist interface to adapt to heterogeneous action spaces.
  
  \item \textbf{An end-to-end foundation model for Physical AI.}  We develop \textbf{ORIGIN-0}, the first physics-native foundation model pretrained entirely from scratch for vision-action representations in a single stage without knowledge distillation. Using 28,000-hour heterogeneous data for pretraining based on an action-centric learning principle and a physics-native architecture, we show it possible to establish from scratch a transferable prior for autonomous driving and embodied intelligence without relying on any existing image, video, or vision-language foundation models.

  \item \textbf{Cross-domain generalization from a shared representation.} We demonstrate that the same pretrained representation of ORIGIN-0 effectively transfers across diverse physical tasks---including driving, manipulation, and navigation---achieving broad generalization across scenarios and embodiments with a compact 1B-parameter footprint. To our knowledge, ORIGIN-0 is the first end-to-end latent world model and Joint-Embedding Predictive Architecture (JEPA)~\citep{lecun} to achieve state-of-the-art performance on mainstream Physical AI benchmarks, rather than being confined to the toy problems that dominate existing literature.
\end{itemize}

The next frontier of Physical AI need not be defined solely by which Digital-AI model it inherits; it can instead be defined by the structure of physical experience and the purpose of intelligence within it. With RAW, WoT, and ORIGIN-0, we take the first step to advance a foundation built not to describe or reproduce the world, but to act within it.

\clearpage

% This template is a cleaned version of the ZYT (Zhuoyu Technology) technical report style.
% Replace this paragraph with the motivation of your report. Cite references with
% \verb|\citep{key}| or \verb|\citet{key}|~\citep{example2024placeholder}.

\section{Related Work}
\label{sec:related_work}

\subsection{Self-Supervised Representation Learning}
\label{sec:ssl}

A representation is defined as much by what it discards as by what it preserves. Traditional paradigms of self-supervised representation learning often isolate the objective of perception from the necessity of action. Static visual objectives, ranging from pixel-level generation~\citep{mae,aim} to contrastive alignment~\citep{clip,siglip,siglip2,simclr,simclrv2,mocov1,mocov2,mocov3} and self-distillation~\citep{byol,simsiam,dinov1,dinov2,dinov3,ijepa,vjepa1,vjepa2,vjepa21}, excel at learning semantics but operate on the assumption that visual features are a sufficient end in themselves. However, the requirements for Physical AI are fundamentally divergent: a visual distinction is only significant if it demands a corrective action. In other fields like MLLMs, recent works start to recognize that the objective governing the representation determines its ultimate utility. A striking precedent is found in Kimi K3~\citep{kimik3}, which replaces the standard reliance on pretrained SigLIP encoders~\citep{siglip,siglip2} with a vision backbone trained from scratch via next-token prediction of language modeling. By abandoning the crutch of external visual priors, Kimi K3 achieves more stable training and outstanding downstream performance.

Yet, bridging this gap in Physical AI remains a significant challenge. Latent action models~\citep{lapo,lapa,genie} have attempted to move beyond static vision by extracting latent transitions from video, but they merely treat latent actions as intermediate proxies to be later grounded in robot commands. LingBot-VA 2.0~\citep{lingbotva2} approaches our premise more closely by learning both vision and action rerpesentations; however, its reliance on a multistage pipeline—incorporating pixel reconstruction, distillation from frozen vision encoders, and a decoupled training regime—highlights a fragmentation in the current landscape.

In contrast, our approach posits that a foundation for Physical AI can be action-centric from its inception. Rather than refining existing foundation models or decomposing perception into disjoint supervised or self-supervised tasks, ORIGIN-0 adopts a unified representation-action-world paradigm, learning perception, world dynamics, and policy end-to-end within a single stage and entirely from scratch. In ORIGIN-0, action is not a downstream application of a visual representation; it is the fundamental objective that determines, from the very first gradient update, what is truly worth representing.

\subsection{World–Action Models}

Moving beyond VLA policies~\citep{rt2,pi0,pi05,openvla} that map observations directly to actions, world--action models (WAMs) weave dynamics prediction and action generation into a shared fabric. Early milestones~\citep{gr1,gr2} bridge video generative pretraining with joint future frame and action prediction, while diffusion-based frameworks such as UWM~\citep{uwm} and UVA~\citep{uva} couple video and action denoising within a unified transformer. More recently, a dominant wave has sought to inherit the rich priors of frontier video models by adapting web-scale pretrained video diffusion backbones (e.g., Wan~\citep{wan} and Cosmos-Predict~\citep{cosmospredict}) for action generation in embodied manipulation~\citep{vpp,vpp2,videopolicy,genieenvisioner,mimicvideo,cosmospolicy,dreamzero,xwam,internw0,PSF} and autonomous driving~\citep{drivelaw,gui,drivewam,simwam,drivevla}. Culminating this paradigm, OpenWAM~\citep{openwam} systematically modularizes the design space of WAM and distills recipes for what video-generative priors to inherit. Together, this lineage affirms a compelling premise that predictive world knowledge is a vital catalyst for transferable physical behavior.

Yet beneath this momentum lies a fundamental fault line: \textit{what} future is being predicted, and \textit{at what cost} its representation is forged. Although WAMs typically operate in compressed VAE latent spaces rather than raw pixels, their representations remain anchored to observation reconstruction, expending vast model capacity on appearance details largely orthogonal to action while incurring prohibitive iterative denoising latency. To reconcile generative video modeling with real-time execution, a growing body of work decouples training-time supervision from test-time generation~\citep{uwm,uva,fastwam,gigaworld}. Still, these models remain tethered to pretrained video generators and visual reconstruction objectives throughout training. Seeking to shed pixel decoding entirely, another frontier pivots toward latent-space prediction~\citep{dinowm,vjepa2,lda1b,lawam}. Even so, these approaches still rely on off-the-shelf visual representations, multi-stage distillation pipelines, or repurposed vision-language backbones. For instance, LDA-1B~\citep{lda1b} and LaWAM~\citep{lawam} internalize world modeling and policy learning within frozen DINO~\citep{dinov1, dinov2, dinov3} feature spaces, while also inheriting pretrained knowledge from vision-language models~\citep{qwen3}.

RAW shares the conviction that world and action must co-evolve, yet departs fundamentally in both the source and the role of its latent space. Unlike WAMs, RAW never optimizes an observation-reconstruction proxy or utilizes pretrained video models; unlike prior latent-dynamics policies, it neither borrows off-the-shelf vision backbones nor relies on cross-model distillation. Our distinction is foundational rather than operational: we do not merely prune video rendering at inference, but eradicate visual and geometric supervision throughout the entire lifecycle of pretraining so that every bit of representation exists in service of action.

\subsection{Latent World Models}

Long before the rise of large-scale video generation models, the pursuit of world modeling took root in compact latent spaces. In model-based reinforcement learning (RL), the landmark work of Ha and Schmidhuber~\citep{wm} and the subsequent Dreamer series~\citep{planet,dreamerv1,dreamerv2,dreamerv3,daydreamer,dreamerv4} demonstrated that agents could master complex behaviors by imagining trajectories within a learned state space, but they rely on pixel reconstruction to prevent trivial representations. To sever this reconstructive anchor, MuZero~\citep{muzero} and TD-MPC~\citep{tdmpc,tdmpc2} shaped latent spaces purely through reward and value prediction. However, these RL-oriented formulations remained largely bound to dense reward supervision or narrow, single-domain environments, leaving open the question of how to scale reconstruction-free world modeling across the open physical world.

The blueprint of Joint-Embedding Predictive Architecture (JEPA)~\citep{lecun} advocates predicting in abstract representation space, which is instantiated for images in I-JEPA~\citep{ijepa} and scaled to internet-scale video in the V-JEPA family~\citep{vjepa1,vjepa2,vjepa21}. To bridge passive visual representations and active physical control, some works~\citep{dinowm,vjepa2,robojepa} train action-conditioned latent predictors atop frozen encoders~\citep{dinov1,dinov2,dinov3,vjepa1,vjepa2,vjepa21}. Such two-stage decoupling fails to shape perception through physical interaction, yet end-to-end learning of representations and dynamics without pixel reconstruction remains plagued by training instability and representation collapse. In fact, the quest to prevent trivial solutions in latent-space prediction dates back to the early 1990s, emerging with pioneering works such as information maximization~\citep{becker} and predictability maximization~\citep{pmax,pmin}. Three decades later, BYOL~\citep{byol} and SimSiam~\citep{simsiam} scaled non-contrastive self-supervised learning via anti-collapse heuristics like momentum encoders, stop-gradient operations, and asymmetric architectures, followed by representation learning with explicit regularizers (e.g., Barlow Twins~\citep{barlowtwins}, VICReg~\citep{vicreg}, and SIGReg~\citep{lejepa}) that build on insights from the 1990s. Even so, end-to-end latent world models armed with stabilization tricks~\citep{lewm,pldm} formulate dynamics solely as action-conditioned state transitions, introducing two fundamental limitations. Because transition modeling requires explicit action modalities, these models are confined to action-annotated trajectories and cannot leverage web-scale, action-free video corpora for pretraining. Moreover, lacking an internalized System-1 policy, they must resort to costly test-time trajectory search to emit actions, remaining restricted to toy problems and simplified benchmarks where planning costs are defined by goal images---an unrealistic setting in most real-world applications.

RAW converges with the self-predictive ethos of latent world models, yet resolves their enduring separation between representation, dynamics, and policy. Unlike Dreamer~\citep{planet,dreamerv1,dreamerv2,dreamerv3,daydreamer,dreamerv4}, RAW requires no observation decoder; unlike TD-MPC~\citep{tdmpc,tdmpc2}, it demands no reward supervision; and unlike DINO-WM~\citep{dinowm}, V-JEPA~2-AC~\citep{vjepa2}, or RoboJEPA~\citep{robojepa}, it refuses to build dynamics on top of a frozen, action-agnostic visual encoder. While end-to-end latent world models like LeWM~\citep{lewm} treat actions merely as conditioning inputs for forward rollouts and rely on test-time search for control, RAW elevates action to the centerpiece of self-supervision: by autoregressively predicting both future latent states and latent actions while reserving explicit decoding solely for physical actions, RAW naturally anchors the latent space against collapse and internalizes perception, world modeling, and policy learning within a unified objective. The formulation of unified latents for states and actions also unlocks pretraining on both action-grounded and action-free data sequences, while neither reconstructing pixels nor necessitating test-time trajectory search. Coupled with WoT, which transcends the single-view, single-frame ViT backbones of current JEPAs through ViT-free multimodal fusion and native 4D space--time--action modeling, this paradigm scales from tiny models and simplified domains to billion-scale parameters and diverse Physical AI applications in ORIGIN-0—a foundation model trained entirely from scratch, in a single stage, and without knowledge distillation. 

\section{Action-Centric Objective: RAW Learning in Latent Space}
\label{sec:problem}

\begin{figure*}[t]
    \centering
    \includegraphics[width=\textwidth]{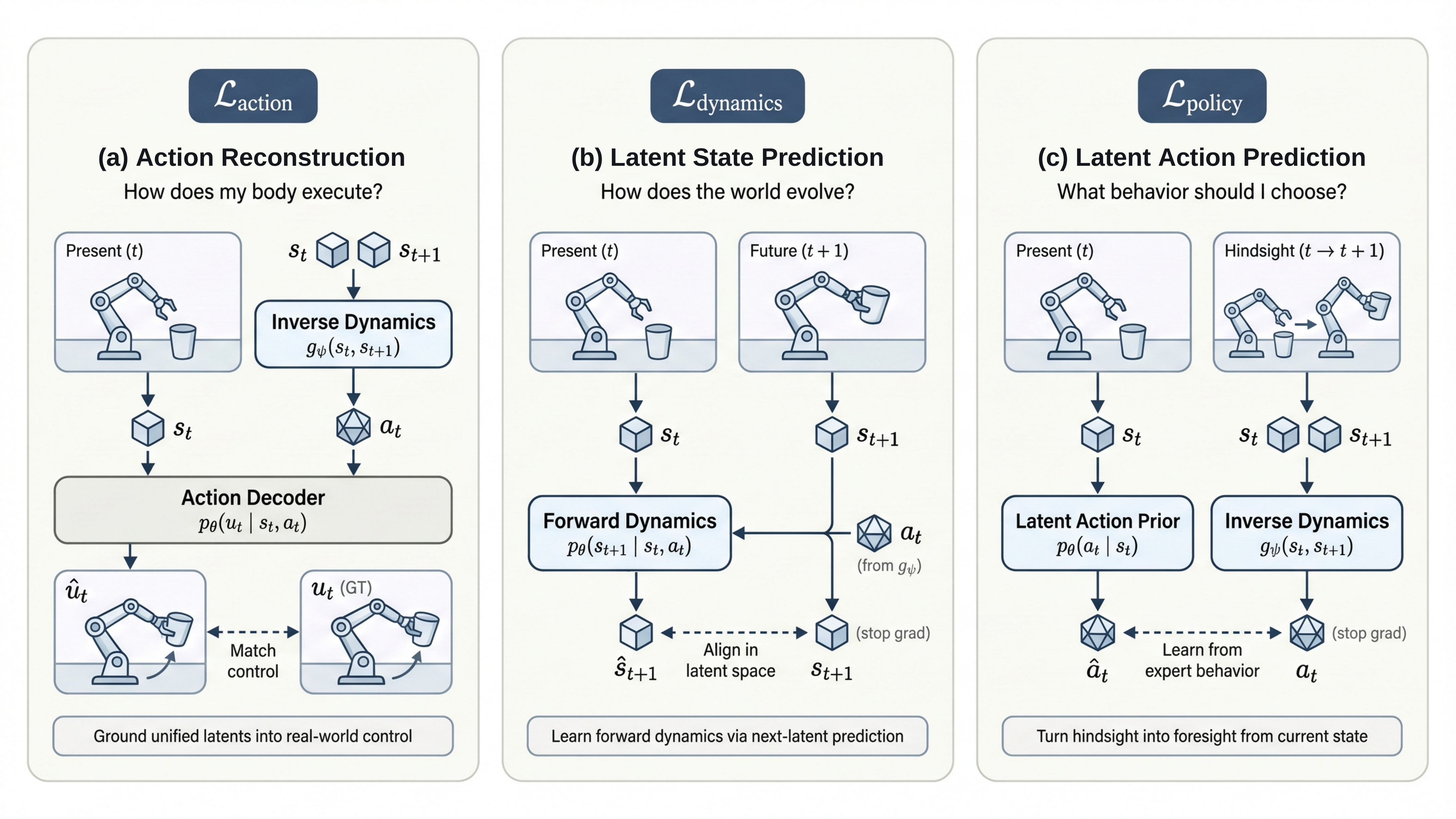}
    \caption{\textbf{Intuitive breakdown of the RAW training objective.}
    (a) \textbf{Action Reconstruction ($\mathcal{L}_{\mathrm{action}}$):} Conditioned on the current latent state $\mathbf{s}_t$ and the posterior latent action $\mathbf{a}_t = g_\psi(\mathbf{s}_t, \mathbf{s}_{t+1})$, the action decoder grounds unified latent representations into executable physical control $\hat{\mathbf{u}}_t$ matched against ground-truth actions $\mathbf{u}_t$.
    (b) \textbf{Latent State Prediction ($\mathcal{L}_{\mathrm{dynamics}}$):} Given $\mathbf{s}_t$ and the posterior latent action $\mathbf{a}_t$ from $g_\psi$, the forward dynamics module predicts the next latent state $\hat{\mathbf{s}}_{t+1}$ and aligns it with the stop-gradient target $\mathbf{s}_{t+1}$ purely in latent space.
    (c) \textbf{Latent Action Prediction ($\mathcal{L}_{\mathrm{policy}}$):} The latent action prior learns to predict $\hat{\mathbf{a}}_t$ from $\mathbf{s}_t$ alone, distilling hindsight behavior extracted by the inverse dynamics encoder (stop-gradient $\mathbf{a}_t$) into deployable foresight.
    Crucially, while $\mathcal{L}_{\mathrm{action}}$ is supervised only on action-labeled trajectories, both $\mathcal{L}_{\mathrm{dynamics}}$ and $\mathcal{L}_{\mathrm{policy}}$ scale across all physical interaction corpora—including large-scale action-free videos. RAW also supports learning from failure experience by disabling $\mathcal{L}_{\mathrm{policy}}$ while leveraging the remaining terms to ground the inverse dynamics and anticipate the outcomes of negative behavior.}
    \label{fig:raw_objectives}
\end{figure*}

\paragraph{Problem Formulation.} Let $\mathbf{x}_t=(\mathbf{v}_t, \mathbf{p}_t, \mathcal{I}_t)$ and $\mathbf{u}_t$ denote the observation and physical action chunk at time $t$, respectively, where $\mathbf{v}_t$ represents visual input, $\mathbf{p}_t$ denotes proprioceptive states, and $\mathcal{I}_t$ refers to task instruction. For a physical interaction trajectory $(\mathbf{x}_0, \mathbf{u}_0, \mathbf{x}_1, \mathbf{u}_1, \dots, \mathbf{x}_{T-1}, \mathbf{u}_{T-1}, \mathbf{x}_T)$, the joint distribution admits the following autoregressive factorization by the chain rule:
\begin{equation}\label{eq:ar}
p\bigl(\mathbf{x}_{1:T},\, \mathbf{u}_{0:T-1} \mid \mathbf{x}_0\bigr) = \prod_{t=0}^{T-1} p\bigl(\mathbf{x}_{t+1},\, \mathbf{u}_{t} \mid \mathbf{x}_{0:t},\, \mathbf{u}_{0:t-1}\bigr).
\end{equation}
To mitigate causal confusion induced by past actions~\citep{causal, copycat}, we define a restricted autoregressive model $\widetilde p(\mathbf{x}_{1:T},\, \mathbf{u}_{0:T-1} \mid \mathbf{x}_0) = \prod_{t=0}^{T-1} p(\mathbf{x}_{t+1},\, \mathbf{u}_{t} \mid \mathbf{x}_{0:t})$ that limits the conditioning context to observation history alone, which is under the modeling assumption of $(\mathbf{x}_{t+1},\mathbf{u}_t) \perp \mathbf{u}_{0:t-1} \mid \mathbf{x}_{0:t}$. Directly modeling the joint distribution over raw observations and physical actions is computationally expensive due to the high dimensionality of visual observations. Instead, we introduce an action-centric latent-space objective that jointly models physical action generation and latent state transitions. This formulation bypasses pixel-level observation reconstruction, enabling all modeling and learning to be born for action---the thing that matters most in physical interaction.

\paragraph{Latent Representation.} We introduce an observation encoder $f_\phi$ that maps observation histories into a latent state space $\mathcal{S}$, yielding $\mathbf{s}_t = f_\phi(\mathbf{x}_{0:t})$ and $\mathbf{s}_{t+1} = f_\phi(\mathbf{x}_{0:t+1})$.
Here, $\mathbf{s}_t$ represents the current latent state and $\mathbf{s}_{t+1}$ denotes the target latent state obtained by incorporating the next observation. We further introduce a latent action $\mathbf{a}_t \in \mathcal{A}$ to represent the abstract action underlying the interaction at time $t$. Given these latent representations, our objective is to model $p_\theta(\mathbf{u}_t,\, \mathbf{s}_{t+1} \mid \mathbf{s}_t)$, the conditional joint distribution of physical actions and latent state transitions, as a surrogate for the exact likelihood $p(\mathbf{x}_{t+1},\, \mathbf{u}_{t} \mid \mathbf{x}_{0:t})$.

\paragraph{Generative Model.} Conditioned on the current latent state $\mathbf{s}_t$,
we formulate the generative factorization as
\begin{equation}
\begin{aligned}
  p_{\theta}\bigl(\mathbf{u}_t,\, \mathbf{s}_{t+1},\, \mathbf{a}_t \mid \mathbf{s}_{t}\bigr)
  &= \underbrace{p_{\theta}\bigl(\mathbf{a}_t \mid \mathbf{s}_t\bigr)}_{\text{Latent Action Predictor}}
  \, \underbrace{p_{\theta}\bigl(\mathbf{u}_t \mid \mathbf{s}_t,\, \mathbf{a}_t\bigr)}_{\text{Action Decoder}}
  \, \underbrace{p_{\theta}\bigl(\mathbf{s}_{t+1} \mid \mathbf{s}_t,\, \mathbf{a}_t\bigr)}_{\text{Forward Dynamics Predictor}}.
\label{eq:generative_model}
\end{aligned}
\end{equation}
Here, $p_\theta(\mathbf{a}_t\mid\mathbf{s}_t)$ is a latent action prior that predicts abstract actions from the current state, $p_\theta(\mathbf{u}_t\mid\mathbf{s}_t,\mathbf{a}_t)$ is an action decoder that translates latent actions into physical action chunks, and $p_\theta(\mathbf{s}_{t+1} \mid\mathbf{s}_t,\, \mathbf{a}_t)$ is a forward latent dynamics model that predicts the next latent state conditioned on the current state and latent action. This factorization implicitly assumes that the latent action serves as a shared abstract control variable underlying both physical action generation and latent state evolution.

% Marginalizing the latent action yields the joint conditional likelihood:
% \begin{equation}
% p_\theta\bigl(\mathbf{u}_t,\, \mathbf{s}_{t+1} \mid \mathbf{s}_t\bigr) =
% \int
% p_\theta\bigl(\mathbf{a}_t \mid \mathbf{s}_t\bigr)
% \, p_\theta\bigl(\mathbf{u}_t \mid \mathbf{s}_t,\, \mathbf{a}_t\bigr)
% \, p_\theta\bigl(\mathbf{s}_{t+1} \mid \mathbf{s}_t,\, \mathbf{a}_t\bigr)
% \, d\mathbf{a}_t.
% \label{eq:marginal_likelihood}
% \end{equation}

\paragraph{Inference Model.} Marginalizing out the latent action in $p_\theta(\mathbf{u}_t,\, \mathbf{s}_{t+1},\, \mathbf{a}_t \mid \mathbf{s}_t)$ requires integrating over it, which is generally intractable. To approximate the posterior distribution of latent actions from observed state transitions, we introduce an inverse
dynamics encoder in latent space:
\begin{align}
q_\psi\bigl(\mathbf{a}_t \mid \mathbf{s}_t,\, \mathbf{s}_{t+1}\bigr),
\label{eq:inverse-dynamics}
\end{align}
which infers the posterior latent action from the current and target latent states.

\paragraph{Variational Objective.} Introducing the variational distribution $q_\psi(\mathbf{a}_t \mid \mathbf{s}_t,\, \mathbf{s}_{t+1})$ into the marginal likelihood $p_\theta(\mathbf{u}_t,\, \mathbf{s}_{t+1} \mid \mathbf{s}_t)$ and applying Jensen's inequality, we derive the following upper bound:
\begin{equation}\label{eq:variational-bound}
\begin{aligned}
  -\log p_{\theta}\bigl(\mathbf{u}_{t},\, \mathbf{s}_{t+1} \mid \mathbf{s}_{t}\bigr)
  \;&\leq\; \underbrace{\mathbb{E}_{q_\psi}\Bigl[-\log p_{\theta}\bigl(\mathbf{u}_t \mid \mathbf{s}_t,\, \mathbf{a}_t\bigr)\Bigr]}_{\text{Action Reconstruction (} \mathcal{L}_{\mathrm{action}}\text{)}} \\
  &\quad +\, \underbrace{\mathbb{E}_{q_\psi}\Bigl[-\log p_{\theta}\bigl(\mathbf{s}_{t+1} \mid \mathbf{s}_t,\, \mathbf{a}_t \bigr) \Bigr]}_{\text{Latent State Prediction (}\mathcal{L}_{\mathrm{dynamics}}\text{)}} \\
  &\quad +\, \underbrace{D_{\mathrm{KL}}\bigl( q_{\psi}(\mathbf{a}_t \mid \mathbf{s}_t,\, \mathbf{s}_{t+1}) \,\|\, p_{\theta}(\mathbf{a}_t \mid \mathbf{s}_t) \bigr)}_{\text{Latent Action Prediction (}\mathcal{L}_{\mathrm{policy}}\text{)}}.
\end{aligned}
\end{equation}
With this upper bound, we arrive at our RAW pretraining objective:
\begin{equation}\label{eq:training-objective}
  \mathcal{L}_{\mathrm{RAW}} = \mathcal{L}_{\mathrm{action}} + \mathcal{L}_{\mathrm{dynamics}} + \mathcal{L}_{\mathrm{policy}}.
\end{equation}
An intuitive breakdown of the RAW training objective is demonstrated in~\autoref{fig:raw_objectives}. This objective establishes a unified learning paradigm for physical agents: \begin{itemize}
\item \textbf{Action Reconstruction.} Given the current latent state $\mathbf{s}_t$ and the posterior latent action $\mathbf{a}_t$ inferred by the inverse dynamics encoder, the action decoder reconstructs the corresponding physical action chunk $\mathbf{u}_t$. This term grounds latent representations in physical interaction and encourages latent states and actions to capture information relevant to actual control.

\item \textbf{Latent State Prediction.} The forward dynamics model predicts the target latent state $\mathbf{s}_{t+1}$ from the current state and the posterior latent action. By predicting in latent space rather than pixel space, the model learns the evolution of the environment without explicitly generating future observations. This term enables action-conditioned latent world modeling that shapes representation learning via self-supervision and supports latent-space imagination for optional test-time planning.

\item \textbf{Latent Action Prediction.} The latent action predictor distills the posterior latent actions inferred from observed state transitions into a prior that predicts latent actions using only the current latent state, enabling direct prediction of latent actions at inference time. Consequently, future observations and the inverse dynamics encoder are required only during training, but not during test-time action generation.

\end{itemize}
These terms jointly optimize the model to perceive, predict, and plan in a unified latent space, driving the model towards learning action-centric representations in a self-supervised manner. Our RAW objective also supports co-training on action-free videos by disabling the action reconstruction term, as well as on data with suboptimal actions by disabling latent action prediction while still learning from forward latent dynamics and physical action grounding.

\paragraph{Practical Implementation.} In practice, we parameterize both $p_{\theta}(\mathbf{s}_{t+1} \mid \mathbf{s}_{t},\, \mathbf{a}_t)$ and $p_{\theta}(\mathbf{a}_t \mid \mathbf{s}_{t})$ as diagonal Gaussians and use deterministic encoders $f_\phi$ and $g_\psi$ to produce point estimates for latent state and action representations, i.e., $\mathbf{s}_t = f_\phi(\mathbf{x}_{0:t})$ and $\mathbf{a}_t = g_\psi(\mathbf{s}_{t},\, \mathbf{s}_{t+1})$. Consequently, Gaussian negative log-likelihoods are used as point-target surrogate objectives for the latent prediction losses. To pursue precise continuous control, we implement the action reconstruction objective with an $x$-prediction flow-matching surrogate~\citep{flow, jit}. All modules, including the observation encoder, inverse dynamics encoder, forward dynamics predictor, latent action predictor, and action decoder, are jointly trained from scratch in an end-to-end manner. To stabilize the training of latent-space prediction, we follow SimSiam~\citep{simsiam} and apply the stop-gradient operation to prevent the latent state prediction and latent action prediction losses from updating their respective target representations. This strategy turns the two losses into $-\log p_{\theta}(\operatorname{sg}(\mathbf{s}_{t+1}) \mid \mathbf{s}_t,\, \mathbf{a}_t)$ and $-\log p_{\theta}(\operatorname{sg}(\mathbf{a}_{t}) \mid \mathbf{s}_t)$, respectively, where $\operatorname{sg}(\cdot)$ denotes the stop-gradient operator. Such a simple operation introduces no extra cost during training. Meanwhile, the action reconstruction loss retains gradients through the latent states and actions, allowing physical action supervision to shape the observation and inverse dynamics encoders. Together, they prevent representation collapse empirically, without requiring expensive training tricks (e.g., EMA-based target networks~\citep{byol}) or additional regularization objectives (e.g., SIGReg~\citep{lejepa}) that require hyperparameter tuning. In fact, we note that regularizers like SIGReg have no advantage on downstream performance at all compared with the simplest gradient detachment, which may require more research effort in the future.

\paragraph{Test-Time Generation.} After training, the model supports two inference modes. For single-chunk action generation, the model first computes $\mathbf{s}_t=f_\phi(\mathbf{x}_{0:t})$ given the observation history, followed by predicting a latent action prior $\hat{\mathbf{a}}_t \sim p_\theta(\mathbf{a}_t\mid\mathbf{s}_t)$ and decoding its corresponding physical action chunk $\hat{\mathbf{u}}_t \sim p_\theta(\mathbf{u}_t\mid
\mathbf{s}_t,\hat{\mathbf{a}}_t)$. Thus, single-chunk action generation activates only the observation encoder, latent action predictor, and action decoder, without requiring future observations, the inverse dynamics encoder, or the forward dynamics predictor. On the other hand, the learned forward dynamics model enables latent-space imagination via iterative latent action prediction $\hat{\mathbf{a}}_{t+k} \sim p_\theta(\mathbf{a}_{t+k} \mid\hat{\mathbf{s}}_{t+k})$ and latent-action-conditioned latent-state rollout $\hat{\mathbf{s}}_{t+k+1}
\sim p_\theta(\mathbf{s}_{t+k+1} \mid\hat{\mathbf{s}}_{t+k},\,\hat{\mathbf{a}}_{t+k})$. By optimizing or searching over future latent sequences under an appropriate planning objective, RAW further supports model-based planning through latent-space imagination. Although model-based planning is a valuable mode absent in VLA or WAM policies that are purely reactive, we leave it as future work and merely leverage the forward dynamics model to generate multi-chunk trajectories autoregressively when needed (e.g., evaluating our model on public autonomous driving benchmarks).

\section{Physics-Native Architecture: From ViT to WoT}
\label{sec:architecture}
\begin{figure*}[t]
  \centering
  \includegraphics[width=\textwidth]{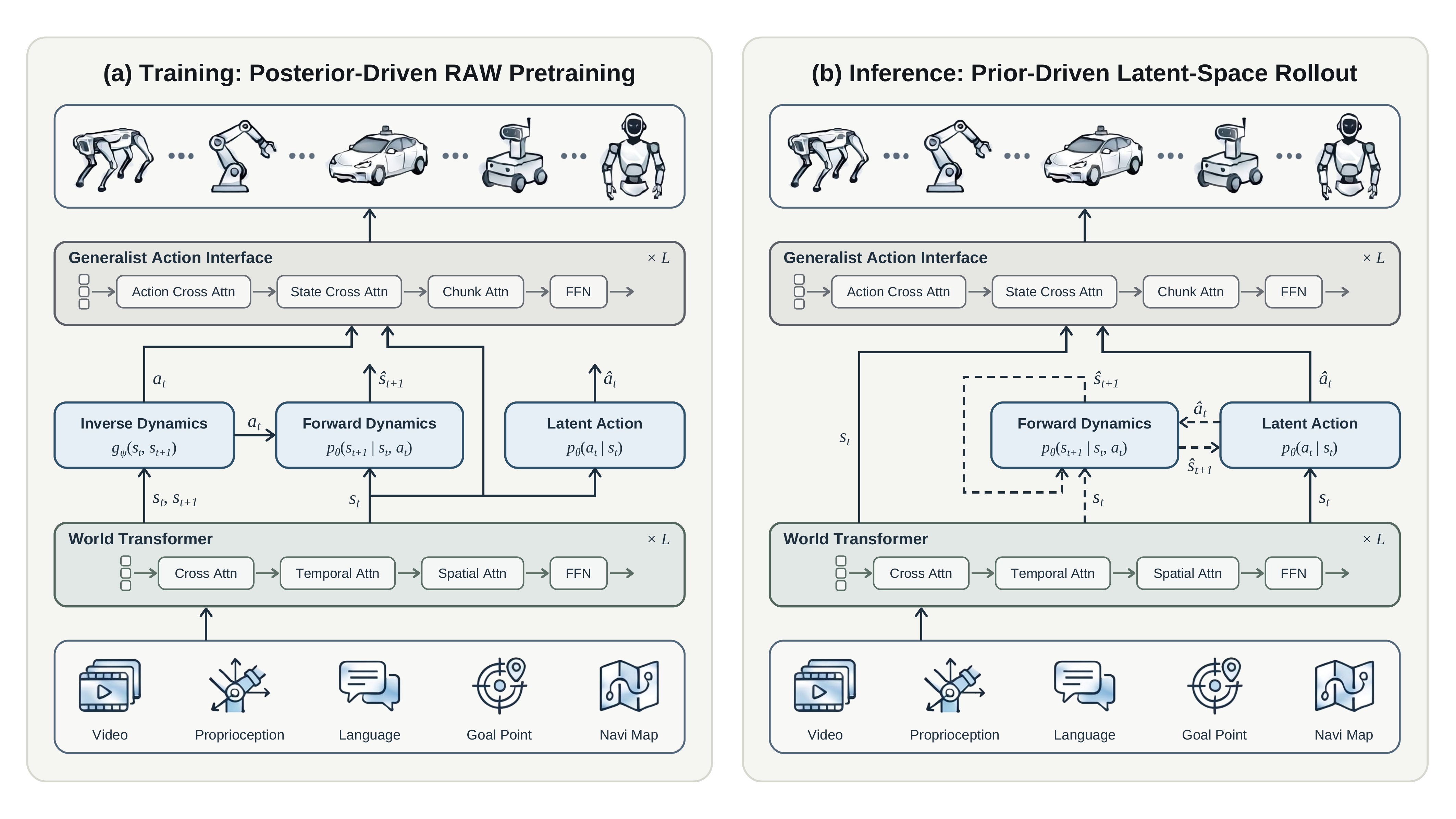}
  \caption{\textbf{Overview of the ORIGIN-0 architecture.}
  Multimodal observations (video, proprioception, language, goal points, and navigation maps) are fused by the ViT-free World Transformer into unified latent state tokens $\mathbf{s}_t$, while the generalist action interface decodes physical action chunks across diverse embodiments.
  (a) \textbf{Training:} given consecutive latent states $(\mathbf{s}_t, \mathbf{s}_{t+1})$, the inverse dynamics encoder $g_\psi(\mathbf{s}_t, \mathbf{s}_{t+1})$ infers a posterior latent action $\mathbf{a}_t$, which conditions both the generalist action interface for physical action decoding and the forward dynamics predictor $p_\theta(\mathbf{s}_{t+1} \mid \mathbf{s}_t, \mathbf{a}_t)$ to predict the next latent state $\hat{\mathbf{s}}_{t+1}$. In parallel, the latent action prior $p_\theta(\mathbf{a}_t \mid \mathbf{s}_t)$ predicts $\hat{\mathbf{a}}_t$ from $\mathbf{s}_t$ alone to distill the posterior.
  (b) \textbf{Inference:} the inverse dynamics module is discarded at deployment. For single-chunk control (\emph{solid arrows}), the latent action prior generates $\hat{\mathbf{a}}_t$ from $\mathbf{s}_t$, and the generalist action interface decodes physical actions directly. For multi-chunk planning (\emph{dashed arrows}), the forward dynamics and the latent action predictor roll out future latent states $\hat{\mathbf{s}}_{t+1}$ and latent actions $\hat{\mathbf{a}}_t$ autoregressively in latent space without pixel-level rendering.}
  \label{fig:architecture}
\end{figure*}

Conventional architectures built upon Vision Transformers (ViTs)~\citep{vit} face three structural limitations in Physical AI: without token compression, they cannot scale beyond a few low-resolution camera views to high-resolution, multi-frame, multi-sensor arrays; by encoding single frames in isolation, they treat spatiotemporal dynamics as an afterthought; and by ignoring camera intrinsics, extrinsics, resolutions, distortion profiles, and frame rates, they fail to generalize across heterogeneous sensor rigs. To shatter these barriers, we instantiate the RAW factorization in~\autoref{eq:generative_model} with a physics-native architecture built around two unified latents: a latent state $\mathbf{s}_t=f_\phi(\mathbf{x}_{0:t})\in\mathbb{R}^{N_s\times C}$ fusing disparate sensor streams and instructions, and a compact latent action $\mathbf{a}_t=g_\psi(\mathbf{s}_t, \mathbf{s}_{t+1})\in\mathbb{R}^{N_a\times C}$ ($N_a<N_s$) conditioning both forward dynamics and action decoding. While departing from Digital-AI backbones forfeits off-the-shelf pretrained priors, we view training from scratch as an opportunity to escape local minima and approach the global optimum of physical intelligence---much as frontier MLLMs shed pretrained visual encoders~\citep{kimik3}.

At the core of this transformation is the World Transformer (WoT). To overcome the token bottleneck and the isolated single-frame paradigm, WoT unifies space, time, and task semantics from the ground up through ViT-free early fusion and a flexible sequence packing mechanism, seamlessly compressing inputs of variable token lengths, resolutions, and aspect ratios into a fixed budget of $N_s$ latent state tokens. By strictly confining spatiotemporal self-attention to this compact latent space, WoT eradicates the computational bottleneck of raw inputs and achieves the extreme scalability required for Physical AI. To further address the heterogeneity of physical sensors, WoT strips away the rigidity of fixed pixel grids and discrete frame rates, grounding these inputs into a universal 4D spatiotemporal continuum. This physics-native representation allows a generalist action interface to dynamically query the latents and translate abstract prediction into precise physical execution across heterogeneous embodiments.

An overview of the architecture in shown in \autoref{fig:architecture}. All five RAW modules in ORIGIN-0 share a homogeneous Transformer block design: hidden width $C=1024$, depth $L=12$ layers per module, $16$-head attention ($d_h=64$) with per-head QK-RMSNorm~\citep{qknorm}, Pre-RMSNorm residual connections~\citep{rmsnorm} (applied separately to queries and key--value streams in cross-attention), and SwiGLU feed-forward networks~\citep{glu} (expansion ratio $4$), trained in \texttt{bfloat16} with $N_s=512$ state tokens and $N_a=32$ latent action tokens. As summarized in~\autoref{tab:arch_summary}, the full training graph totals $1.3$B parameters; discarding the training-only inverse dynamics encoder leaves $1.1$B active parameters for multi-chunk rollout and $0.9$B for single-chunk reactive control.

\begin{table}[t]
  \centering
  \caption{\textbf{Architectural summary of ORIGIN-0 modules instantiating the RAW framework.}
  All modules share $L = 12$ Transformer layers with hidden dimension $C = 1024$.
  At inference, the inverse dynamics encoder is discarded, yielding 1.1B active parameters for multi-chunk rollout and 0.9B for single-chunk control.}
  \label{tab:arch_summary}
  \small
  \setlength{\tabcolsep}{4pt}
  \renewcommand{\arraystretch}{1.1}
  \begin{tabular*}{\linewidth}{@{\extracolsep{\fill}}@{}lcccc@{}}
    \toprule
    \textbf{Module} & \textbf{RAW Role} & \textbf{Output Shape} & \textbf{Params} & \textbf{Inference} \\
    \midrule
    World Transformer (WoT)      & $f_\phi(\mathbf{x}_{0:t})$                               & $512 \times 1024$                                      & 270M & Always \\
    Inverse Dynamics Encoder     & $g_\psi(\mathbf{s}_t, \mathbf{s}_{t+1})$                 & $32 \times 1024$                                       & 200M & Train only \\
    Forward Dynamics Predictor   & $p_\theta(\mathbf{s}_{t+1} \mid \mathbf{s}_t, \mathbf{a}_t)$ & $512 \times 1024$ ($\boldsymbol{\mu}, \boldsymbol{\sigma}$) & 210M & Multi-chunk \\
    Latent Action Predictor      & $p_\theta(\mathbf{a}_t \mid \mathbf{s}_t)$               & $32 \times 1024$ ($\boldsymbol{\mu}, \boldsymbol{\sigma}$)  & 210M & Always \\
    Flow-Matching Action Decoder & $p_\theta(\mathbf{u}_t \mid \mathbf{s}_t, \mathbf{a}_t)$ & $K_t \times G \times 10$                               & 430M & Always \\
    \midrule
    \textbf{Total (Train / Rollout / Single-Chunk)} & -- & -- & \textbf{1.3B / 1.1B / 0.9B} & -- \\
    \bottomrule
  \end{tabular*}
\end{table}

\subsection{Multimodal Tokens: Grounding Senses in 3D Space}
\label{sec:multimodal_tokens}

\paragraph{Multi-View Visual Patches and Pl\"ucker Ray Encoding.}
Standard positional encodings for images blindly locate a patch within a 2D plane~\citep{vit}, yet the same pixel coordinate means entirely different things to a wrist camera versus an overhead camera. To liberate representations from the 2D plane, ORIGIN-0 anchors all inputs in a common agent-centric 3D coordinate system (robot base or ego-vehicle frame). For patch $i$ of camera $c$ at time $t$, the visual token is formulated not only from the RGB input $\mathbf{v}_t^c \in \mathbb{R}^{H_c \times W_c \times 3}$ and its pixel location, but also from its 3D viewing ray $\mathbf{r}_t^c \in \mathbb{R}^{H_c \times W_c \times 6}$:
\begin{equation}
  \mathbf{z}_{t}^{c, i}
  = E_{\mathrm{patch}}(\mathbf{v}_t^c)_i
  + E_{\mathrm{ray}}(\mathbf{r}_t^c)_i
  + \mathrm{PE}_{\mathrm{2D}}(i)
  + \mathbf{e}_{\mathrm{view}}(c),
  \label{eq:image-token}
\end{equation}
where $E_{\mathrm{patch}}(\cdot)$ and $E_{\mathrm{ray}}(\cdot)$ represent $16\times 16$ stride-$16$ 2D convolutions for patchifying, $\mathrm{PE}_{\mathrm{2D}}(\cdot)$ denotes 2D sinusoidal positional encoding, and $\mathbf{e}_{\mathrm{view}}(c)$ is a learnable embedding identifying the camera's semantic role. For each pixel of a calibrated camera---supporting pinhole as well as Kannala--Brandt fisheye, F-theta, and FISHEYE624 distortion models---calibration provides the camera optical center $\mathbf{o}$ and unit viewing direction $\mathbf{d}$ in the agent frame. Encoding the viewing ray via Pl\"ucker coordinates $[\mathbf{d},\,\mathbf{o}\times\mathbf{d}]$ on the same patch grid grants every visual token a true geometric identity. For example, a wrist camera retains both its semantic identity and spatial awareness even as its viewing geometry shifts with the moving arm, and a camera mounted on a heavy truck is naturally distinguished from one mounted on a small car. For uncalibrated views (e.g., low-quality robotic data or internet videos), the ray term is replaced by a learnable missing-calibration embedding, while the view embedding $\mathbf{e}_{\mathrm{view}}(c)$ continues to distinguish camera roles. During pretraining, calibrated images are further subjected to random reprojection onto synthetic pinhole or fisheye camera models with synchronized ray updates, strengthening geometric invariance.

\paragraph{Task Instructions and Proprioceptive States.}
At timestamp $\tau_t$, visual tokens are concatenated with task instructions (e.g., language prompts, navigation maps, and 3D goal points) and optional proprioceptive states into a unified frame context $\mathcal{X}_t$, where each spatial cue resides in the same agent-centric coordinate system and each token (including the visual tokens) carries a learnable modality embedding. For language prompts, we adopt cached umT5 embeddings~\citep{unimax} to ensure an apples-to-apples comparison with prior WAM works built upon Wan~\citep{wan}, though a basic Byte-Pair Encoding (BPE) tokenizer is also feasible in practice. When proprioception is available, the physical coordinates of each controlled target $g$ (base-frame pose and gripper state, or raw joint angles in radians) are encoded via per-dimension independent MLPs summed over valid dimensions and combined with a target identity embedding to form a token for $\mathbf{p}_t^g$.

\paragraph{Modality Robustness and Variable-Length Sequence Packing.}
Through modality embeddings and stochastic input-dropping during pretraining---including random patch-token dropout, ray dropout, view dropout, and modality dropout---the architecture becomes inherently robust to missing modalities or uncalibrated views, treating all sensory inputs as flexible evidence rather than a rigid structural requirement. By further packing valid tokens into frame-local segments without padding tokens~\citep{navit}, our architecture seamlessly groups samples with arbitrary camera and modality counts, resolutions, and aspect ratios within a single batch, functioning as a universal sensory engine.

\subsection{World Transformer: Native 4D Encoding without ViT}
\label{sec:wot}

\paragraph{Spatiotemporal Latent Fusion.}
Conventional models bolt temporal modules onto heavy per-view spatial encoders, forcing each image to be summarized in isolation before other views, task instructions, or temporal context can influence what is retained. WoT eradicates this inefficiency via ViT-free early fusion in latent space, containing zero standalone vision encoder layers. At each frame, a compact, shared bank of orthogonally initialized latent state queries $\mathbf{H}_t^{(0)}=\mathbf{Q}_s \in \mathbb{R}^{N_s \times C}$ reads the entire multimodal context $\mathcal{X}_t$ via cross-attention, absorbing heterogeneous inputs into $N_s$ latent slots. Crucially, each subsequent layer revisits the raw context $\mathcal{X}_t$: a slot informed by another view, the instruction, or its own temporal history can retrieve a different visual patch on its next read. Built around this mechanism, each WoT layer $\ell \in \{1,\dots,L\}$ factorizes 4D space--time encoding into a frame-local cross-attention read, a temporal update via causal self-attention within each slot, and an intra-frame self-attention exchange among slots:
\begin{equation}
\begin{aligned}
  \mathbf{U}_t^{(\ell)}
    &= \operatorname{Read}_\ell(\mathbf{H}_t^{(\ell-1)},\mathcal{X}_t),\\
  \mathbf{V}_t^{(\ell)}[n]
    &= \operatorname{Time}_\ell(\mathbf{U}_{0:t}^{(\ell)}[n],\tau_{0:t}),
       \qquad n=1,\ldots,N_s,\\
  \mathbf{H}_t^{(\ell)}
    &= \operatorname{Mix}_\ell(\mathbf{V}_t^{(\ell)}), \qquad
  \mathbf{s}_t = P_s(\mathbf{H}_t^{(L)}).
\end{aligned}
\label{eq:wot-layer}
\end{equation}
Here, $\operatorname{Time}_\ell$ returns the causally updated slot at time $t$ with timestamp $\tau_t$, $\operatorname{Mix}_\ell$ applies intra-frame slot self-attention followed by a SwiGLU feed-forward layer, and $P_s$ applies a three-layer LayerNorm--ReLU token-wise projector to produce the latent state $\mathbf{s}_t \in \mathbb{R}^{N_s\times C}$ from the final WoT layer. This Perceiver-style design~\citep{perceiver,perceiverio} is a paradigm shift in scalability: reading a frame requires only $O(N_s|\mathcal{X}_t|)$ cross-attention interactions, while spatial self-attention remains firmly bounded at $O(N_s^2)$. Adding cameras or increasing image resolution therefore expands only the linear cross-attention read without lengthening either latent self-attention sequence. Factorizing spatiotemporal attention along the spatial and temporal axes further reduces overall sequence complexity from $O(N_s|\mathcal{X}_t| T) + O(N_s^2 T^2)$ to $O(N_s|\mathcal{X}_t| T) + O(N_s T^2) + O(N_s^2 T)$, leading to trackable computation cost for long-context temporal modeling.

\paragraph{Physical-Time RoPE and Parallel Window Encoding.}
To eliminate ambiguity when training jointly across heterogeneous frame rates and irregular sampling, $\operatorname{Time}_\ell$ employs 1D rotary position embeddings (RoPE)~\citep{roformer} evaluated against a continuous physical clock in seconds. For angular frequency $\nu_j$, the phase and relative offset satisfy
\begin{equation}
  \theta_j(\tau_t)=\nu_j\tau_t, \qquad
  \theta_j(\tau_t)-\theta_j(\tau_r)=\nu_j(\tau_t-\tau_r).
  \label{eq:time-rope}
\end{equation}
Whereas frame indices assign identical offsets to consecutive steps regardless of frame rate, physical timestamps assign equal rotary offsets to equal elapsed durations. During pretraining, we randomly scale the frame-skip stride across each raw episode and extract $(T+1)$-frame observation windows ($T=14$), exposing WoT to training sequences spanning $7\text{ s}$ (at a stride of $0.5\text{ s}$) to $42\text{ s}$ (at a stride of $3\text{ s}$). Packing valid context tokens into frame-local segments for variable-length FlashAttention~\citep{flashattention} and restricting temporal attention to each sample's valid history enables parallel encoding of the entire training window while strictly preserving $\mathbf{s}_t = f_\phi(\mathbf{x}_{0:t})$ at every step.

\subsection{Latent Dynamics Modules: Acting and Predicting in Latent Space}
\label{sec:latent_modules}

\paragraph{Inverse Dynamics Encoder ($g_\psi$).}
Deriving action representations directly from hardware logs conceptually enslaves the model to a specific actuator vocabulary and demands action labels for every transition. Instead, RAW infers pure physical intent---the latent action $\mathbf{a}_t \in \mathbb{R}^{N_a\times C}$---solely from the transition between consecutive encoded observations. We mark each adjacent state pair with learnable role embeddings $\mathbf{e}_{\mathrm{src}}$ and $\mathbf{e}_{\mathrm{dst}}$ and concatenate them into $2N_s$ endpoint tokens:
\begin{equation}
\begin{aligned}
  \mathbf{M}_t &=
    \operatorname{concat}\bigl(
      \mathbf{s}_t+\mathbf{e}_{\mathrm{src}},
      \mathbf{s}_{t+1}+\mathbf{e}_{\mathrm{dst}}\bigr),\\
  \mathbf{a}_t &= g_\psi(\mathbf{s}_t,\mathbf{s}_{t+1})
    = P_a\!\left(B_\psi(\mathbf{Q}_{\mathrm{inv}},\mathbf{M}_t)\right),
\end{aligned}
\end{equation}
where $B_\psi$ updates $N_a$ orthogonally initialized action queries $\mathbf{Q}_{\mathrm{inv}}$ through $L$ layers of cross-attention to $\mathbf{M}_t$, self-attention among action queries, and a SwiGLU FFN, followed by a three-layer LayerNorm--ReLU projector $P_a$ that yields the latent action. Neither raw pixels nor physical commands are provided to $g_\psi$. The endpoint roles preserve transition directionality, while $N_a < N_s$ imposes a tight bottleneck controlling how information from $\mathbf{s}_{t+1}$ can reach the forward dynamics predictor. Consequently, even action-free video datasets supply valid latent action targets for policy training and next-state targets for forward dynamics. When physical actions are available, gradients from the action decoder flow back through both $g_\psi$ and $f_\phi$, permanently forging a neural pathway between visual perception and physical control. The inverse dynamics encoder is used exclusively during pretraining and discarded at inference.

\paragraph{Latent Action and Forward Dynamics Predictors ($p_\theta$).}
A purely reactive policy is blind to the consequences of its actions; conversely, traditional video generation models waste immense capacity hallucinating action-irrelevant pixel details. RAW resolves this by learning to dream strictly in latent space. The latent action predictor reads the current state to propose an abstract action, and the forward dynamics predictor uses the posterior latent action emitted by the inverse dynamics module to update the state slots for the next step:
\begin{equation}
\begin{aligned}
  \mathbf{H}_{a,t}
    &= B_a\bigl(\mathbf{Q}_{\mathrm{prior}}
       + E_{\mathrm{dur}}(\Delta\tau_t),\,\mathbf{s}_t\bigr),\\
  \mathbf{H}_{s,t+1}
    &= B_s\bigl(\mathbf{s}_t,\,\mathbf{a}_t\bigr).
\end{aligned}
\end{equation}
Both $B_a$ and $B_s$ adopt the same $L$-layer (cross-attention $\to$ query self-attention $\to$ FFN) structure as $B_\psi$ with distinct parameters, where the first argument provides queries and the second provides context. Thus, $B_s$ reverses the attention direction of $g_\psi$: the $N_s$ state tokens $\mathbf{s}_t$ query the $N_a$ latent action tokens $\mathbf{a}_t$. For $B_a$, $E_{\mathrm{dur}}(\Delta\tau_t)$ maps a sinusoidal encoding of the target horizon $\Delta\tau_t = \tau_{t+1} - \tau_t$ through an MLP into a query offset; this conditioning disambiguates actions requested over varying physical horizons.

For $b\in\{a,s\}$, parallel two-layer LayerNorm--ReLU MLP heads parameterize a diagonal Gaussian over the corresponding latents, with bounded scale to ensure training stability:
\begin{equation}
  \boldsymbol{\mu}_{b,t}=\operatorname{MLP}_{\mu,b}(\mathbf{H}_{b,t}), \qquad
  \boldsymbol{\sigma}_{b,t}=
    \operatorname{softplus}\!\left(\operatorname{MLP}_{\sigma,b}(\mathbf{H}_{b,t})\right)
    +\sigma_{\min}, \qquad \sigma_{\min}=1.
  \label{eq:scale-head}
\end{equation}
The $\operatorname{softplus}(\cdot)$ activation ensures a strictly positive scale, while the floor $\sigma_{\min}$ caps the precision assigned to any single coordinate. We supervise the latent action prior against $\operatorname{sg}(\mathbf{a}_t)$ and the forward dynamics predictor against $\operatorname{sg}(\mathbf{s}_{t+1})$ via per-element diagonal Gaussian negative log-likelihoods.

\paragraph{Fast Latent-Space Rollout.}
At inference time, single-chunk control passes the deterministic prior mean $\hat{\mathbf{a}}_t = \boldsymbol{\mu}_{a,t}$ directly to the action decoder. For longer horizons, the forward predictor takes $(\mathbf{s}_t, \hat{\mathbf{a}}_t)$ and feeds its deterministic mean $\hat{\mathbf{s}}_{t+1} = \boldsymbol{\mu}_{s,t+1}$ back into the latent action prior. Because this rollout completely bypasses the exorbitant cost of rendering and re-encoding camera views, ORIGIN-0 produces multi-chunk trajectories at minimal latency and lays the groundwork for model-based planning.

\subsection{Generalist Action Interface: The Execution Engine}
\label{sec:action_decoder}

\paragraph{Unified Cross-Embodiment Action Tensor.}
A vehicle trajectory, a robot dog's joint angles, and a robotic arm's 6-DoF pose vary drastically in both dimensionality and execution frequency. Standard models rely on fixed output heads, hardcoding the architecture to a single embodiment's coordinate layout and step count. As a result, they are restricted to one or a few embodiment types and fixed-length action chunks. In contrast, ORIGIN-0 introduces a generalist action interface that treats physical execution as a continuous-time query process. Each element $\mathbf{u}_{t,k}^g \in \mathbb{R}^{D_u}$ ($D_u=10$) specifies the command for target $g$ at native physical timestamp $\tau_{t,k} \in (\tau_t, \tau_{t+1}]$, paired with a validity mask selecting active coordinates. For a pose target $g$, the command specifies motion dynamically referenced to the start of the action chunk:
\begin{equation}
  \boldsymbol{\Delta}_{t,k}^g=(\mathbf{T}_t^g)^{-1}\mathbf{T}_{t,k}^g
  \in \mathrm{SE}(3),
  \label{eq:pose-delta}
\end{equation}
encoded as 3D translation and 6D continuous rotation~\citep{rot6d}, plus a $1$D gripper command in the $10$th slot for end-effectors (masked for mobile-base and ego-vehicle targets). All pose queries within a chunk share $\mathbf{T}_t^g$ as their reference, and right-multiplying $\mathbf{T}_t^g$ by the final predicted delta supplies the next chunk's reference pose during multi-chunk rollout. Joint targets instead specify absolute target joint angles (in radians) in their leading active dimensions. Valid coordinates are normalized to $[-1,1]$ via target-specific $q_{01}/q_{99}$ quantiles---separating high-speed ground-vehicle motion from low-speed navigation or manipulation so disparate dynamic ranges do not compress one another---yielding the normalized chunk $\bar{\mathbf{u}}_t$.

\paragraph{Continuous-Time Queries and Decoder Architecture.}
To achieve precise continuous control, we employ an $x$-prediction flow-matching surrogate~\citep{flow, jit}. At flow time $\rho \in [0,1]$, each query integrates target identity, continuous elapsed physical time, optional reference proprioception, and the current noisy command:
\begin{equation}
  \mathbf{q}_{t,k}^{g,\rho}
  = \mathbf{e}_{\mathrm{tgt}}(g)
  + E_{\mathrm{time}}(\tau_{t,k}-\tau_t)
  + E_{\mathrm{ref}}(\mathbf{p}_t^g)
  + W_{\mathrm{in}}\mathbf{y}_{t,k}^{g,\rho}.
  \label{eq:action-query}
\end{equation}
Here, $\mathbf{e}_{\mathrm{tgt}}(g)$ is a factorized target embedding combining effector or embodiment type (e.g., mobile base, end-effector, or joint family) with optional laterality (left/right); $E_{\mathrm{time}}(\cdot)$ embeds continuous offsets from the reference timestamp $\tau_t$ to the queried future timestamp $\tau_{t,k}$ via sinusoidal features and a two-layer MLP; $E_{\mathrm{ref}}(\mathbf{p}_t^g)$ encodes the target's reference state at $\tau_t$ via per-dimension MLPs (enabled for manipulation targets with independent stochastic dropout during training); and $W_{\mathrm{in}}$ is a linear projection applied to the noisy command. The $L$-layer decoder $D_\theta$ alternates four sub-layers per block: cross-attention to the $N_a$ latent action tokens $\mathbf{a}_t$, cross-attention to the $N_s$ current latent state tokens $\mathbf{s}_t$, per-target causal self-attention across action steps within a chunk, and a SwiGLU FFN, so all targets share the same latent state and action context. Flow time $\rho$ modulates every sub-layer through zero-initialized AdaLN (scale, shift, and gate), and $10$ decoupled coordinate-specific MLP heads shared across targets predict the clean normalized action.

\paragraph{Flow-Matching Objective.}
For an action-labeled transition, the flow-matching objective is formulated as
\begin{equation}
\begin{aligned}
  \mathbf{y}_t^\rho
    &= (1-\rho)\boldsymbol{\epsilon}+\rho\,\bar{\mathbf{u}}_t,
       \qquad \boldsymbol{\epsilon}\sim\mathcal{N}(\mathbf{0},\mathbf{I}),\\
  \hat{\mathbf{v}}_t^\rho
    &= \frac{D_\theta(\mathbf{y}_t^\rho,\rho\mid\mathbf{s}_t,\mathbf{a}_t)
                  -\mathbf{y}_t^\rho}{\max(1-\rho,\delta)},\\
  \mathcal{L}_{\mathrm{action},t}
    &= \mathbb{E}_{\rho,\boldsymbol{\epsilon}}\!\left[
       w(\rho)\left\|\hat{\mathbf{v}}_t^\rho-
       (\bar{\mathbf{u}}_t-\boldsymbol{\epsilon})\right\|_{\mathrm{valid}}^2
       \right].
\end{aligned}
\label{eq:flow-matching}
\end{equation}
A single $\rho$ is shared across each chunk and drawn from a noise-shifted distribution ($s=5$, biasing toward high noise), $\delta=0.1$ stabilizes velocity estimation near the clean endpoint, and a bell-shaped weight $w(\rho)$ emphasizes intermediate noise levels. The masked loss averages hierarchically over valid steps within each coordinate, then over valid coordinates, and finally across action-labeled samples---preventing high-frequency or multi-target embodiments from dominating pretraining gradients while masking action-free videos seamlessly. The total pretraining objective sums $\mathcal{L}_{\mathrm{action}}$, $\mathcal{L}_{\mathrm{dynamics}}$, and $\mathcal{L}_{\mathrm{policy}}$ with equal unit weights. This formulation completely decouples the execution frequency from both the native sampling rate of the training data and the flow integration steps ($10$ Euler steps from Gaussian noise on the shifted time grid at inference). At deployment, the interface can be queried at any arbitrary continuous timestamp. ORIGIN-0 does not merely output an array of numbers; it orchestrates a continuous symphony of physical control, bridging the final gap between universal representation and heterogeneous physical reality.

\begin{figure*}[t]
    \centering
    \includegraphics[width=0.76\textwidth]{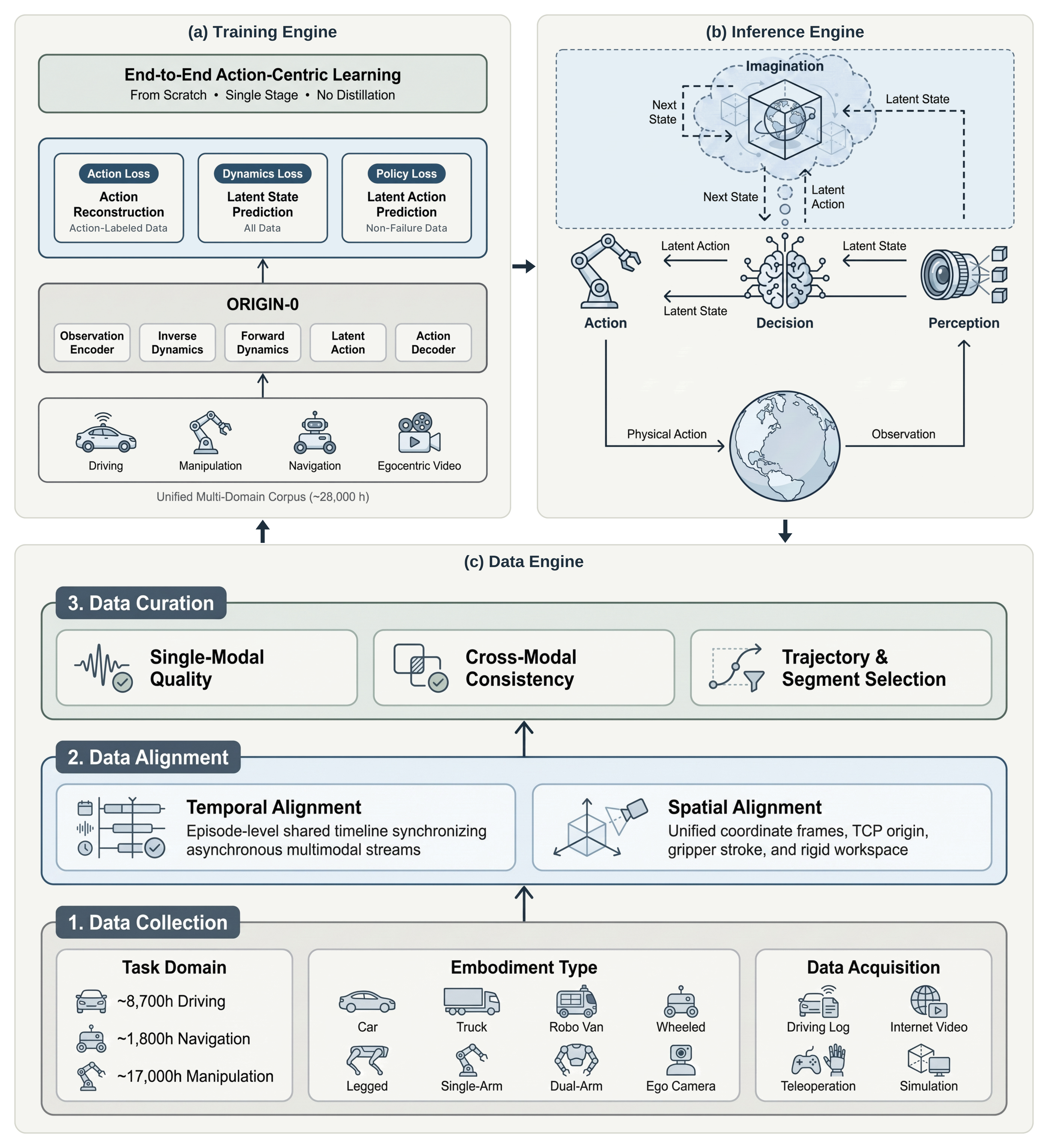}
    \caption{%
        \textbf{System overview of ORIGIN-0.}
        (a) \textbf{Training Engine} pretrains ORIGIN-0 over a $\sim$28,000\,h multi-domain corpus via joint action reconstruction, latent state prediction, and latent action prediction.
        (b) \textbf{Inference Engine} performs closed-loop control in latent space with optional imagination rollouts, feeding real-world interactions back into the data flywheel.
        (c) \textbf{Data Engine} transforms raw data into pretraining-ready episodes through collection, spatiotemporal alignment, and curation, as detailed in the next section.%
    }
    \label{fig:origin0_system_overview}
\end{figure*}

\autoref{fig:origin0_system_overview} summarizes how the preceding architectural and algorithmic components operate within the broader closed-loop ORIGIN-0 system. Together, the training engine~(\autoref{fig:origin0_system_overview}a) and inference engine~(\autoref{fig:origin0_system_overview}b) establish a physics-native, pixel-free learning and control loop capable of both direct System-1 execution and optional latent-space imagination. Yet realizing the full scaling potential of from-scratch, single-stage RAW pretraining requires feeding this loop with large-scale, temporally synchronized, and spatially consistent interaction episodes curated across heterogeneous tasks and embodiments. Next, Section~\ref{sec:data}  will detail our data engine~(\autoref{fig:origin0_system_overview}c), which unifies multi-domain collection, spatiotemporal alignment, and quality curation into a continuous data flywheel.

\section{Universal Data Engine: Unifying Cross-Domain Physical Experience}
\label{sec:data}

\subsection{Data Collection}
\label{sec:data_collections}

To build a general-purpose Physical AI pretraining corpus capable of generalizing across tasks, embodiments, and environments, we aggregate approximately \textbf{27,888~hours} of multi-source data spanning three complementary domains: driving, navigation, and manipulation. Together, these domains form a progressive hierarchy in spatial scale and physical interaction complexity: driving data captures high-speed ego-motion and multi-agent interactions on open roadways; navigation data extends mobility into indoor architectural spaces and unstructured terrain; and manipulation data focuses on fine-grained physical state transitions induced by robot--object contact. \autoref{tab:data_collections} summarizes the domain composition, embodiment types, acquisition modalities, and durations of our pretraining corpus.

\begin{table}[t]
    \centering
    \caption{\textbf{Overview of the multi-domain pretraining corpus.} It spans driving, navigation, and manipulation across diverse embodiment types and data acquisition methods.}
    \label{tab:data_collections}
    \small
    \setlength{\tabcolsep}{3pt}
    \renewcommand{\arraystretch}{1.10}
    \begin{tabularx}{\linewidth}{@{}lll>{\raggedright\arraybackslash}Xr@{}}
        \toprule
        \textbf{Domain} & \makecell[b]{\textbf{Embodiment}\\\textbf{Type}} & \makecell[b]{\textbf{Data}\\\textbf{Acquisition}} & \textbf{Data Sources} & \makecell[b]{\textbf{Total}\\\textbf{Time (h)}} \\
        \midrule
        \makecell[tl]{\textbf{Driving}\\8,741\,h} & Vehicle & Driving Log & Argoverse 2~\citep{argoverse2}, comma1M~\citep{comma1m}, CoVLA~\citep{covla}, DrivingDojo$^{\dagger}$~\citep{drivingdojo}, KITScenes-LongTail~\citep{kitscenes}, MAN TruckScenes~\citep{mantruckscenes}, nuPlan~\citep{nuplan}, nuScenes~\citep{nuscenes}, PhysicalAI-AV~\citep{physicalaiav}, TruckDrive$^{\dagger}$~\citep{truckdrive}, Waymo Open Dataset~\citep{waymoopen}, WOD-E2E~\citep{wode2e}, ZOD~\citep{zod} & 3,242 \\
        \addlinespace[2pt]
         &  & Internet Video & IVPA-Driving & 5,498 \\
        \midrule
        \makecell[tl]{\textbf{Navigation}\\1,769\,h} & Ego Camera & Internet Video & IVPA-Cycling, IVPA-Pedestrian, EgoPet~\citep{egopet} & 1,516 \\
        \addlinespace[2pt]
         & Mobile & Teleoperation & RoboSense~\citep{robosense}, GrandTour~\citep{grandtour} & 47 \\
         &  & Simulation & VLN-CE$^{\dagger}$~\citep{vlnce} (R2R~\citep{r2r}, RxR~\citep{rxr}) & 206 \\
        \midrule
        \makecell[tl]{\textbf{Manipulation}\\17,378\,h} & Single Arm & Teleoperation & DROID~\citep{droid}, OXE~\citep{oxe} (BC-Z~\citep{bcz}, Fractal$^{\dagger}$~\citep{rt1}, Bridge$^{\dagger}$~\citep{bridgev2}), RoboMIND (Franka, UR5e)$^{\ddagger}$~\citep{robomind} & 946 \\
        \addlinespace[2pt]
         &  & Simulation & InternData-A1 (Franka)$^{\ddagger}$~\citep{interndataa1}, LIBERO$^{\dagger}$~\citep{libero}, RoboMIND (Franka Sim)$^{\ddagger}$~\citep{robomind} & 1,567 \\
        \cmidrule(l){2-5}
         & Dual Arm & Teleoperation & \mbox{ABC-130k}~\citep{abc130k}, AgiBotWorld-Beta~\citep{agibotworld}, RoboMIND (AgileX, FR3 Dual, Tien Kung)$^{\ddagger}$~\citep{robomind}, RoboMIND 2.0 (Real)~\citep{robomindtwo}, Galaxea Open-World~\citep{galaxea}, RoboCOIN$^{\dagger}$~\citep{robocoin}, RoboDojo (Real)~\citep{robodojo} & 8,776 \\
        \addlinespace[2pt]
         &  & Simulation & InternData-A1 (Genie-1, Lift-2, Split Aloha)$^{\ddagger}$~\citep{interndataa1}, RoboMIND (Tien Kung Sim)$^{\ddagger}$~\citep{robomind}, RoboMIND 2.0 (FrankaSim)$^{\dagger}$~\citep{robomindtwo}, RoboDojo (Sim)~\citep{robodojo}, RoboTwin (Clean)$^{\dagger}$~\citep{robotwin} & 6,090 \\
        \midrule
        \multicolumn{4}{@{}l}{\textbf{Total}} & $\sim$27,888 \\
        \bottomrule
    \end{tabularx}
    \par\smallskip
    \begin{minipage}{\linewidth}
        \footnotesize
        $^{\dagger}$ Denotes datasets whose official documentation does not report a verifiable total duration; we substitute the curated duration after ingestion into our unified pipeline (totaling approximately 1,472 h). The IVPA subsets reflect the empirical durations of our internally constructed internet-video corpora. All remaining public datasets follow officially reported durations or estimates derived from official clip counts and lengths (using lower bounds when only lower bounds are disclosed).\\
        $^{\ddagger}$ Denotes estimated per-embodiment or per-acquisition breakdowns for multi-embodiment datasets; each source is counted once. Domain subtotals and the grand total are rounded to the nearest hour from unrounded source totals, which may result in a 1-hour rounding discrepancy.
    \end{minipage}
\end{table}

\paragraph{Driving.}
We consolidate approximately \textbf{8,741~hours} of driving data selected along four complementary axes: geographic coverage, camera configuration, vehicle embodiment, and long-tail scenarios. Across regions and road geometries, PhysicalAI-AV~\citep{physicalaiav} spans 25 countries, ZOD~\citep{zod}, nuPlan~\citep{nuplan}, and nuScenes~\citep{nuscenes} cover roadways across Europe, the United States, and Singapore (encompassing both left- and right-hand traffic), and CoVLA~\citep{covla} further contributes narrow urban streets and complex highway interchanges around Tokyo. Across sensor configurations and temporal horizons, the corpus ranges from monocular front views in CoVLA and multi-FOV 1-minute continuous clips in comma1M~\citep{comma1m}, to five-camera front-and-side coverage in Waymo Open Dataset~\citep{waymoopen}, and seven- and eight-camera surround views in Argoverse 2~\citep{argoverse2} and WOD-E2E~\citep{wode2e}, respectively. Beyond passenger vehicles, MAN TruckScenes~\citep{mantruckscenes} and TruckDrive~\citep{truckdrive} introduce heavy-duty truck viewpoints, trailer occlusions, freight depots, and long-range highway driving, while DrivingDojo~\citep{drivingdojo} captures dense dynamic interactions---such as abrupt cut-ins and blocked paths---from autonomous delivery vehicles. KITScenes-LongTail~\citep{kitscenes} supplements adverse weather (heavy rain, dense fog, snow) and roadway disruptions (construction zones and temporary closures). To further broaden visual and behavioral diversity on open roads, we collect approximately \textbf{5,498~hours} of internet driving videos, recover 6-DoF camera trajectories via a ViPE-based 3D reconstruction pipeline~\citep{vipe}, and derive pseudo-action labels from inter-frame relative translations and rotations to construct IVPA-Driving---our in-house driving dataset curated entirely from internet videos.

\paragraph{Navigation.}
To extend motion modeling from structured roadways to low-speed, close-range, and unstructured environments, we assemble approximately \textbf{1,769~hours} of navigation data spanning indoor corridors, urban sidewalks, and off-road terrain. For language-conditioned indoor navigation, we synthesize continuous executable trajectories from the discrete reference paths of VLN-CE~\citep{vlnce} (R2R~\citep{r2r} and RxR~\citep{rxr}) in Habitat~\citep{habitat} using model predictive control (MPC), jointly recording visual observations and actions through doorways and corridor turns. For physical mobile robots, RoboSense~\citep{robosense} provides wheeled-robot trajectories capturing crowd avoidance and velocity modulation in pedestrian plazas and sidewalks, while GrandTour~\citep{grandtour} contributes quadruped locomotion across forested trails and rugged mountain terrain. To cover diverse motion speeds and viewpoints spanning walking and cycling, we apply the same ViPE-based trajectory reconstruction pipeline~\citep{vipe} to approximately \textbf{1,432~hours} of internet egocentric videos, yielding IVPA-Pedestrian and IVPA-Cycling. In addition, we incorporate EgoPet~\citep{egopet}---an action-free animal-egocentric video dataset---to enrich non-human dynamic visual priors during pretraining.

\begingroup\emergencystretch=2em
\paragraph{Manipulation.}
To endow the model with transferable, general-purpose manipulation skills across embodiments, we aggregate approximately \textbf{17,378~hours} of single-arm and dual-arm demonstrations combining real-world physical contact diversity with large-scale simulation coverage. Among real-world multi-embodiment corpora, DROID~\citep{droid}, OXE~\citep{oxe}, RoboMIND~\citep{robomind}, RoboMIND 2.0~\citep{robomindtwo}, and RoboCOIN~\citep{robocoin} span more than a dozen robot platforms, hundreds of real environments, and over 400 object categories. Building upon this foundation, \mbox{ABC-130k}~\citep{abc130k} introduces bimanual coordination skills including handovers, folding, and assembly, while AgiBotWorld-Beta~\citep{agibotworld} and Galaxea Open-World~\citep{galaxea} couple mobile bases with dual-arm manipulation (see Section~\ref{sec:data_spatial} for our unified treatment of dexterous-hand subsets). To enrich data distribution via scalable simulation, we incorporate InternData-A1~\citep{interndataa1}, which systematically randomizes scene layouts, object placements, and grasp strategies to generate over 630,000 trajectories across 70 tasks spanning rigid, articulated, deformable, and fluid interactions. Finally, to enable consistent diagnostic tracking across pretraining checkpoints by monitoring closed-loop performance in simulation, we include the official training splits of embodied manipulation benchmarks spanning RoboTwin (Clean)~\citep{robotwin}, RoboDojo~\citep{robodojo}, and LIBERO~\citep{libero}, targeting bimanual coordination, sim-and-real performance tracking, and spatial and object generalization, respectively.\par\endgroup
\subsection{Data Alignment}
\label{sec:data_alignment}

\begin{figure*}[t]
    \centering
    \includegraphics[width=\linewidth]{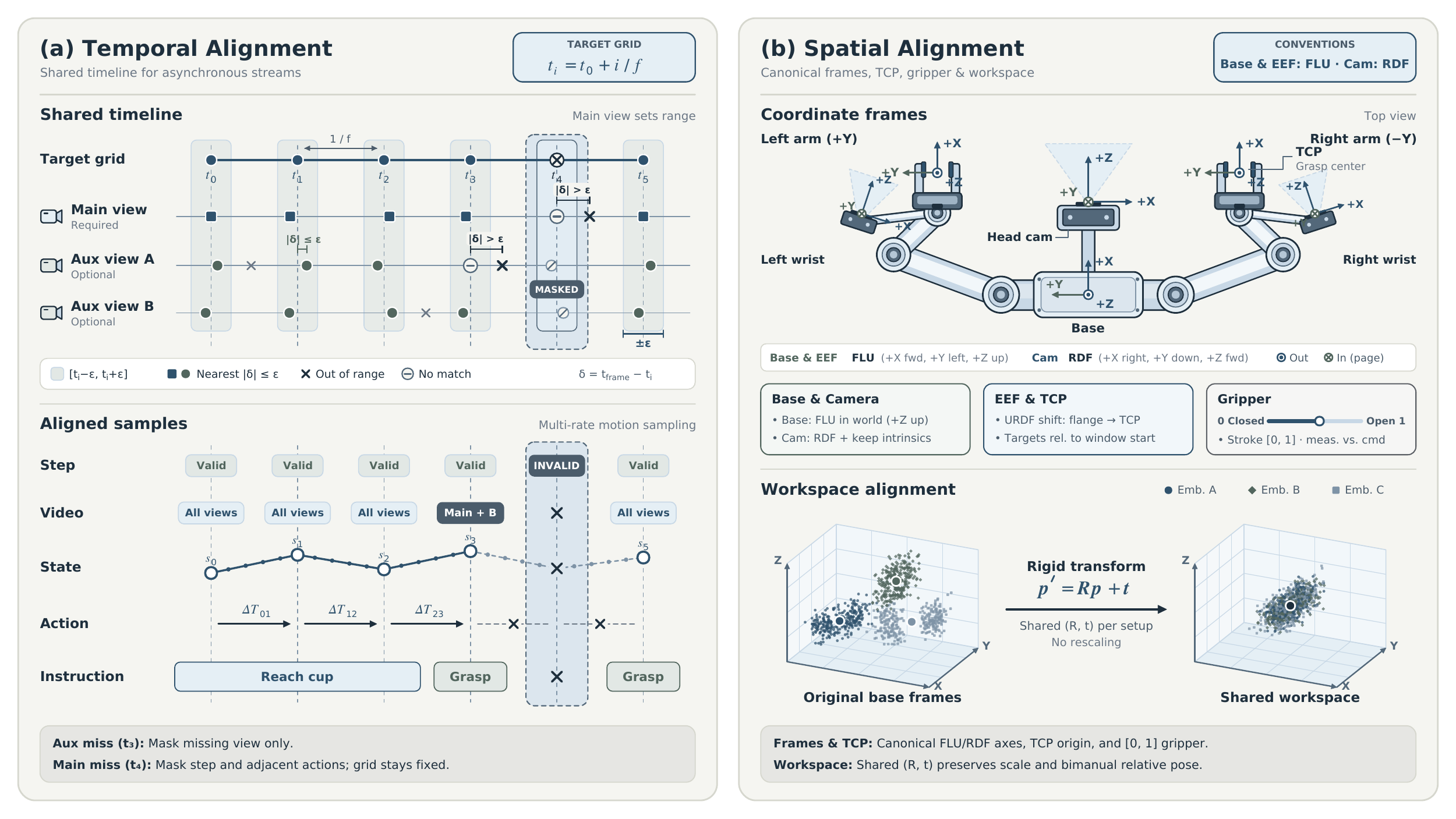}
    \caption{%
        \textbf{Overview of the multimodal temporal and spatial alignment framework.}
        (a) \textbf{Temporal Alignment:} An episode-level shared timeline $t_i = t_0 + i/f$ anchored on the primary camera synchronizes asynchronous views, continuous states (supporting multi-rate sampling), adjacent-state pose actions, and active instructions under asymmetric tolerance gating; auxiliary misses mask only the missing view, whereas primary misses invalidate the step and both adjacent pose transitions while keeping the uniform grid fixed.
        (b) \textbf{Spatial Alignment:} Canonical FLU base/EEF frames, RDF camera frames, URDF-shifted TCP origins, and $[0, 1]$-normalized gripper apertures are paired with a shared per-setup rigid transform $\mathbf{p}' = \mathbf{R}\mathbf{p} + \mathbf{t}$ across both arms that preserves metric scale and bimanual relative geometry.%
    }
    \label{fig:data_alignment}
\end{figure*}

Raw multi-domain, cross-embodiment corpora exhibits pronounced heterogeneity in sensor clock rates, multi-view synchronization, coordinate frame conventions, workspace distributions, end-effector definitions, and physical motion scales; naive mixing without alignment induces conflicting supervision and gradient interference rather than constructive cross-domain transfer. To address this, we introduce a unified standardization framework spanning three dimensions---temporal alignment, spatial alignment, and statistical normalization (with spatiotemporal alignment depicted in~\autoref{fig:data_alignment})---that maps asynchronous, heterogeneous multimodal trajectories into a semantically consistent and numerically balanced representation.

\subsubsection{Temporal Alignment}
\label{sec:data_temporal}

To eliminate temporal drift across asynchronously recorded sensor streams, we construct an episode-level shared timeline for each trajectory that maps multi-view videos, proprioceptive states, actions, and language instructions onto a physically consistent temporal grid (\autoref{fig:data_alignment}a). Specifically, we designate a primary camera for each domain---the front-facing camera for driving, the main egocentric/navigation camera for navigation, and the head camera for manipulation---whose first and last frame timestamps define the valid temporal span, and generate uniform target timestamps $t_i = t_0 + i/f$ at the target frame rate $f$.

At each target timestamp $t_i$, we enforce an asymmetric primary--auxiliary tolerance gating mechanism. For each video stream, we compute the timestamp offset $\delta = t_{\text{frame}} - t_i$ and select the nearest frame within the tolerance window $[t_i - \varepsilon,\, t_i + \varepsilon]$. If the primary view has no valid match ($|\delta| > \varepsilon$), the entire timestep is marked invalid: all modalities at $t_i$ (multi-view video, state, action, and instruction) and both adjacent pose-transition targets are masked from training, while subsequent uniform grid points remain fixed to prevent cumulative drift. When the primary view matches, each auxiliary view is matched independently and masked individually upon exceeding tolerance. Continuous states are sampled or interpolated according to their physical properties, language instructions are associated over their active temporal intervals, and pose actions are reconstructed from adjacent valid states (with any transition incident to an invalid endpoint masked). This shared timeline naturally supports multi-rate sampling across video and high-frequency motion signals, reducing visual sequence overhead while preserving fine-grained control dynamics.

\subsubsection{Spatial Alignment}
\label{sec:data_spatial}

To ensure 3D geometric consistency across states, actions, and visual observations from disparate platforms, we establish a canonical spatial reference system encompassing the robot base, workspace, cameras, end-effectors, and grippers (\autoref{fig:data_alignment}b), ensuring that physically equivalent motions share consistent numerical representations across embodiments.

\paragraph{Base Frame.}
Different datasets adopt conflicting base-axis conventions across vehicles, mobile robots, and manipulators, causing identical forward or turning motions to map to incompatible components or signs. We standardize all embodiment base frames to a right-handed FLU convention ($+X$ forward, $+Y$ left, $+Z$ up), expressing global base position and orientation as a 6-DoF pose in a gravity-aligned world frame ($+Z$ up).

\paragraph{Workspace.}
Even under aligned base axes, variations in base origin placement, mounting height, and workspace orientation produce substantial offsets in base-frame end-effector coordinates for equivalent manipulation regions. When end-effector poses serve as model state inputs, we calibrate a fixed per-setup rotation and translation $(\mathbf{R}, \mathbf{t})$ for each robot and mounting configuration, applying the shared rigid transform $\mathbf{p}' = \mathbf{R}\mathbf{p} + \mathbf{t}$ to both arms to map per-dataset end-effector distributions into a shared workspace~\citep{vpp2}. Without introducing rescaling, this rigid alignment reduces cross-platform distributional shift while strictly preserving metric motion distances and bimanual relative geometry.

\paragraph{Camera Frame.}
Because optical-axis and vertical-axis conventions vary across sources, directly applying raw extrinsics can invert projection geometry. We convert all camera frames to the canonical RDF convention ($+X$ right, $+Y$ down, $+Z$ forward along the optical axis), transform camera extrinsics accordingly, and retain each camera's intrinsic matrix, distortion model, and physical mounting pose.

\paragraph{EEF and TCP.}
Different manipulators log end-effector poses at the flange, wrist, or fingertips, which undergo distinct spatial displacements during wrist rotations. For parallel-jaw grippers with geometric models, we shift the end-effector origin to the grasp center between the two fingers---the Tool Center Point (TCP)---using the robot URDF and gripper dimensions; for dexterous-hand demonstrations in AgiBotWorld-Beta and RoboCOIN, wrist motion is mapped into the same end-effector pose representation. Local end-effector frames likewise follow the FLU convention ($+X$ along the approach axis, $+Y$ along the jaw-opening axis toward the tool's left, and $+Z$ completing the right-handed frame). During training, all target poses within a prediction window are expressed relative to the window-initial local end-effector frame, decoupling local manipulation dynamics from global base offsets.

\paragraph{Gripper.}
Hardware grippers differ in stroke range and open/close polarity, meaning identical raw values can represent opposite physical actions. For parallel-jaw grippers with known stroke bounds, we linearly normalize aperture to $[0, 1]$ (0 denoting fully closed and 1 denoting fully open) according to physical stroke or manufacturer specifications, explicitly distinguishing measured proprioceptive aperture from control target commands. For dexterous-hand samples that provide only finger-joint annotations, gripper-aperture supervision is masked.

\subsubsection{Statistical Normalization}
\label{sec:data_normalization}

Even after temporal synchronization and canonical spatial alignment, physical motion amplitudes still span orders of magnitude across domains and actuator targets: autonomous vehicle base displacements operate at the meter scale, indoor mobile navigation occupies an intermediate regime, fine-grained robotic arm manipulation occurs at the centimeter-to-millimeter scale, and gripper apertures lie in the dimensionless $[0, 1]$ range. Jointly optimizing directly in raw physical units causes large-magnitude targets to dominate regression losses and backpropagated gradients, compressing fine-grained manipulation dynamics and introducing cross-target gradient interference. To eliminate this mismatch, we introduce a target-decoupled statistical profiling and normalization pipeline bridging the data engine and the model's action interface.

\paragraph{Per-Target Statistics.}
Over curated, valid training transitions, we compute four per-dimension distributional statistics---the 1st percentile ($q_{01}$), 99th percentile ($q_{99}$), mean ($\mu$), and standard deviation ($\sigma$)---independently for each actuator target (e.g., robotic arm end-effectors arm EEF including single-arm and left/right bimanual targets, mobile/ego base targets separating high-speed driving from low-speed navigation, gripper targets, and joint families where applicable). Across multi-source pretraining corpora, statistics are aggregated strictly within each target category (via per-source quantile envelopes or pooled exact moments), preventing high-speed vehicle dynamic ranges from compressing low-speed navigation or delicate manipulation coordinates. These per-target statistics are directly supplied to the model for quantile and z-score normalization and denormalization, eliminating cross-actuator scale-induced gradient interference while ensuring predicted outputs map back accurately to physical units during execution.

\subsection{Data Curation}
\label{sec:data_curation}

\begin{figure*}[t]
    \centering
    \includegraphics[width=\linewidth]{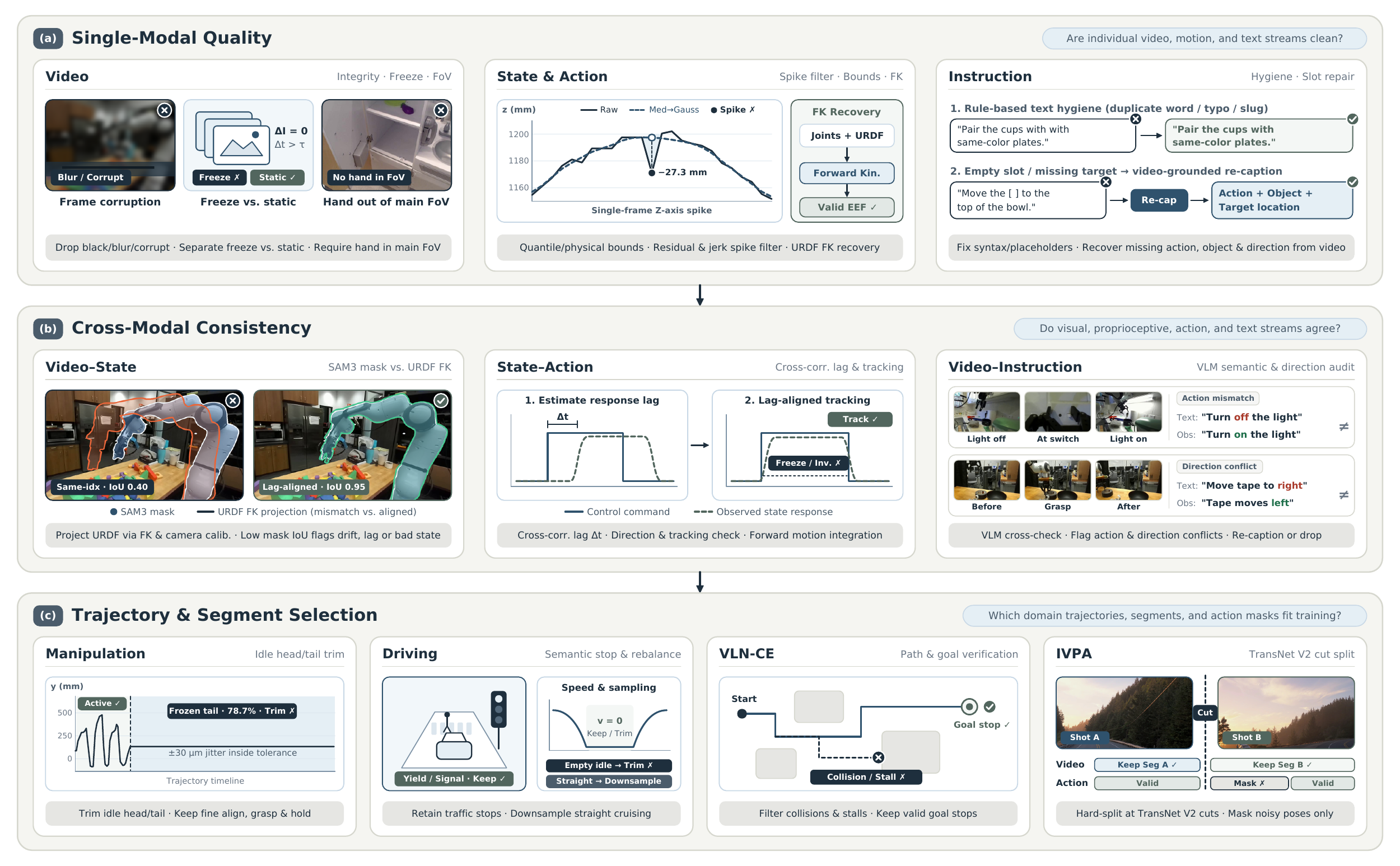}
    \caption{%
        \textbf{Overview of the three-stage multimodal data curation pipeline.}
        (a) \textbf{Single-Modal Quality} filters corrupted, frozen, and hand-out-of-FoV video frames (OXE-Bridge \#19569~\citep{bridgev2}), suppresses kinematic spikes via cascaded median-Gaussian smoothing (RoboCOIN \#422~\citep{robocoin}) with URDF FK recovery, and cleans or re-captions malformed instructions (InternData-A1 \#11439, \#65414~\citep{interndataa1}).
        (b) \textbf{Cross-Modal Consistency} verifies video-state alignment via SAM3 mask vs. URDF FK projection IoU (DROID \#5047dd9a~\citep{droid}), checks lag-aligned command-to-state tracking, and flags video-instruction semantic and directional conflicts via VLM audit (DROID \#38620, DROID \#6191~\citep{droid}).
        (c) \textbf{Trajectory \& Segment Selection} applies domain-specific curation across Manipulation (AgiBotWorld-Beta \#693524~\citep{agibotworld}), Driving (semantic stop retention and straight-cruising downsampling), VLN-CE~\citep{vlnce} (collision/stall filtering), and IVPA (TransNet V2 shot-cut splitting with decoupled action masking).%
    }
    \label{fig:data_curation}
\end{figure*}

Even after spatiotemporal alignment, raw trajectories aggregated across heterogeneous hardware platforms, simulators, and collection pipelines retain sensor corruption, kinematic anomalies, cross-modal desynchronization, and domain-specific redundant or failed segments. To ensure clean and coherent supervision during large-scale multi-source pretraining, we establish a three-stage curation pipeline spanning single-modal quality, cross-modal consistency, and trajectory and segment selection (\autoref{fig:data_curation}), filtering out low-quality samples while preserving valuable physical interactions via geometric reconstruction and video-grounded re-captioning wherever possible.

\subsubsection{Single-Modal Quality}
\label{sec:data_single_modal}

Single-modal screening verifies baseline integrity and physical plausibility independently across video streams, proprioceptive states and actions, and language instructions.

\paragraph{Video.}
We inspect each video stream at the frame level to remove black frames, decoding corruptions, severe motion blur, and abnormal exposures. For consecutive duplicated frames, we cross-check frame timestamps and repetition durations to distinguish sensor-induced frame freezes from genuine static scenes, avoiding false removal of valid pauses. For manipulation datasets, we further require that the active hand or gripper remain visible within the primary camera's field of view during execution, ensuring sufficient visual observability for contact-rich interaction learning.

\paragraph{State and Action.}
We first audit frame indices, timestamps, and numerical validity across state and action sequences to flag dropped frames, missing entries, and non-finite values, and combine per-dimension quantile statistics with physical limits across embodiments and physical quantities to identify extreme outliers. For continuous motion trajectories, we apply cascaded median filtering and Gaussian smoothing to suppress isolated spikes and estimate local motion trends, jointly thresholding raw-to-trend residuals, acceleration, and jerk to detect non-physical transients. When end-effector poses are missing, frozen, or erroneously logged, we prioritize recovering end-effector poses via forward kinematics (FK) from the robot URDF whenever joint-angle measurements are reliable, preserving valid demonstrations rather than discarding them.

\paragraph{Instruction.}
We audit both episode-level and subtask instructions for textual cleanliness and task informativeness. On the syntactic side, we detect empty, truncated, or unfilled placeholder fields alongside spelling and grammatical defects (such as duplicated words or consecutive articles), directly correcting unambiguous errors. On the semantic side, we verify whether recurring generic instructions specify the goal, target object, or direction required to disambiguate the task. Whenever an instruction is missing or too vague to reliably recover task intent from text alone, we perform video-grounded re-captioning from the corresponding clip to explicitly specify the executed action, manipulated object, and direction.

\subsubsection{Cross-Modal Consistency}
\label{sec:data_cross_modal}

Once individual modalities pass quality checks, we verify physical and semantic alignment across visual observations, proprioceptive states, control actions, and language annotations.

\paragraph{Video--State.}
For manipulation datasets equipped with camera calibration parameters, joint states, and robot URDFs, we compute 3D link poses via forward kinematics and project the robot's 3D geometric model onto the primary camera image plane using calibrated intrinsics and extrinsics. In parallel, a visual segmentation model extracts the observed robot mask from the image; measuring the spatial overlap between the projected model and the segmented mask exposes visual--proprioceptive mismatches caused by camera calibration drift, temporal misalignment, or corrupted state logging.

\paragraph{State--Action.}
For datasets with independent control commands and proprioceptive feedback, we verify consistency along both temporal causality and motion response: we estimate the actuation response lag via cross-correlation between commands and observed state transitions, and after lag compensation jointly evaluate directional motion agreement and target tracking error to confirm that the robot state follows the commanded action---flagging timestamp offsets, anomalous freezes, inverted responses, and corrupted control logs. For actions reconstructed from state sequences, we verify numerical and geometric consistency through forward motion integration and pose reconstruction.

\paragraph{Video--Instruction.}
To ensure strict semantic alignment between visual behavior and language annotations, we employ vision-language models (VLMs) to jointly inspect video clips and their paired instructions along five axes: manipulated objects, action semantics, spatial relations, execution order, and task completion. Long-horizon episodes are decomposed into subtask segments for fine-grained verification, with ambiguous clips adjudicated via multi-VLM cross-validation. Samples whose mismatch stems from annotation errors undergo video-grounded re-captioning, whereas clips exhibiting execution failures or insufficient visual evidence are independently flagged for review.

\subsubsection{Trajectory and Segment Selection}
\label{sec:data_selection}

Generic kinematic or quality thresholds cannot capture domain-specific task semantics, and naively truncating low-motion segments risks discarding valid behaviors. We therefore apply tailored trajectory and segment curation rules across key domains and data sources.

\paragraph{Driving.}
Leveraging ego-vehicle speed, surrounding traffic agents, and traffic-signal state changes, we distinguish redundant idling from semantically valid stops such as yielding, waiting for pedestrians, and stopping at red lights. For simple scenarios such as constant-velocity straight-line cruising, rather than discarding segments during curation solely for low motion variance, we retain them and control their training proportion through downsampling at the data-sampling stage.

\paragraph{Manipulation.}
Jointly inspecting end-effector trajectories, gripper transitions, and object states, we trim pre-task setup periods and post-task idle tails while explicitly preserving subtle yet contact-critical phases---including pre-grasp fine alignment, gripper closure, and stable object holding.

\paragraph{VLN-CE.}
Cross-referencing executed paths against language instructions and target locations, we filter out sustained collisions, stalls, and off-instruction deviations, while using goal-arrival criteria to distinguish navigation-failure stalls from valid stopping actions at the destination.

\paragraph{IVPA.}
We employ TransNet V2 to detect shot boundaries and visual discontinuities in internet videos, splitting trajectories at cuts or visual-tracking dropouts and strictly excluding any training window that spans a discontinuity. When local camera-pose or action estimates are unreliable while visual continuity remains intact, we mask only the corresponding action supervision and retain the continuous video frames for visual dynamics prediction.
\FloatBarrier

\clearpage
\section{Experiments}
\label{sec:experiments}

\subsection{Implementation Details}
\label{sec:training_recipe}
\begingroup
\setlength{\intextsep}{4pt}
We pretrain ORIGIN-0 end-to-end from scratch on the corpus described in Section~\ref{sec:data} (\autoref{tab:data_collections}).
For zero-shot driving evaluation, we exclude Argoverse~2 and WOD-E2E from pretraining and split PhysicalAI-AV by country, holding out Latvia, Hungary, and Bulgaria.

\paragraph{Multi-Target Training.}
Observation windows in the same batch can carry different sets of action labels.
A mobile dual-arm robot, for example, can provide five targets at once.
Each arm provides an end-effector (EEF) pose and a vector of joint angles, and the mobile base provides a pose.
The action decoder queries each target separately, sharing the latent state $\mathbf{s}_t$ and latent action $\mathbf{a}_t$ across all queries for a given interval.
If a window contains only EEF labels, we compute its reconstruction loss on the EEF targets alone.

\paragraph{Action Reconstruction Loss.}
We mask invalid coordinates at each action timestamp in \autoref{eq:flow-matching}.
We first average the error for each coordinate over its valid timestamps, then average over valid coordinates in the window, and finally over action-labeled windows in the global batch.
Each labeled window thus has equal weight regardless of its action sampling rate or number of targets.
Windows without action labels contribute only to latent state and latent action prediction.

\paragraph{Target Embeddings.}
The shared action decoder uses $\mathbf{e}_{\mathrm{tgt}}(g)$ in \autoref{eq:action-query} to distinguish action spaces and robot configurations.
We assign separate embeddings to end-effector, mobile base, high-speed, and low-speed pose targets.
Different arm configurations use distinct joint embeddings even when they have the same number of joints.
For dual-arm robots, we add a left or right arm embedding to both end-effector and joint targets.
We share the joint embedding across datasets for the same arm configuration and side (\autoref{fig:recipe_embeddings}).

\begin{figure}[!ht]
    \centering
    \includegraphics[width=0.95\linewidth]{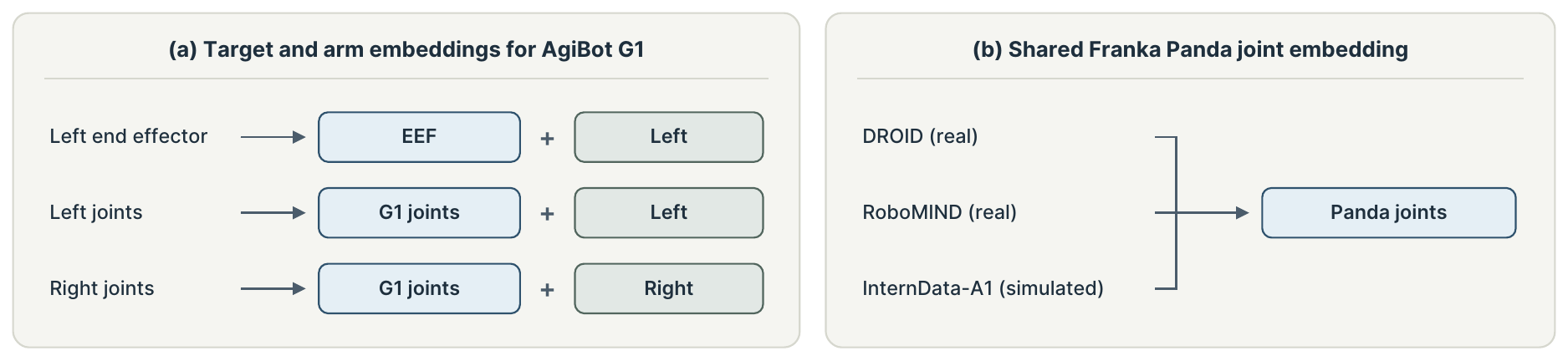}
    \caption{\textbf{Composing and sharing target embeddings.}
    AgiBot G1 and Franka Panda both have seven joints per arm and use distinct joint embeddings.
    (a) The plus sign denotes vector addition. (b) Real and simulated demonstrations of the Panda share the same joint embedding.}
    \label{fig:recipe_embeddings}
\end{figure}

\paragraph{Optimization and Batch Construction.}
To balance computation across processes, we sort 64 candidate windows by estimated visual token count.
We take one window from each end of the sorted list to form a pair and repeat until the list is empty.
We shuffle the resulting 32 pairs and assign one pair to each process per step.
\autoref{tab:recipe_optimization} summarizes the optimization settings.

\begin{table}[!ht]
    \centering
    \caption{\textbf{Optimization settings for cross-domain joint pretraining.}
    Both learning rates follow a linear warmup for 1,000 steps and remain constant thereafter.}
    \label{tab:recipe_optimization}
    \small
    \setlength{\tabcolsep}{5pt}
    \renewcommand{\arraystretch}{1.1}
    \begin{tabularx}{\linewidth}{@{}l>{\raggedright\arraybackslash}X@{}}
        \toprule
        \textbf{Hyperparameter} & \textbf{Setting} \\
        \midrule
        Loss Weight & 1.0 for each term in \autoref{eq:training-objective} (action reconstruction, latent state prediction, and latent action prediction) \\
        Learning Rate & $2\times10^{-4}$ for the latent action predictor and $2\times10^{-5}$ for all other modules \\
        Optimizer & AdamW, $\beta_1=0.9$, $\beta_2=0.95$, weight decay 0.01, global gradient norm limit 30 \\
        Global Batch & 1,536 windows of 15 frames each, no gradient accumulation \\
        Precision and Parallelism & BF16 mixed precision with DeepSpeed ZeRO-2 \\
        Weight Averaging & FP32 exponential moving average (EMA) with a maximum decay of 0.999 \\
        \bottomrule
    \end{tabularx}
\end{table}

\FloatBarrier
\endgroup
\paragraph{Temporal Sampling.}
We sample 15 frames per window and vary the time between successive observations while retaining all valid action labels between frames.
The base interval is 1\,s for manipulation and 0.5\,s for the other domains.
For each window, we draw a multiplier of $1$, $2$, or $3$ with probabilities 50\%, 25\%, and 25\%, respectively, and apply it to all 14 intervals.
The resulting windows span 14, 28, or 42\,s for manipulation and 7, 14, or 21\,s for the other domains.

\begin{figure}[t]
    \centering
    \includegraphics[width=\linewidth]{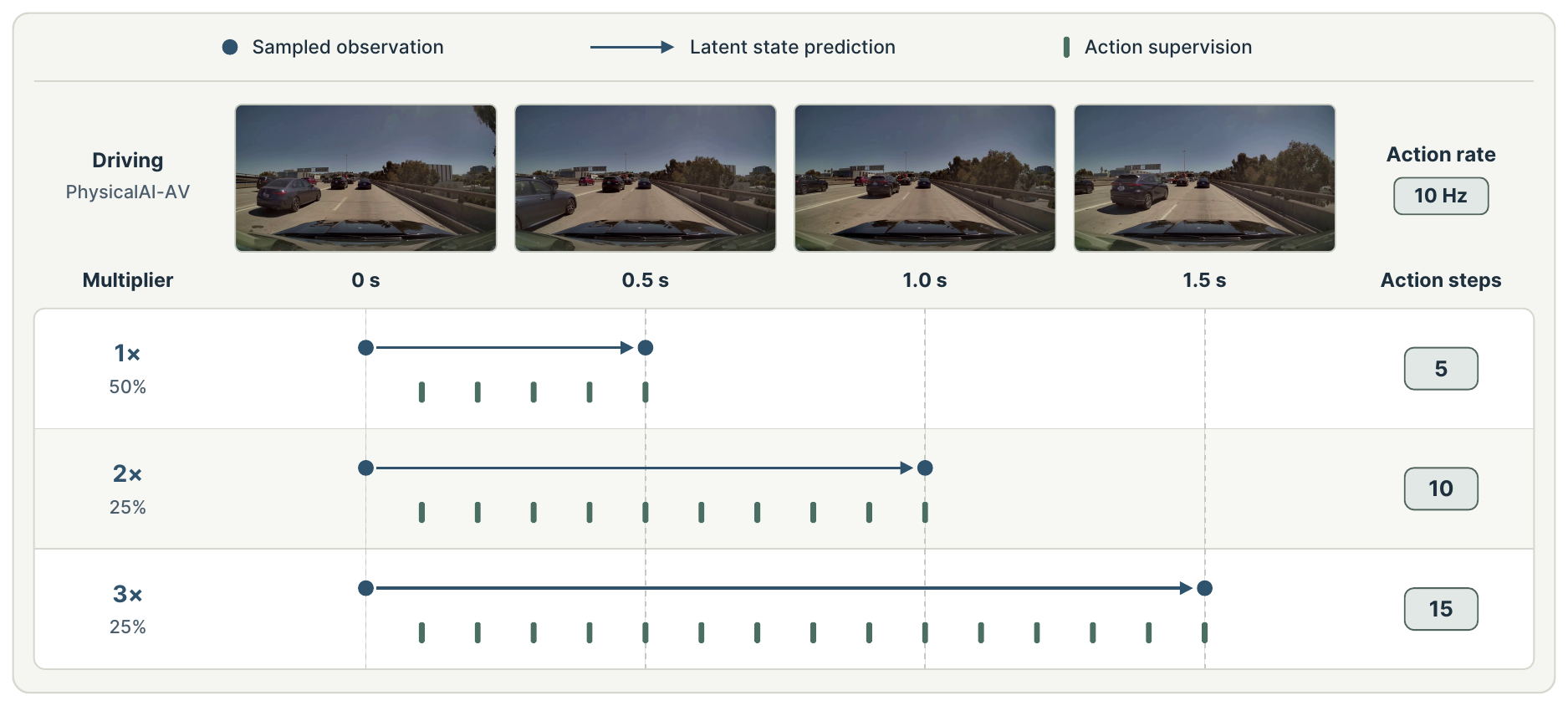}
    \caption{\textbf{Observation intervals and action supervision.}
    Each row shows the first transition from the same starting frame of a driving sequence.
    The percentages give the sampling probability of each multiplier.
    Blue dots mark sampled observations, and arrows indicate predictions of the next latent state.
    Each green tick marks one supervised action timestamp. At 10\,Hz, intervals of 0.5, 1.0, and 1.5\,s contain 5, 10, and 15 action steps, respectively.}
    \label{fig:recipe_temporal}
\end{figure}

\paragraph{Learning Dynamics across Time Scales.}
For each pair of consecutive observations, the inverse dynamics encoder infers a latent action $\mathbf{a}_t$ from the two endpoint states $\mathbf{s}_t$ and $\mathbf{s}_{t+1}$.
The forward dynamics model uses $\mathbf{s}_t$ and $\mathbf{a}_t$ to predict $\mathbf{s}_{t+1}$.
Over the full 1.5\,s clip in~\autoref{fig:recipe_temporal}, sampling every 0.5\,s yields three successive state transitions, while sampling only the first and last frames requires the model to predict the latent state 1.5\,s ahead in a single step.

\paragraph{Action Supervision within Each Interval.}
The action decoder issues a query for each available target at every valid action timestamp in $(\tau_t,\tau_{t+1}]$.
For the example illustrated in~\autoref{fig:recipe_temporal}, the decoder reconstructs three chunks of five action steps each with 0.5\,s intervals; while with a 1.5\,s interval, it reconstructs all 15 steps in one chunk.

\paragraph{Joint Training across Sampling Rates.}
Consecutive observations are always one position apart in the sampled sequence, even when the elapsed time varies.
The World Transformer (WoT) computes rotary embeddings from observation timestamps in seconds (\autoref{eq:time-rope}).
The latent action predictor conditions on the actual duration $\Delta\tau_t=\tau_{t+1}-\tau_t$, and the action decoder embeds the offset $\tau_{t,k}-\tau_t$ for each query (\autoref{eq:action-query}).
For example, the action at 1.2\,s in \autoref{fig:recipe_temporal} falls 0.2\,s into the third short interval or 1.2\,s into the single long interval.
Encoding physical time lets the model handle arbitrary observation intervals and vary the number of queries with the action sampling rate.
After temporal alignment within each episode (Section~\ref{sec:data_temporal}), we can mix trajectories with different video frame rates and action sampling rates in a single batch without further resampling to a common rate.

\begin{figure}[!ht]
    \centering
    \includegraphics[width=\linewidth]{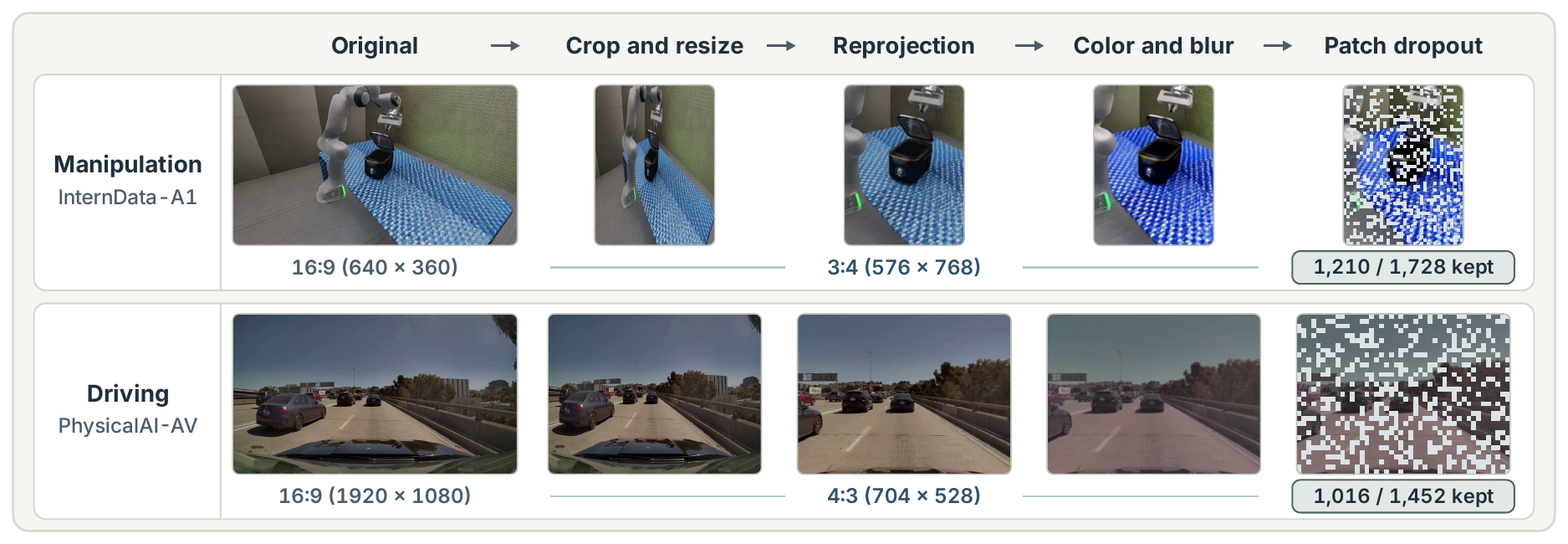}
    \caption{\textbf{Visual augmentation and patch token dropout.}
    Each row follows one frame through all four operations. The top row uses an equidistant fisheye projection and the bottom row uses a pinhole projection.
    Gray squares mark $16\times16$ patches whose tokens are dropped. When dropout is active at the start of training, approximately 70\% of patch tokens enter WoT.}
    \label{fig:recipe_augmentation}
\end{figure}

\clearpage
\paragraph{Visual Augmentation and Input Dropout.}
For each camera, we apply the same geometric and photometric transformations to all frames in a window (\autoref{fig:recipe_augmentation}).
After cropping, resizing, or reprojection, we update the camera intrinsics and distortion parameters so that the rays in \autoref{eq:image-token} correspond to the transformed pixels.
We also vary which inputs the model receives while retaining the corresponding action labels (\autoref{tab:recipe_augmentation}).

\begin{table}[!ht]
    \centering
    \caption{\textbf{Visual augmentation and input dropout during pretraining.}}
    \label{tab:recipe_augmentation}
    \small
    \setlength{\tabcolsep}{5pt}
    \renewcommand{\arraystretch}{1.1}
    \begin{tabularx}{\linewidth}{@{}l>{\raggedright\arraybackslash}X@{}}
        \toprule
        \textbf{Vision} & \textbf{Sampling and Augmentation} \\
        \midrule
        Crop and Resize & Retain 80--100\% of the image area. Sample area uniformly in $[256^2,720^2]$ pixels and aspect ratio log-uniformly in $[9/16,16/9]$. Round both sides to multiples of 16. \\
        Reprojection & Reproject calibrated views with probability 0.5. Choose pinhole or equidistant fisheye with equal probability, with angular limits of $70^\circ$ and $80^\circ$, respectively. Sample the four fisheye coefficients uniformly from $[-0.10,0.15]$, $[-0.02,0.02]$, $[-0.004,0.004]$, and $[-0.0008,0.0008]$. \\
        Color and Blur & With probability 0.8, jitter brightness (factor 0.95--1.25), contrast and saturation ($\pm0.4$), and hue ($\pm0.1$). Apply $9\times9$ Gaussian blur ($\sigma\in[0.1,2.0]$) with probability 0.5. \\
        Primary View & Prefer calibrated cameras and break ties randomly per trajectory. Keep the same primary view throughout the window. \\
        Auxiliary View & Retain the primary manipulation view. Keep each auxiliary view independently with probability 0.5. Mask the Pl\"ucker rays of auxiliary views for embodied manipulation with probability 0.9 while retaining RGB. \\
        Patch Dropout & For the first 250 steps, enable dropout with probability 0.7 per forward pass. When active, drop 30\% of patch tokens independently per frame and view. Then decay both values to zero by step 3,500 on a cosine schedule. \\
        \midrule
        \textbf{Other Modalities} & \textbf{Sampling and Dropout} \\
        \midrule
        Proprioception & Mask each target's pose with probability 0.9 per frame in the encoder and its reference pose with probability 0.5 per interval in the decoder. \\
        Language & Randomly select one semantically equivalent language instruction per window. For driving windows with time-varying instructions, mask the entire sequence of instructions with probability 0.25. \\
        Goal Point & Enable goal conditioning for half of eligible windows, then mask the goal independently in each frame with probability 0.1. Select a point 10\,m or 80\,m ahead along the trajectory, depending on the configuration. \\
        \bottomrule
    \end{tabularx}
\end{table}
\FloatBarrier

\subsection{Experimental Setup}

\subsubsection{Autonomous Driving}

\paragraph{WOD-E2E.}

The Waymo Open Dataset for End-to-End Driving (WOD-E2E)~\citep{wode2e} establishes a benchmark for evaluating open-loop planning in long-tail driving scenarios across $1,505$ test segments. At both $3$\,s and $5$\,s horizons, the Rater Feedback Score (RFS) evaluates each predicted trajectory against three human-rated references and is averaged across $11$ scenario categories on the leaderboard; we additionally report average displacement error (ADE) relative to the highest-rated trajectory at both horizons. Whereas pretraining learns single-step forward dynamics conditioned on observation-inferred latent actions, we bridge the gap to multi-step open-loop planning by fine-tuning on two-step rollouts, where the model feeds its own predicted latent action with probability $0.5$ (and the inferred latent action otherwise), alongside a separate loss supervising a five-second trajectory rolled out entirely from the predicted latent actions. At inference, the model autoregressively predicts ten half-second action chunks, which are composed into a five-second trajectory and resampled at $4$\,Hz to produce the $20$ submitted waypoints.

\paragraph{AlpaSim.}

For closed-loop end-to-end driving evaluation, we test ORIGIN-0 in the AlpaSim simulator~\citep{alpasim} with the official $441$-scene validation split, rolling out each scene for $20$\,s at $10$\,Hz physics resolution. A goal point at $80$\,m derived from the navigation path is taken as the instruction input. To faithfully examine the effectiveness of action-centric pretraining, we refrain from employing heavy post-training techniques: starting from the pretrained weight of ORIGIN-0, we freeze all modules except the action decoder and fine-tune the decoder solely on driving data with the action space of chunk-wise yaw and delta speed, so that the predicted trajectories better align with the kinematics and constraints of the driving task. Notably, the post-training dataset does not contain any driving scenarios derived from the AlpaSim simulator, so our model is evaluated under a \textit{zero-shot} setting. For each closed-loop execution in AlpaSim, the model prefills two-second historical video frames sampled at $2$\,Hz, producing five-second predicted trajectory via latent-space imagination and re-planning at $1$\,Hz. Following the official protocol, each rollout is assigned a hard-failure flag if it incurs an at-fault collision, leaves the drivable road, or exits the route corridor laterally. Otherwise, the scene score is the relative progress along the ground-truth route. We report the average scene score over all $441$ scenes together with the failure rates for at-fault collision, off-road, and lateral corridor departure.

\subsubsection{Embodied Manipulation}

\paragraph{LIBERO-Plus.}
To evaluate out-of-distribution robustness in single-arm manipulation, we test on LIBERO-Plus~\citep{liberoplus}, which extends the four standard LIBERO suites~\citep{libero} (Spatial, Object, Goal, and Long; 40 canonical tasks in total) into 10,030 perturbed task instances spanning seven controllable perturbation dimensions (21 sub-dimensions): camera viewpoint, robot initial state, language instruction, lighting, background texture, sensor noise, and object layout. To rigorously assess the generalization of our pretrained representations without adaptation to distribution shifts, we initialize from the pretrained ORIGIN-0 weights and fine-tune exclusively on the unperturbed demonstrations from the four standard LIBERO suites, then evaluate the resulting policy \textit{zero-shot} on LIBERO-Plus. Following the official benchmark protocol, we execute one rollout per task instance across all 10,030 tasks and report the average success rate.

\paragraph{RoboTwin 2.0.}
For bimanual manipulation, we evaluate on RoboTwin 2.0~\citep{robotwin}, which comprises 50 tasks on a simulated ALOHA-AgileX robot. To rigorously test the robustness of our pretrained representations, we initialize from the pretrained ORIGIN-0 weights and fine-tune across all 50 tasks using \textit{only the clean demonstrations}---totaling 2,450 training trajectories. We further apply height augmentation to end-effector trajectories with corresponding adjustments to visual observations. During closed-loop execution, the model takes three-view RGB images, proprioception, camera calibration, and language instructions as input, and outputs 1\,s action chunks executed at 15\,Hz. Following the benchmark protocol, we evaluate the policy under two settings: \textit{clean} (standard scenes with seen instructions) and \textit{random} (unseen instructions with randomized backgrounds, lighting, tabletop clutter, and table heights). We run 100 trials per task under each setting (10,000 trials in total) and report the average success rate across both settings.

\paragraph{RoboDojo.}
To evaluate generalist robotic manipulation, we test on RoboDojo~\citep{robodojo}, a simulation suite comprising 42 bimanual tasks across five challenging dimensions: generalization, memory, precision, long-horizon execution, and open-vocabulary instruction following. Built in NVIDIA Isaac Sim, the environment features dual ARX X5 arms controlled at 25\,Hz. We initialize our policy from the pretrained ORIGIN-0 weights and fine-tune it on the RoboDojo demonstration episodes. For memory-dependent tasks, we augment the input with extended historical context. Because ORIGIN-0 performs autoregressive next-latent prediction grounded by physical-time positional encodings, it can ingest historical observations at \textit{arbitrary temporal positions}---a capability that conventional fixed-window models fundamentally lack. Building on this flexibility, we extend the memory horizon during both post-training and inference by conditioning the policy on a combination of dense recent frames and sparse long-term history. Following the official evaluation protocol, we evaluate the policy across all 42 tasks and report both the average success rate and the official average score.

\subsection{Benchmark Results}

\subsubsection{Autonomous Driving}

\begin{figure}[t]
  \centering
  \includegraphics[width=0.94\linewidth]{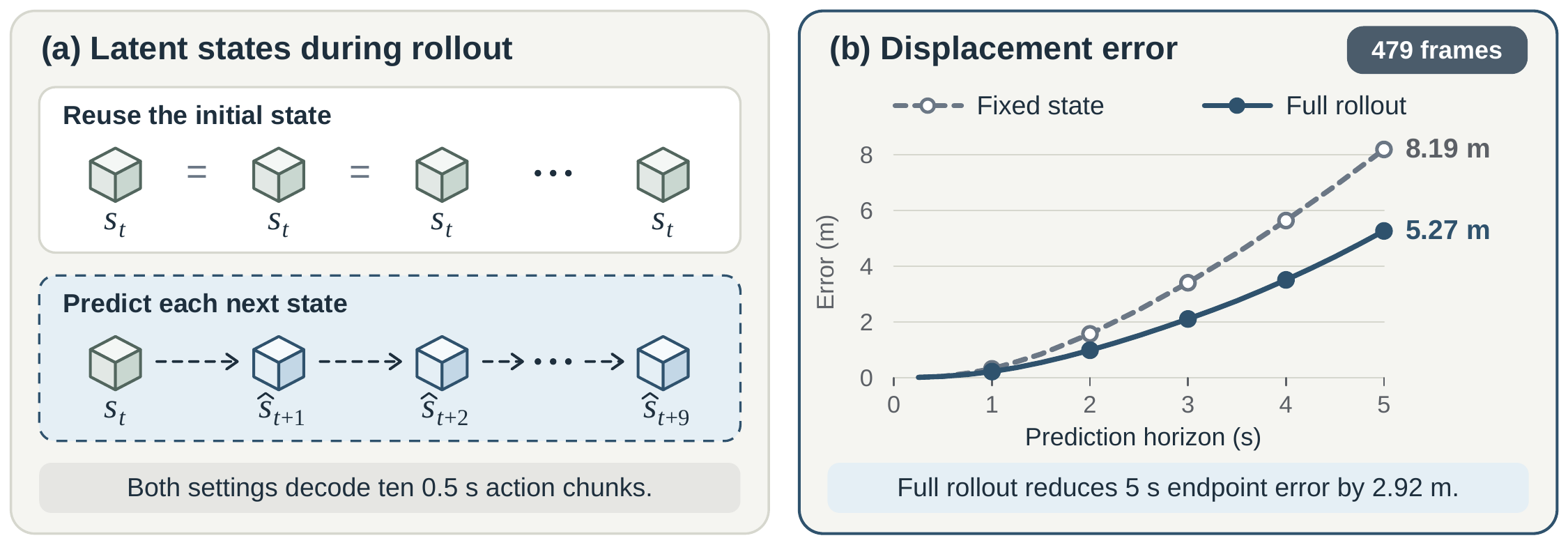}
  \caption{\textbf{Examination of latent-space rollout on the WOD-E2E validation set.}
  (a) Comparison of two experimental settings: reusing the initial state indicates repeating the action chunk predicted from the initial state ten times, while predicting each next latent state as well as latent action allows for generating full trajectory through latent-space imagination.
  (b) Mean distance to the recorded ego trajectory at each horizon with and without full latent-space rollout, averaged over $479$ frames on the WOD-E2E validation set.}
  \label{fig:wod_rollout}
\end{figure}

\paragraph{WOD-E2E.}
As shown in~\autoref{tab:wod_e2e}, ORIGIN-0 achieves an overall RFS of $8.22$ on the WOD-E2E test set and $7.50$ on the spotlight scenarios, outperforming both the 2025 challenge winner Poutine~\citep{poutine_wod} and other state-of-the-art VLA and end-to-end driving models on the leaderboard. It also attains lower prediction error relative to human-preferred trajectories, despite not being specifically tailored for open-loop planning. These results highlight the generalization ability of ORIGIN-0 in long-tail driving scenarios. To verify whether the latent states predicted by the forward dynamics module are informative, we compare decoding multi-chunk trajectories from latent-space rollouts against simply repeating the action chunk predicted from the initial state ten times. As shown in~\autoref{fig:wod_rollout}, the error reduction widens steadily with the prediction horizon: mean position error drops by 0.10\,m at 1\,s and 1.30\,m at 3\,s, while at 5\,s, the endpoint error falls from 8.19\,m to 5.27\,m---a 35.7\% reduction. These results confirm that the forward dynamics module captures meaningful scene evolution in latent space.
\begin{table}[t]
  \centering
  \caption{\textbf{Open-loop planning performance on the WOD-E2E test set.}
  We report overall and spotlight RFS as the primary metrics, along with ADE at 3\,s and 5\,s horizons as secondary metrics.
  Dashes (--) denote unavailable values.
  The \textbf{best} and \underline{second-best} results in each column are marked in bold and underline, respectively.}
  \label{tab:wod_e2e}
  \small
  \setlength{\tabcolsep}{4pt}
  \renewcommand{\arraystretch}{1.1}
  \begin{tabular*}{\linewidth}{@{\extracolsep{\fill}}@{}lcccc@{}}
    \toprule
    \multirow{2}{*}{\textbf{Method}} & \multicolumn{2}{c}{\textbf{RFS} $\uparrow$} & \multicolumn{2}{c}{\textbf{ADE (m)} $\downarrow$} \\
    \cmidrule(lr){2-3} \cmidrule(lr){4-5}
    & \textbf{Overall} & \textbf{Spotlight} & \textbf{3\,s} & \textbf{5\,s} \\
    \midrule
    EMMA~\citep{wode2e} & 7.53 & 6.60 & 1.32 & 3.02 \\
    AutoVLA~\citep{autovla}          & 7.56 & 6.94 & 1.35 & 2.95 \\
    dVLM-AD~\citep{dvlm}             & 7.63 & 6.56 & 1.28 & 3.02 \\
    Qwen-Drive-1.0~\citep{qwendrive} & 7.91 & --   & 1.19 & 2.67 \\
    Poutine~\citep{poutine_wod}      & 7.99 & 6.89 & 1.21 & 2.74 \\
    RAP~\citep{rap_wod}              & 8.04 & 7.20 & 1.17 & 2.65 \\
    NTR~\citep{ntr_wod}              & 8.05 & 7.12 & 1.17 & 2.64 \\
    DriveMA-2B~\citep{drivema_wod}   & 8.06 & \underline{7.25} & \underline{1.15} & \underline{2.62} \\
    DriveMA-4B~\citep{drivema_wod}   & \underline{8.08} & 7.17 & 1.17 & 2.67 \\
    \midrule
    \textbf{ORIGIN-0 (Ours)}         & \textbf{8.22} & \textbf{7.50} & \textbf{1.11} & \textbf{2.56} \\
    \bottomrule
  \end{tabular*}
\end{table}

\paragraph{AlpaSim.}
\begin{table*}[t]
    \centering
    \caption{\textbf{Closed-loop driving performance on AlpaSim.} \textbf{ORIGIN-0 (Pretrain)} denotes the model after large-scale action-centric pretraining. \textbf{ORIGIN-0 (Post-Train)} further incorporates driving-specific post-training for the action decoder with a new action space that better suits autonomous driving. Both are evaluated in a zero-shot manner. The \textbf{best} and \underline{second-best} results in each column are marked in bold and underline, respectively.}
    \label{tab:physical_ai_closed_loop}
    \setlength{\tabcolsep}{8pt}
    \resizebox{\textwidth}{!}{%
    \begin{tabular}{@{}lcccccc@{}}
      \toprule
      \textbf{Method}
      & \textbf{AlpaSim Score} $\uparrow$
      & \textbf{km/Incident} $\uparrow$
      & \textbf{Offroad} $\downarrow$
      & \textbf{Collision} $\downarrow$
      & \textbf{Corridor} $\downarrow$
      & \textbf{Progress} $\uparrow$ \\
      \midrule
      VaVAM~\citep{vavam} & 31.4 & 0.35
      & 15.2\% & 16.4\% &  26.6\% & 68.1 \\
      Alpamayo 1~\citep{alpamayo}
       & $56.0$ & $0.96 \pm 0.05$
      & 10.3\% & 5.4\% & 24.3\% & 75.3 \\
      Alpamayo 1.5~\citep{alpamayo}
       & $55.3$ & $0.94 \pm 0.06$
      & 11.3\% & 5.2\% & 25.4\% & 76.3 \\
      TransFuser-K1~\citep{lead, hidden, transfuser}
       & 78.4 & 1.44
      & \underline{5.8\%} & 7.0\% & \underline{3.3\%} & 84.6 \\
      \midrule
      \textbf{ORIGIN-0 (Pretrain)}
       & \underline{80.5} & \underline{1.59}
      & 7.0\% & \underline{4.9\%} & 4.1\% & \underline{87.1} \\
      \textbf{ORIGIN-0 (Post-Train)}
       & $\mathbf{85.2}$ & \textbf{2.02}
      & \textbf{4.5\%} & \textbf{4.1\%} & \textbf{2.7\%} & \textbf{88.5} \\
      \bottomrule
    \end{tabular}}
  \end{table*}

We evaluate ORIGIN-0 on AlpaSim to examine whether large-scale action-centric pretraining translates into strong closed-loop driving performance in a zero-shot manner. As shown in~\autoref{tab:physical_ai_closed_loop}, the pretrained ORIGIN-0 achieves an AlpaSim score of $80.5$, outperforming strong baselines spanning WAMs, VLAs, and specialized end-to-end driving models. This result confirms that action-centric learning across heterogeneous tasks and embodiments yields representations that transfer directly to closed-loop driving. Despite this strong pretrained performance, the general-purpose action interface used during pretraining leaves room for refinement in driving-specific control. We therefore introduce a lightweight post-training stage that fine-tunes only the action decoder in a yaw and delta-speed action space while keeping all other modules frozen. This adaptation lifts the AlpaSim score from $80.5$ to $85.2$: off-road, collision, and corridor violation rates drop by $35.7\%$, $16.3\%$, and $34.1\%$, respectively, while driving progress rises from $87.1$ to $88.5$. The resulting model attains the highest overall score among all evaluated methods, demonstrating that lightweight adaptation suffices to unlock specialized closed-loop control from frozen pretrained representations.

\subsubsection{Embodied Manipulation}

\paragraph{LIBERO-Plus.}

\begin{table*}[t]
    \centering
    \caption{%
        \textbf{Zero-shot robustness evaluation on LIBERO-Plus.}
        We report success rates (\%) across 10,030 perturbed task instances spanning seven perturbation dimensions, with policies fine-tuned exclusively on the four standard LIBERO suites.
        The \textbf{best} and \underline{second-best} results in each column are highlighted in \textbf{bold} and \underline{underline}, respectively.%
    }
    \label{tab:libero_plus}
    \small
    \setlength{\tabcolsep}{4pt}
    \renewcommand{\arraystretch}{1.15}
    \begin{tabular*}{\textwidth}{@{\extracolsep{\fill}}@{}lcccccccc@{}}
        \toprule
        & \multicolumn{7}{c}{\textbf{Perturbation Dimensions}} & \\
        \cmidrule(lr){2-8}
        \textbf{Method} & \textbf{Background} & \textbf{Camera} & \textbf{Language} & \textbf{Light} & \textbf{Layout} & \textbf{Robot} & \textbf{Noise} & \textbf{Overall} \\
        \midrule
        \multicolumn{9}{@{}l}{\textit{Vision-Language-Action Models (VLA)}} \\
        \midrule
        $\pi_0$~\citep{pi0} & 81.4 & 13.8 & 58.8 & 85.0 & 68.9 & 6.0 & 79.0 & 53.6 \\
        $\pi_0$-Fast~\citep{pi0-fast} & 73.2 & 65.1 & 61.0 & 73.2 & 68.8 & 21.6 & 74.4 & 61.6 \\
        X-VLA~\citep{xvla} & \textbf{96.0} & 23.4 & 75.7 & 88.2 & 71.8 & \textbf{89.7} & 62.7 & 71.4 \\
        $\pi_{0.5}$~\citep{pi05} & \underline{94.1} & \textbf{78.4} & 80.8 & 96.2 & \textbf{84.5} & 73.6 & \underline{89.0} & \textbf{84.4} \\
        \midrule
        \multicolumn{9}{@{}l}{\textit{World-Action Models (WAM)}} \\
        \midrule
        Fast-WAM~\citep{fastwam} & 53.7 & 16.4 & 68.9 & 78.2 & 60.7 & 44.5 & 37.7 & 51.5 \\
        OpenWAM-$\alpha$~\citep{openwam} & 87.1 & 33.8 & \textbf{88.0} & \underline{97.0} & 77.5 & 76.1 & 39.8 & 69.2 \\
        LingBot-VA~\citep{lingbotva-1} & 53.1 & 40.9 & \underline{86.4} & 82.3 & 76.2 & \underline{83.0} & 64.4 & 69.5 \\
        \midrule
        \textbf{ORIGIN-0 (Ours)} & \underline{94.1} & \underline{78.0} & 26.4 & \textbf{97.4} & \underline{81.7} & 73.2 & \textbf{96.3} & \underline{78.1} \\
        \bottomrule
    \end{tabular*}
\end{table*}

As shown in~\autoref{tab:libero_plus}, ORIGIN-0 achieves a zero-shot success rate of 78.1\% across the 10,030 perturbed task variants on LIBERO-Plus, ranking second overall behind $\pi_{0.5}$ (84.4\%) and outperforming all other WAM and VLA baselines---surpassing X-VLA (71.4\%) by 6.7 percentage points and OpenWAM-$\alpha$ (69.2\%) by 8.9 percentage points. A closer breakdown reveals a distinct capability profile. ORIGIN-0 exhibits strong resilience to visual, geometric, and physical perturbations, ranking first on lighting variations (97.4\%) and sensor noise (96.3\%, exceeding the second-best $\pi_{0.5}$ by 7.3 percentage points), while placing second on background changes (94.1\%), object layout shifts (81.7\%), and camera viewpoint perturbations (78.0\%, closely matching $\pi_{0.5}$'s 78.4\% and substantially outperforming other baselines such as OpenWAM-$\alpha$ at 33.8\%). These results indicate that action-centric pretraining learns representations that are inherently robust to perceptual and spatial domain shifts. Conversely, performance drops sharply under language perturbations (26.4\%), an expected trade-off of training from scratch without a pretrained VLM backbone; strengthening open-ended semantic generalization therefore remains a clear direction for future work.

\paragraph{RoboTwin 2.0.}
\begin{table}[!ht]
    \centering
    \caption{\textbf{Closed-loop performance on RoboTwin~2.0.}
    Each policy is trained jointly on $50$ tasks using only the clean demonstrations and evaluated without depth input.
    We report the success rates (\%) on the clean and random sets, with the average success rate over the two sets as the main metric. $N_{80}$ counts tasks with at least 80\% success on the clean set.
    The dash denotes an unreported task count.
    Sizes refer to policies or backbones ($^\dagger$). ORIGIN-0 excludes the text encoder used to cache embeddings.
    We mark the \textbf{best} and \underline{second-best} reported values in each metric column.}
    \label{tab:robotwin_results}
    \small
    \setlength{\tabcolsep}{3pt}
    \renewcommand{\arraystretch}{1.05}
    \begin{tabular*}{\linewidth}{@{\extracolsep{\fill}}llcccc@{}}
        \toprule
        & & \multicolumn{4}{c}{\textbf{Full suite (50 tasks)}} \\
        \cmidrule(lr){3-6}
        \textbf{Method} & \textbf{Size} & \textbf{Clean} & \textbf{Random} & \textbf{Avg} & $\mathbf{N}_{\mathbf{80}}$ \\
        \midrule
        \multicolumn{6}{@{}l}{\textit{Vision-Language-Action Models (VLA)}} \\
        \midrule
        GalaxeaVLA~\citep{galaxea} & 3B$^\dagger$ & 62.72 & 12.72 & 37.72 & 14 \\
        Xiaomi-Robotics-0~\citep{xiaomi0} & 4.7B & 62.86 & 18.22 & 40.54 & 15 \\
        ABot-M0~\citep{abotm0} & 4B$^\dagger$ & 57.40 & 30.36 & 43.88 & 11 \\
        X-VLA~\citep{xvla} & 0.9B & 67.96 & 20.95 & 44.46 & 24 \\
        $\pi_{0.5}$~\citep{pi05} & 3.6B & 70.66 & 46.00 & 58.33 & 20 \\
        GigaBrain-0.7~\citep{gigabrain07} & 3.5B & 66.80 & 67.92 & 67.36 & 21 \\
        \midrule
        \multicolumn{6}{@{}l}{\textit{World-Action Models (WAM)}} \\
        \midrule
        Fast-WAM~\citep{fastwam} & 6B & 77.76 & 1.92 & 39.84 & 33 \\
        X-WAM~\citep{xwam} & 5B$^\dagger$ & 69.98 & 25.84 & 47.91 & 22 \\
        4D-WAM~\citep{four_d_wam} & 5.1B$^\dagger$ & 81.50 & 41.80 & 61.65 & 31 \\
        WorldScape Policy 2.0~\citep{worldscape2} & 5B$^\dagger$ & 84.92 & 38.50 & 61.71 & \textbf{37} \\
        OpenWAM-$\alpha$~\citep{openwam} & 6B & \textbf{89.40} & 48.70 & 69.00 & -- \\
        UniWAM~\citep{uniwam} & 8B & 75.12 & 67.56 & 71.34 & 26 \\
        ViGAR~\citep{vigar} & 16B$^\dagger$ & 82.00 & 67.02 & 74.51 & 31 \\
        EWAM~\citep{ewam} & 5B+2B$^\dagger$ & 82.16 & \textbf{72.08} & \underline{77.12} & \underline{36} \\
        \midrule
        \textbf{ORIGIN-0 (Ours)} & 1.3B & \underline{85.04} & \underline{69.52} & \textbf{77.28} & \textbf{37} \\
        \bottomrule
    \end{tabular*}
\end{table}

As shown in~\autoref{tab:robotwin_results}, ORIGIN-0 achieves the highest average success rate among the compared VLA and WAM models on RoboTwin~2.0, reaching $77.28\%$ ($85.04\%$ on the clean set and $69.52\%$ on the random set). It achieves at least $80\%$ success on $37$ of the $50$ clean tasks, tying WorldScape Policy~2.0 for the highest reported task coverage ($N_{80}=37$). Notably, prior methods exhibit a pronounced trade-off between in-distribution mastery and out-of-distribution robustness: several large WAMs perform strongly on the clean set but degrade sharply under visual and geometric randomization---such as FastWAM~\citep{fastwam} ($77.76\% \rightarrow 1.92\%$), WorldScape Policy~2.0~\citep{worldscape2} ($84.92\% \rightarrow 38.50\%$), and OpenWAM-$\alpha$~\citep{openwam} ($89.4\% \rightarrow 48.7\%$)---whereas models with stronger random scores such as GigaBrain-0.7~\citep{gigabrain07} ($67.92\%$) and UniWAM~\citep{uniwam} ($67.56\%$) lag substantially in clean coverage ($N_{80}=21$ and $26$, respectively). Despite being fine-tuned solely on clean demonstrations, ORIGIN-0 achieves the strongest balance across both regimes. Remarkably, ORIGIN-0 delivers these gains with only $1.3\text{B}$ total parameters ($0.9\text{B}$ active parameters per action chunk). At a comparable parameter scale, it outperforms the $0.9\text{B}$ X-VLA~\citep{xvla} by $32.82$ percentage points in average success rate ($77.28\%$ vs.\ $44.46\%$). Against larger models, it surpasses the $3.5\text{B}$ GigaBrain-0.7 by $9.92$ points, the $6\text{B}$ OpenWAM-$\alpha$ by $8.28$ points, the $8\text{B}$ UniWAM by $5.94$ points, and the $16\text{B}$ ViGAR~\citep{vigar}---over $12\times$ its size---by $2.77$ percentage points. Together, these results show that pixel-free, action-centric pretraining learns highly transferable bimanual manipulation representations, achieving state-of-the-art closed-loop control without relying on heavy video decoders or parameter inflation.

\paragraph{RoboDojo.}
\begin{table*}[t]
    \centering
    \caption{\textbf{Closed-loop evaluation on RoboDojo across five
    capability dimensions.} Each entry reports success rate
    (\%) / score, with higher values indicating better performance.
    Baseline results are obtained from the official RoboDojo
    leaderboard~\citep{robodojo}. ORIGIN-0 results are
    averaged over three random seeds. The best and second-best
    results are marked in \textbf{bold} and \underline{underline},
    respectively.}
    \label{tab:robodojo_results}
    \small
    \setlength{\tabcolsep}{4pt}
    \renewcommand{\arraystretch}{1.15}
    \resizebox{\textwidth}{!}{
    \begin{tabular}{@{}lcccccc@{}}
        \toprule
        \textbf{Method} & \textbf{Generalization} & \textbf{Precision} & \textbf{Long-Horizon}
        & \textbf{Memory} & \textbf{Open} & \textbf{Overall} \\
        \midrule
        \multicolumn{7}{l}{\textit{Vision-Language-Action Models (VLA)}} \\
        \midrule
        % InternVLA-A1
        % & 1.84 / 2.87
        % & 0.92 / 3.00
        % & 1.17 / 4.79
        % & 1.33 / 1.58
        % & 0.17 / 0.17
        % & 1.08 / 2.48 \\
        
        GR00T-N1.7~\citep{gr00t}
        & 1.22 / 2.16
        & 0.67 / 2.54
        & 3.58 / 8.30
        & 0.89 / 1.06
        & 0.17 / 0.18
        & 1.31 / 2.85 \\

        $\pi_{0}$~\citep{pi0}
        & 2.56 / 3.95
        & 0.75 / 3.56
        & 2.00 / 6.19
        & 2.11 / 3.47
        & 0.25 / 0.25
        & 1.53 / 3.48 \\

        X-VLA~\citep{xvla}
        & 6.78 / 10.47
        & 12.00 / 18.32
        & 9.75 / 16.53
        & 3.56 / 4.76
        & 0.50 / 0.55
        & 6.52 / 10.13 \\

        InternVLA-A1.5~\citep{internvla}
        & 6.84 / 10.36 
        & 10.17 / 15.23 
        & 13.75 / 23.80 
        & 3.56 / 4.93 
        & 1.42 / 1.43 
        & 7.14 / 11.15 \\

        $\pi_{0.5}$~\citep{pi05}
        & 8.17 / 13.38
        & 5.50 / 12.40
        & 14.67 / 23.54
        & 4.67 / 5.89
        & 1.67 / 1.98
        & 6.93 / 11.44 \\

        Hy-Embodied-0.5-VLA~\citep{hy}
        & 8.39 / 11.78
        & 8.00 / 13.81
        & 14.92 / 25.74
        & 12.11 / 13.37
        & 0.58 / 0.65
        & 8.80 / 13.07 \\

        Xiaomi-Robotics-1~\citep{xiaomi1}
        & \underline{17.00} / \underline{23.55}
        & 18.83 / \underline{26.69}
        & 23.67 / 38.39
        & 6.56 / 7.81
        & \underline{3.58} / \underline{3.94}
        & 13.93 / 20.07 \\

        GalaxeaVLA (G0.5)~\citep{g05}
        & 12.83 / 18.46
        & \underline{20.42} / \textbf{28.25}
        & \textbf{32.25} / \textbf{44.12}
        & 7.33 / 8.61
        & 1.58 / 1.73
        & 14.88 / 20.23 \\

        Meituan-Robotics-0~\citep{meituan0}
        & 10.50 / 16.31
        & 11.17 / 21.24
        & 13.92 / 27.07
        & 39.22 / 39.52
        & \textbf{3.83} / \textbf{4.28}
        & 15.73 / 21.68 \\

        DM0.5
        & 10.95 / 15.78
        & 16.75 / 24.82
        & 19.50 / 33.70
        & \underline{47.44} / \underline{47.74}
        & 2.08 / 2.43
        & \underline{19.34} / \underline{24.90} \\

        \midrule
        \multicolumn{7}{l}{\textit{World-Action Models (WAM)}} \\
        \midrule

        Fast-WAM~\citep{fastwam}
        & 1.11 / 2.34
        & 0.00 / 1.96
        & 5.17 / 9.14
        & 3.44 / 3.55
        & 0.42 / 0.42
        & 2.03 / 3.48 \\

        GigaWorld-Policy-0~\citep{gigaworld}
        & 2.89 / 5.35
        & 1.83 / 6.15
        & 8.92 / 15.51
        & 2.22 / 3.46
        & 0.50 / 0.54
        & 3.27 / 6.20 \\

        X-WAM~\citep{xwam}
        & 3.33 / 7.39
        & 1.83 / 6.72
        & 9.08 / 17.47
        & 4.67 / 6.32
        & 0.25 / 0.57
        & 3.83 / 7.69 \\

        HWM-CogWAM~\citep{cogwam}
        & 9.28 / 12.78
        & 14.58 / 20.54
        & 18.17 / 27.35
        & 7.00 / 8.18
        & 2.67 / 2.86
        & 10.34 / 14.34 \\

        OpenWAM-$\alpha$~\citep{openwam}
        & 14.84 / 20.71
        & 9.25 / 18.45
        & 25.33 / 34.93
        & 9.11 / 10.41
        & 1.08 / 1.41
        & 11.92 / 17.18 \\

        MachEmbodied-U0~\citep{machembodied}
        & 8.78 / 16.08
        & 16.67 / 24.20
        & 22.25 / 36.66
        & 6.67 / 8.16
        & 3.17 / 3.78
        & 11.51 / 17.78 \\

        \midrule
        \textbf{ORIGIN-0 (Ours)}
        & \textbf{22.00} / \textbf{27.71}
        & \textbf{21.67} / 26.68
        & \underline{25.42} / \underline{39.91}
        & \textbf{48.44} / \textbf{48.73}
        & 1.08 / 1.18
        & \textbf{23.72} / \textbf{28.84} \\
        \bottomrule
    \end{tabular}
    }
\end{table*}

As presented in~\autoref{tab:robodojo_results}, ORIGIN-0 achieves the highest aggregate performance across the compared VLA and WAM baselines on RoboDojo, reaching an overall success rate of $23.72\%$ and an average score of $28.84$ (averaged over three seeds). It surpasses the strongest VLA baseline, DM0.5 ($19.34\% / 24.90$), by $4.38$ percentage points in success rate and $3.94$ points in score, while outperforming other strong VLAs such as Meituan-Robotics-0~\citep{meituan0} ($15.73\% / 21.68$) and GalaxeaVLA~(G0.5)~\citep{g05} ($14.88\% / 20.23$) by wide margins. The gap is even more pronounced against the WAM baselines: ORIGIN-0 exceeds OpenWAM-$\alpha$~\citep{openwam} ($11.92\% / 17.18$) and MachEmbodied-U0~\citep{machembodied} ($11.51\% / 17.78$) by about $12$ percentage points in success rate and over $11$ points in score. Remarkably, this compact, from-scratch System-1 model closely matches the performance of frontier models like GPT-6~Astra ($22.48\%$ success rate and $28.97$ score).

Breaking down the five capability dimensions reveals that ORIGIN-0's advantage stems from physically grounded control and long-term state retention. Specifically, ORIGIN-0 ranks first among the compared methods in \textbf{Generalization} ($22.00\% / 27.71$) and delivers highly competitive fine-grained execution in \textbf{Precision} ($21.67\% / 26.68$, ahead of GalaxeaVLA's $20.42\%$ in success rate) alongside solid \textbf{Long-Horizon} performance ($25.42\% / 39.91$). Most notably, it leads all methods in \textbf{Memory} ($48.44\% / 48.73$), edging past DM0.5 ($47.44\% / 47.74$) and outperforming all WAM baselines ($\le 9.11\%$ success rate) by more than $5\times$---directly validating the effectiveness of ORIGIN-0's long context modeling. On \textbf{Open}-vocabulary tasks ($1.08\% / 1.18$), where even VLM-backed policies remain below $4\%$ success rate, the lower score reflects the natural boundary of a pure System-1 foundation trained entirely from scratch without a pretrained VLM backbone, pointing directly toward complementary System-2 integration in future work.

\subsection{Quantitative Analysis}
% revised, hua. Dec 23:
Fundamental to both robotic manipulation and autonomous driving is the capacity to forecast future dynamics and dynamically adapt actions based on streaming observations. In this section, we comprehensively evaluate how these capabilities emerge and generalize under our RAW pretraining framework. We begin by tracing the pretraining process to reveal how model capabilities evolve from open-loop trajectory prediction across heterogeneous platforms to robust closed-loop execution (Section~\ref{sec:pretraining_performance}). We highlight a phenomenon where a single, unified model checkpoint demonstrates remarkable performance across diverse tasks, embodiments, and control modes. Furthermore, we investigate the architecture's generalization to unseen sensor configurations, showing that our explicit camera geometry encoding and data augmentation strategies are critical for zero-shot transfer (Section~\ref{sec:sensor_generalization}). Finally, through rigorous ablations, we validate the core design of our training recipe, demonstrating that jointly optimizing latent dynamics alongside action supervision significantly outperforms standard end-to-end policy pretraining (Section~\ref{sec:training_objectives}).

\subsubsection{Open- and Closed-Loop Performance throughout Pretraining}
\label{sec:pretraining_performance}
% A robot reaching for an object and a vehicle following a route both need to predict motion and revise their actions as new observations arrive.
% We track how these abilities develop throughout RAW pretraining, from open-loop trajectory prediction across embodiments to closed-loop task completion.

\begin{figure}[!ht]
    \centering
    \includegraphics[width=\linewidth]{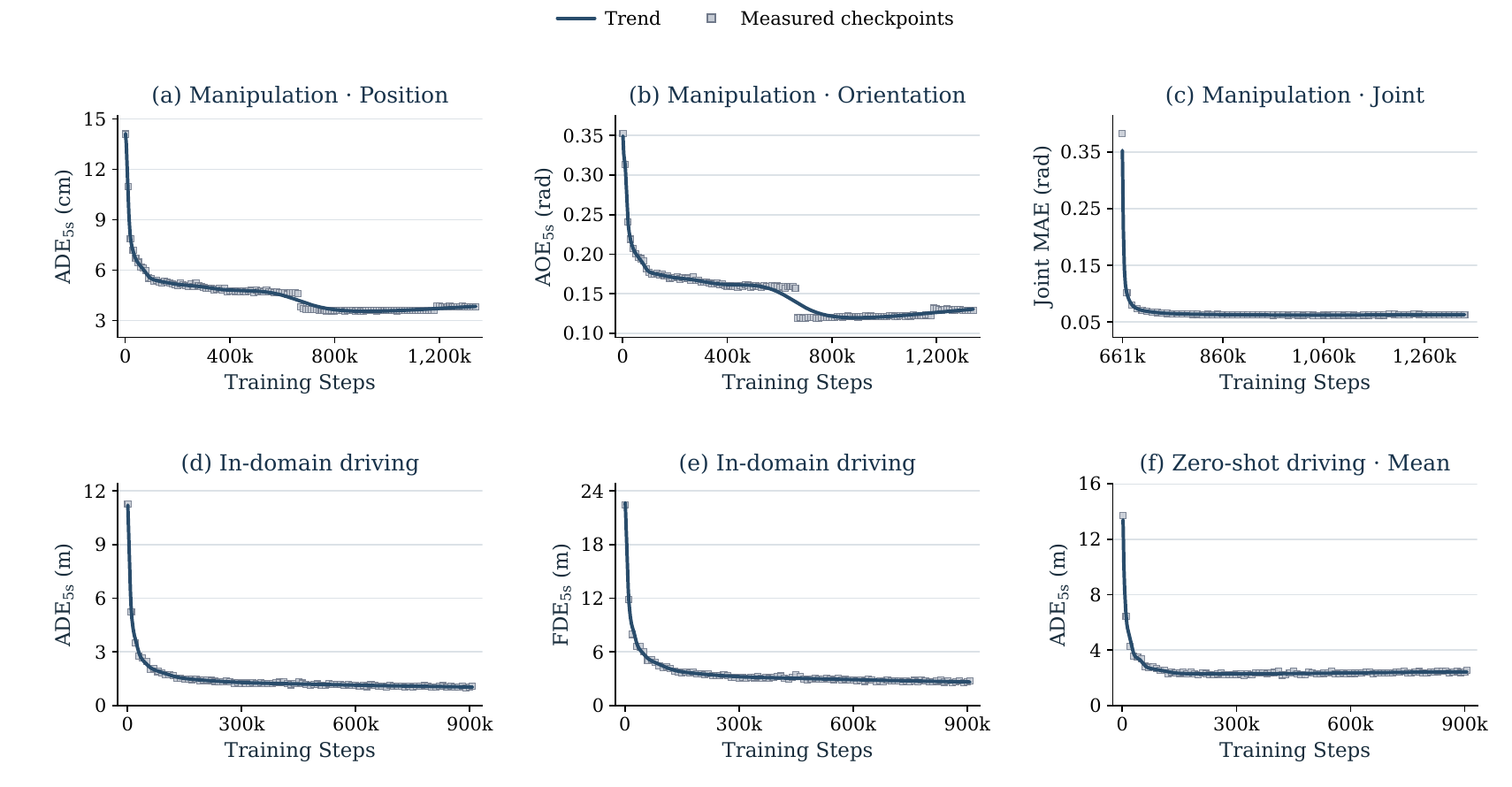}
    \caption{\textbf{Open-loop trajectory prediction throughout pretraining.}
    Panel (f) shows the mean ADE across the three zero-shot driving sets at 453 common checkpoints.
    Squares mark measurements at multiples of 10k steps and at the first and last evaluations.
    Displacement errors are in centimeters for manipulation and meters for driving. Angular errors are in radians.}
    \label{fig:pretrain_open}
\end{figure}

% \paragraph{Trajectory Prediction across Embodiments.}
% We evaluate 5\,s trajectories of the robot end effector and the ego vehicle.
% We measure the average displacement error over the horizon (ADE$_{5\text{s}}$) and the final displacement error at its endpoint (FDE$_{5\text{s}}$).
% For each group, we average equally across validation sets at checkpoints common to all sets in the group (\autoref{tab:pretrain_open} and \autoref{fig:pretrain_open}). Both ADE and FDE decrease from the first to the last evaluation on all 29 validation sets. Mean ADE falls by 73.0\% for manipulation, 90.4\% for in-domain driving, and 81.6\% for zero-shot driving.
% revised, hua. Dec 23：
\paragraph{Trajectory Prediction across Embodiments.} We evaluate 5\,s trajectories of the robot end-effector and the ego vehicle. For manipulation, we measure average displacement error (ADE$_{5\text{s}}$) and average orientation error (AOE$_{5\text{s}}$). We also report joint angle mean absolute error (Joint MAE) where available. For driving, we report ADE$_{5\text{s}}$ and final displacement error (FDE$_{5\text{s}}$). To ensure consistent comparison, we report the unweighted average across validation sets within each domain (\autoref{fig:pretrain_open}). Throughout the pretraining process, trajectory predictions exhibit continuous improvements across all 29 validation sets. Notably, from the initial to the final evaluation, the mean ADE significantly drops by 73.0\% for manipulation, 90.4\% for in-domain driving, and 81.6\% for zero-shot driving, demonstrating the powerful scalability of our representations across highly diverse embodiments. %

\begin{figure}[!ht]
    \centering
    \includegraphics[width=\linewidth]{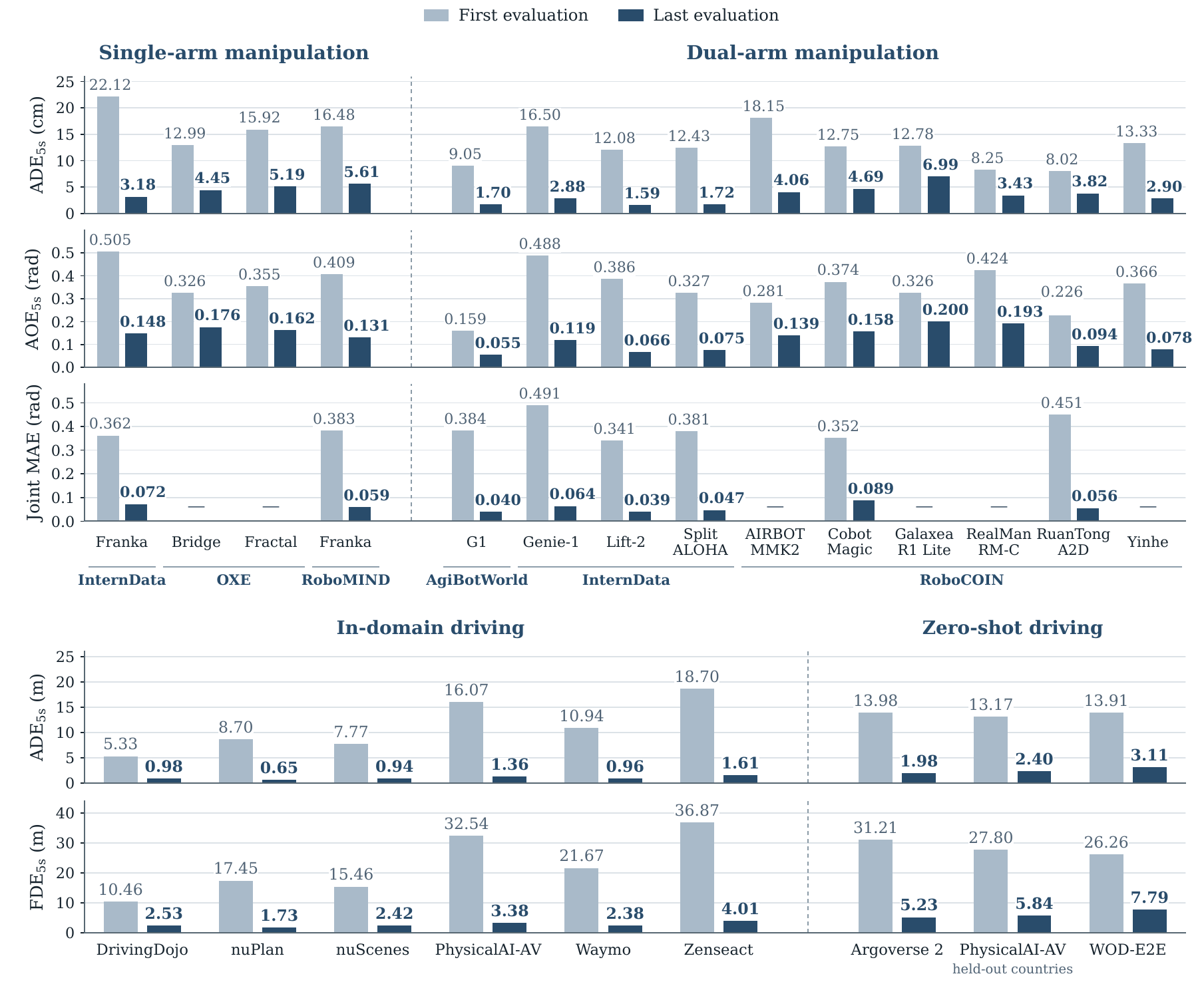}
    \caption{\textbf{Open-loop errors by robot platform and driving dataset.}
    Light and dark bars show the first and last measurements available for each metric and split.
    For each robot platform, we average equally over validation sets from the same data source.
    Dashes indicate unavailable joint angle measurements.}
    \label{fig:pretrain_reductions}
\end{figure}

% \paragraph{Consistency across platforms.}
% The gains span single-arm and dual-arm robots, different grippers, and multiple camera configurations (\autoref{fig:pretrain_reductions}).
% Mean ADE falls from 17.68 to 4.54\,cm for single-arm robots and from 12.57 to 3.49\,cm for dual-arm robots.
% Joint angle mean absolute error (MAE) decreases on all 13 sets with joint measurements, falling from 0.383 to 0.063\,rad on average (83.6\%).
% ADE also decreases by more than 80\% on each of the six in-domain driving datasets.
% revised, hua. Dev 23:
\paragraph{Consistency across Heterogeneous Platforms.} As shown in \autoref{fig:pretrain_reductions}, these predictive improvements demonstrate remarkable consistency across highly heterogeneous hardware setups, encompassing single-arm and bimanual platforms, diverse end-effectors, and varied camera configurations.

Specifically, the mean ADE drops drastically from $17.68$ to $4.54$\,cm on single-arm robots, and from $12.57$ to $3.49$\,cm on dual-arm systems. Across all 20 manipulation validation sets, mean AOE decreases by 63.4\%, from $0.353$ to $0.129$\,rad. Beyond end-effector tracking, proprioceptive state predictions show similar reliability. Joint MAE uniformly decreases across all 13 applicable robotic datasets, improving by 83.6\% (from $0.383$ to $0.063$\,rad on average). For autonomous driving, ADE decreases by more than 80\% on each of the six in-domain datasets and by more than 77\% on each of the three zero-shot evaluation sets.

% \paragraph{Zero-Shot Driving across Datasets and Countries.}
% Given a navigation goal, the pretrained policy predicts a trajectory without any fine-tuning on the target dataset or country.
% For dataset-level transfer, we exclude Argoverse~2~\citep{argoverse2} and WOD-E2E~\citep{wode2e} from this pretraining run.
% Pretraining includes the Perception data from the Waymo Open Dataset~\citep{waymoopen}.
% We evaluate the pretrained policy on a WOD-E2E validation subset. \autoref{tab:wod_e2e} reports test results after fine-tuning.
% For geographic transfer, we split PhysicalAI-AV~\citep{physicalaiav} by country of collection.
% We use trajectories from 22 countries for pretraining and reserve all 1,578 clips from Latvia, Hungary, and Bulgaria for evaluation.
% The PhysicalAI-AV pretraining and zero-shot splits share \textit{neither countries nor trajectories}.
% Most of the zero-shot improvement occurs early (\autoref{fig:pretrain_zero_shot}).
% By 100k updates, mean ADE across the three sets has fallen from 13.70 to 2.55\,m, close to the final mean of 2.52\,m.
% On WOD-E2E, ADE falls from 13.91 to 3.11\,m and FDE from 26.26 to 7.79\,m.
% The final ADE reaches 1.98\,m on Argoverse~2 and 2.40\,m in the held-out countries of PhysicalAI-AV.
% revised, hua. Dec 23.
\paragraph{Zero-Shot Generalization across Datasets and Geographies.}  Building upon the robust consistency observed across embodiments and platforms, we further evaluate ORIGIN-0's out-of-distribution transfer capabilities. Specifically, we investigate whether the pretrained representations can generalize to completely unseen sensor configurations and environments without any target-domain fine-tuning.

For dataset-level transfer, we deliberately exclude Argoverse 2~\citep{argoverse2} and the WOD-E2E dataset~\citep{wode2e} from the pretraining corpus due to their significant difference in camera configurations compared with other datasets. For geographic transfer, we partition the PhysicalAI-AV~\citep{physicalaiav} dataset strictly by country: we pretrain on 22 countries while entirely holding out all 1,578 clips from Latvia, Hungary, and Bulgaria, ensuring absolutely zero geographic or trajectory overlap between training and evaluation.

\begingroup\clubpenalty=10000
Remarkably, the model rapidly acquires zero-shot capabilities early in the pretraining process (\autoref{fig:pretrain_open}f). Within just 100k updates, the mean ADE across the three zero-shot evaluation sets plummets from $13.70$ to $2.55$\,m, rapidly approaching its final converged ADE of $2.52$\,m. The final ADE across the three held-out countries of PhysicalAI-AV is $2.40$\,m. This strong zero-shot generalization extends seamlessly to unseen datasets, with the final ADE reaching an impressive $1.98$\,m on Argoverse~2. Similarly, on the WOD-E2E validation subset, the zero-shot ADE and FDE drastically fall from initial values of $13.91$ and $26.26$\,m to $3.11$ and $7.79$\,m respectively, establishing a powerful predictive foundation for subsequent downstream fine-tuning (detailed in \autoref{tab:wod_e2e}).\par
\endgroup

% \FloatBarrier
% We next ask whether better motion prediction translates into better decisions as the agent interacts with its environment.
% In AlpaSim~\citep{alpasim}, the policy predicts a 5\,s trajectory from the navigation goal and replans once per second.
% We average the scene score over 441 validation scenes.
% The score measures route progress and assigns zero to a rollout with an at-fault collision, a departure from the road, or a departure from the route corridor.
% Pretraining uses no scenes from the simulator.
% For manipulation, ORIGIN-0 jointly learns to predict end-effector poses (EEF) and joint positions (Joint).
% We include a small set of demonstrations provided by the manipulation benchmarks to help the policy adapt to each robot's action space and observation distribution.
% In the training data for the selected checkpoint, the four benchmark families contribute 3.10M of the 378.61M indexed manipulation samples in our analysis (0.82\% by count).
% This mixture includes only clean demonstrations from RoboTwin~2.0~\citep{robotwin} and no separate set of perturbed LIBERO-Plus~\citep{liberoplus} demonstrations.
% We evaluate each manipulation checkpoint directly on LIBERO~\citep{libero}, LIBERO-Plus~\citep{liberoplus}, RoboTwin~2.0~\citep{robotwin}, and RoboDojo~\citep{robodojo}.
% Switching benchmarks or control modes requires no mid-training or post-training.
% To limit evaluation cost, we sample subsets evenly across tasks. For LIBERO-Plus, we balance the subset across combinations of task suite and perturbation type.
% Revised, hua. Dec 23
\paragraph{Closed-Loop Evaluation across Tasks.} Here, we investigate whether accurate open-loop trajectory prediction translates into robust closed-loop control. To this end, we track the closed-loop performance across both autonomous driving and robotic manipulation throughout the pretraining phase.  For driving, we evaluate the policy in the AlpaSim simulator~\citep{alpasim} under a strictly zero-shot setting (no simulator scenes were seen during pretraining). We report the average scene score across 441 official validation scenes, which rewards route progress while strictly penalizing collisions and road departures.
For manipulation, we evaluate a single, unified policy—which jointly predicts end-effector poses and joint positions—directly across five benchmarks, namely LIBERO~\citep{libero}, LIBERO-Plus~\citep{liberoplus}, RoboTwin~2.0 (Clean)~\citep{robotwin}, RoboTwin~2.0 (Clean2Random), and RoboDojo~\citep{robodojo}. Crucially, this unified evaluation requires no benchmark-specific post-training or mode switching. The model adapts to heterogeneous action spaces using only a microscopic fraction of in-domain demonstrations (merely $0.82\%$ of the pretraining mixture).

\begin{figure}[!ht]
    \centering
    \includegraphics[width=\linewidth]{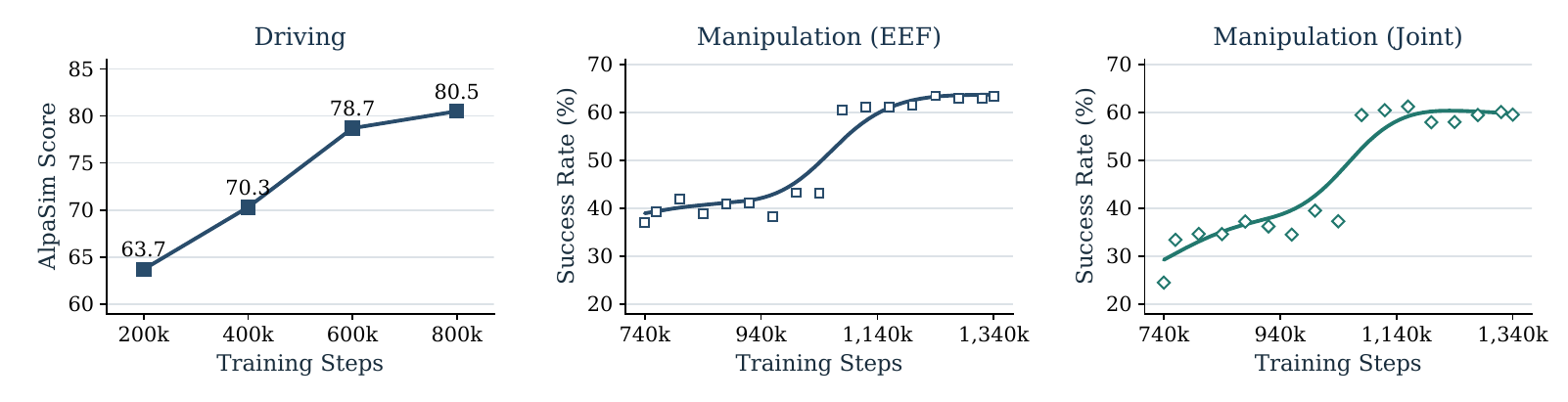}
    \caption{\textbf{Closed-loop performance throughout pretraining.}
    The left panel connects four measured AlpaSim scores. The center and right panels show mean success under EEF and Joint control across the benchmarks in \autoref{fig:pretrain_benchmarks}.
    Both control modes are evaluated at the same 61 checkpoints.
    Markers show measurements at multiples of 40k steps and at both endpoints.}
    \label{fig:pretrain_closed}
\end{figure}

Furthermore, to ensure rigorous out-of-distribution evaluation, we utilize exclusively clean demonstrations for RoboTwin and strictly exclude any perturbed data for LIBERO-Plus. To manage evaluation costs, we track performance on uniformly balanced sub-sampled tasks.
As pretraining progresses, we observe a \textbf{steady emergence of closed-loop success across all domains} (\autoref{fig:pretrain_closed}), demonstrating that scaling action-centric latent dynamics directly drives the acquisition of complex, interactive physical skills.

\begin{figure}[!ht]
    \centering
    \includegraphics[width=.247\linewidth]{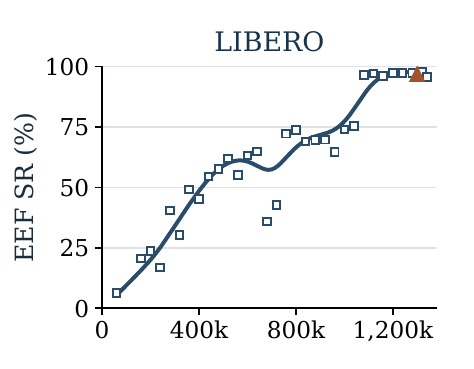}\hfill
    \includegraphics[width=.247\linewidth]{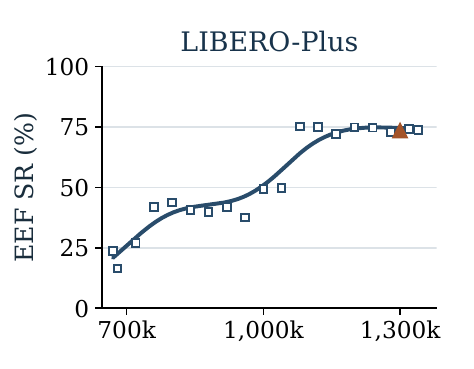}\hfill
    \includegraphics[width=.247\linewidth]{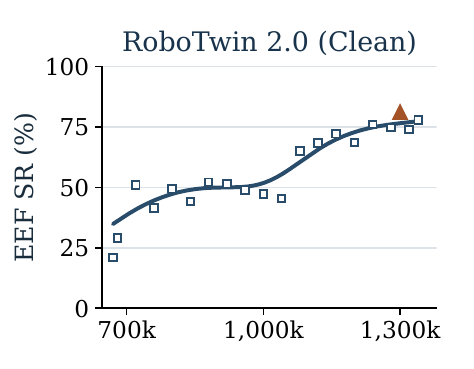}\hfill
    \includegraphics[width=.247\linewidth]{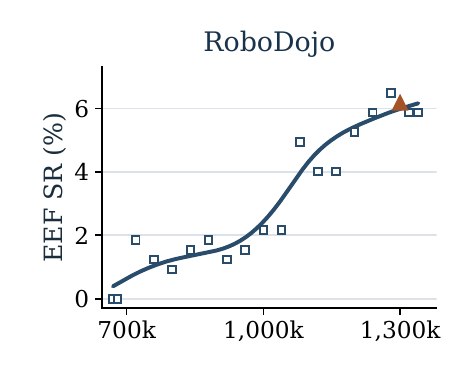}
    \par\smallskip
    \includegraphics[width=.247\linewidth]{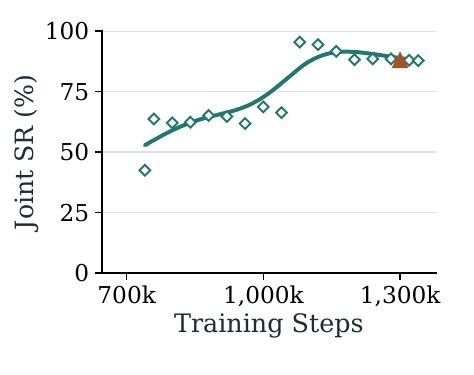}\hfill
    \includegraphics[width=.247\linewidth]{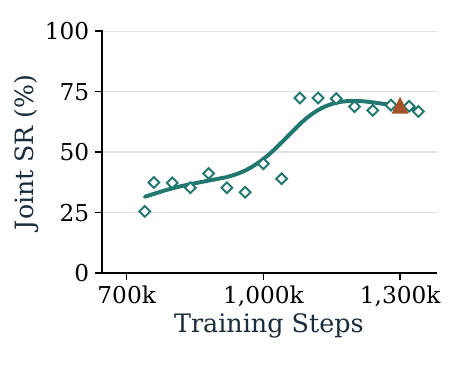}\hfill
    \includegraphics[width=.247\linewidth]{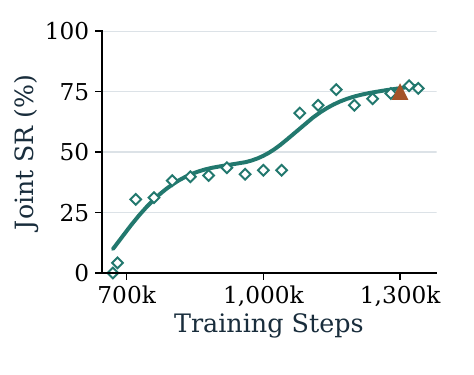}\hfill
    \includegraphics[width=.247\linewidth]{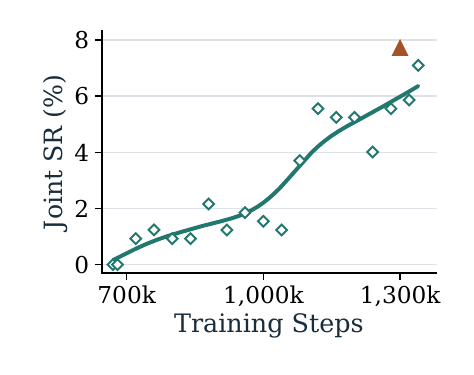}
    \caption{\textbf{Success rate (SR) by manipulation benchmark and control mode.}
    Squares and diamonds mark measurements at multiples of 40k steps and at both endpoints.
    Triangles mark the same 1,300k checkpoint in every panel.}
    \label{fig:pretrain_benchmarks}
\end{figure}

% \paragraph{Mutual Progress of Open-Loop and Closed-Loop Performance.}
% Closed-loop performance improves in both domains (\autoref{fig:pretrain_closed}).
% From 200k to 800k steps, mean in-domain driving FDE decreases from 3.56 to 2.64\,m and the AlpaSim score rises by 16.8 points, from 63.7 to 80.5 (\autoref{tab:pretrain_driving}).
% For manipulation, the policy continues to improve in closed loop even after open-loop error stabilizes.
% Across the 61 checkpoints from 740k to 1,340k steps, mean ADE stays within 3.58--3.87\,cm.
% Over the same interval, mean success rises from 37.0\% to 63.3\% under EEF control and from 24.5\% to 59.5\% under Joint control.
% \autoref{fig:pretrain_benchmarks} shows how these gains vary across benchmarks and control modes.
% Revised, hua. Dec 23
\paragraph{Evolution of Open- and Closed-Loop Performance.} Throughout the pretraining process, we evaluate the relationship between open-loop tracking metrics and closed-loop execution capabilities (\autoref{fig:pretrain_closed}). In the driving domain, the two metrics align closely. Between 200k and 800k training steps, the mean in-domain FDE decreases from $3.56$ to $2.64$\,m, while the AlpaSim closed-loop score concurrently rises by $16.8$ points (from $63.7$ to $80.5$).
In the manipulation domain, closed-loop capabilities demonstrate sustained improvements across 61 checkpoints evaluated between 740k and 1.34M steps (\autoref{fig:pretrain_benchmarks}). Over this interval, the mean closed-loop success rate increases substantially: from $37.0\%$ to $63.3\%$ under end-effector control, and from $24.5\%$ to $59.5\%$ under joint control.

\FloatBarrier
% \paragraph{One Checkpoint across Tasks and Control Modes.}
% We rank the 61 checkpoints by mean success across the four benchmarks and both control modes.
% We use RoboTwin-Clean for checkpoint selection and evaluate Clean-to-Random (C2R) transfer separately. 
% The 1,300k checkpoint ranks first at the success rate of 62.12\% (\autoref{tab:pretrain_manipulation}).
% Across both control modes, this checkpoint achieves a mean success rate of 71.27\% on LIBERO-Plus under changes in scene appearance and camera viewpoint.
% On RoboTwin C2R, where scenes are randomized and the policy receives unseen instructions, the success rate reaches 47.15\%.
%Revised, hua. Dec 23.
\paragraph{Simultaneous Generalization across Tasks and Control Modes.} Building upon the sustained closed-loop improvements, we evaluate whether a single model checkpoint can master diverse manipulation tasks across benchmarks without benchmark-specific adaptation. The $1.3$M-step checkpoint emerges as the most robust unified policy, achieving an average success rate of $59.12\%$ across all five benchmarks (\autoref{tab:pretrain_manipulation}). Crucially, this single model checkpoint excels simultaneously under both end-effector (EEF) and joint position control. It also demonstrates strong out-of-distribution transfer, averaging $71.27\%$ success on LIBERO-Plus under severe visual variations, and reaching $47.15\%$ on RoboTwin Clean2Random (C2R) when faced with randomized scenes and unseen instructions. These results confirm that ORIGIN-0 acquires highly generalized representations, enabling one unified model to handle heterogeneous tasks, environments, and control modes.

\begin{table}[!ht]
    \centering
    \caption{\textbf{Direct evaluation of the model checkpoint at the 1.3M training step.}
    We report success rates on the evaluation subsets. The average gives equal weight to all five benchmarks.}
    \label{tab:pretrain_manipulation}
    \small
    \setlength{\tabcolsep}{3pt}
    \renewcommand{\arraystretch}{1.1}
    \begin{tabular*}{\linewidth}{@{\extracolsep{\fill}}lccc@{}}
        \toprule
        \textbf{Benchmark} & \textbf{EEF} $\uparrow$ & \textbf{Joint} $\uparrow$ & \textbf{Avg} $\uparrow$ \\
        \midrule
        LIBERO                & 96.76\% & 87.94\% & 92.35\% \\
        LIBERO-Plus           & 73.45\% & 69.10\% & 71.27\% \\
        RoboTwin 2.0 (Clean)  & 81.08\% & 74.73\% & 77.91\% \\
        RoboTwin 2.0 (C2R)    & 45.08\% & 49.21\% & 47.15\% \\
        RoboDojo              &  6.17\% &  7.72\% &  6.94\% \\
        \midrule
        Five-Benchmark Avg   & \textbf{60.51\%} & \textbf{57.74\%} & \textbf{59.12\%} \\
        \bottomrule
    \end{tabular*}
\end{table}

% \FloatBarrier

% These results show that RAW pretraining supports closed-loop decision and execution at different scales of motion.
% The driving policy adjusts its trajectory as the vehicle follows a route, and a single manipulation checkpoint controls single-arm and dual-arm robots through either action interface.

\begingroup\emergencystretch=1em
\subsubsection{Generalization across Sensor Configurations}
\label{sec:sensor_generalization}
We evaluate driving and manipulation tasks to show whether the camera geometry encoding (Section~\ref{sec:multimodal_tokens}) and augmentation strategy (Section~\ref{sec:training_recipe}) enable the model to transfer to unseen sensor configurations. % TODO: replace "Section~4.1" with \autoref{<label of Sec. 4.1>}
\endgroup

\begin{figure}[t]
    \centering
    \includegraphics[width=\linewidth]{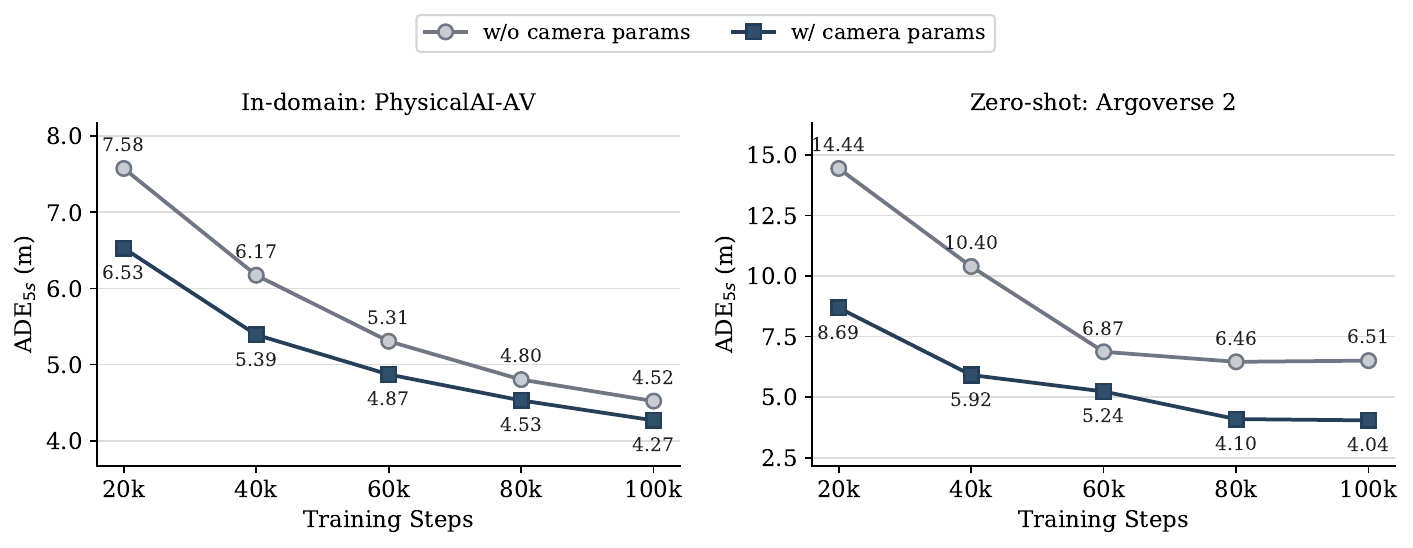}
    \caption{
    \textbf{Ablation on camera parameter inputs.}
    (a) Open-loop ADE Performance on PhysicalAI-AV, an in-domain dataset. (b) Zero-shot evaluation on Argoverse~2, a dataset excluded from training.
    }
    \label{fig:cam_ablation}
\end{figure}

\paragraph{Camera Geometry Encoding in Driving.}
We remove camera intrinsic and extrinsic inputs by replacing each view's ray encoding with the missing-calibration embedding, keeping all other settings identical to the baseline.
As shown in \autoref{fig:cam_ablation}, at 100k training steps the two models achieve comparable ADE$_{5\text{s}}$ on the in-domain dataset PhysicalAI-AV~\citep{physicalaiav} (4.27\,m vs.\ 4.52\,m).
On the zero-shot dataset Argoverse~2~\citep{argoverse2}, however, removing camera parameters increases ADE$_{5\text{s}}$ from 4.04 to 6.51\,m, while the zero-shot performance of the baseline (4.04\,m) remains on par with its in-domain performance (4.27\,m).
This indicates that, on in-domain data with fixed camera configurations, the model can implicitly memorize camera geometry through view embeddings, but this memorization does not transfer to new platforms.
Explicit ray encoding instead lets the model learn metric geometry referenced to the agent-centric frame, without relying on the pixel-to-space correspondence of a specific camera.

\begin{figure}[t]
    \centering
    \includegraphics[width=\linewidth]{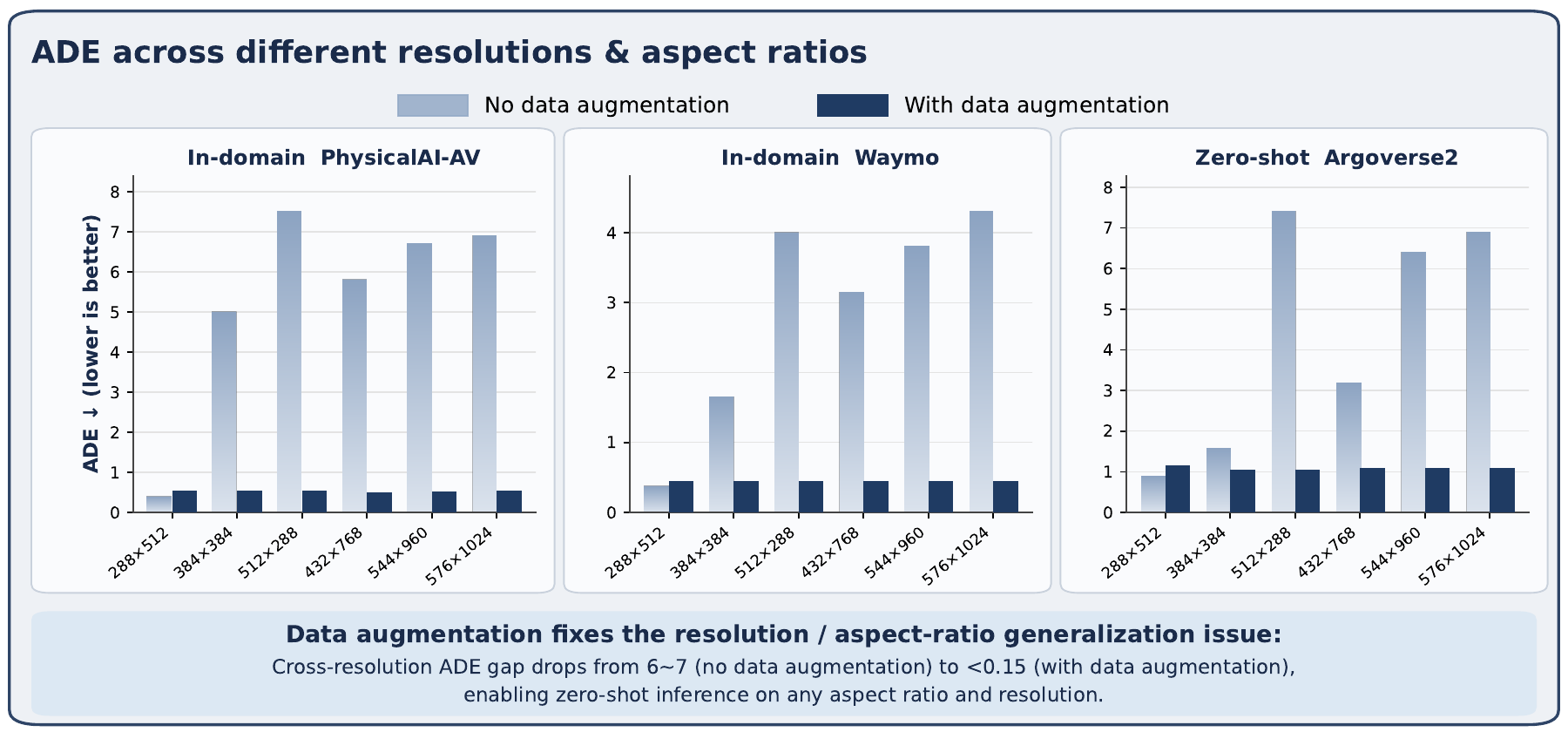}
    \caption{
    \textbf{ADE across resolutions and aspect ratios, with and without data augmentation.}
    PhysicalAI-AV and Waymo are in-domain datasets, while Argoverse~2 is a dataset for zero-shot evaluation, i.e., the model has never seen any data from Argoverse~2 during training.
    }
    \label{fig:resolution_ade}
\end{figure}

\paragraph{Resolution and Aspect-Ratio Augmentation.}
As shown in \autoref{fig:resolution_ade}, the model without augmentation performs normally only at its training resolution ($288 \times 512$) and degrades sharply at other resolutions and aspect ratios: the cross-resolution ADE range reaches 6--7\,m on PhysicalAI-AV and Argoverse~2, and about 3.9\,m on the Waymo Open Dataset~\citep{waymoopen}.
With augmentation methods, the ADE range falls below 0.15 on all three datasets across six resolutions, with aspect ratios covering 16:9, 1:1, and 9:16.
This invariance to input formats allows heterogeneous data to be used for pretraining at native resolutions, and removes the need for re-adaptation when deploying to new camera configurations.

\begin{figure}[!ht]
    \centering
    \includegraphics[width=\linewidth]{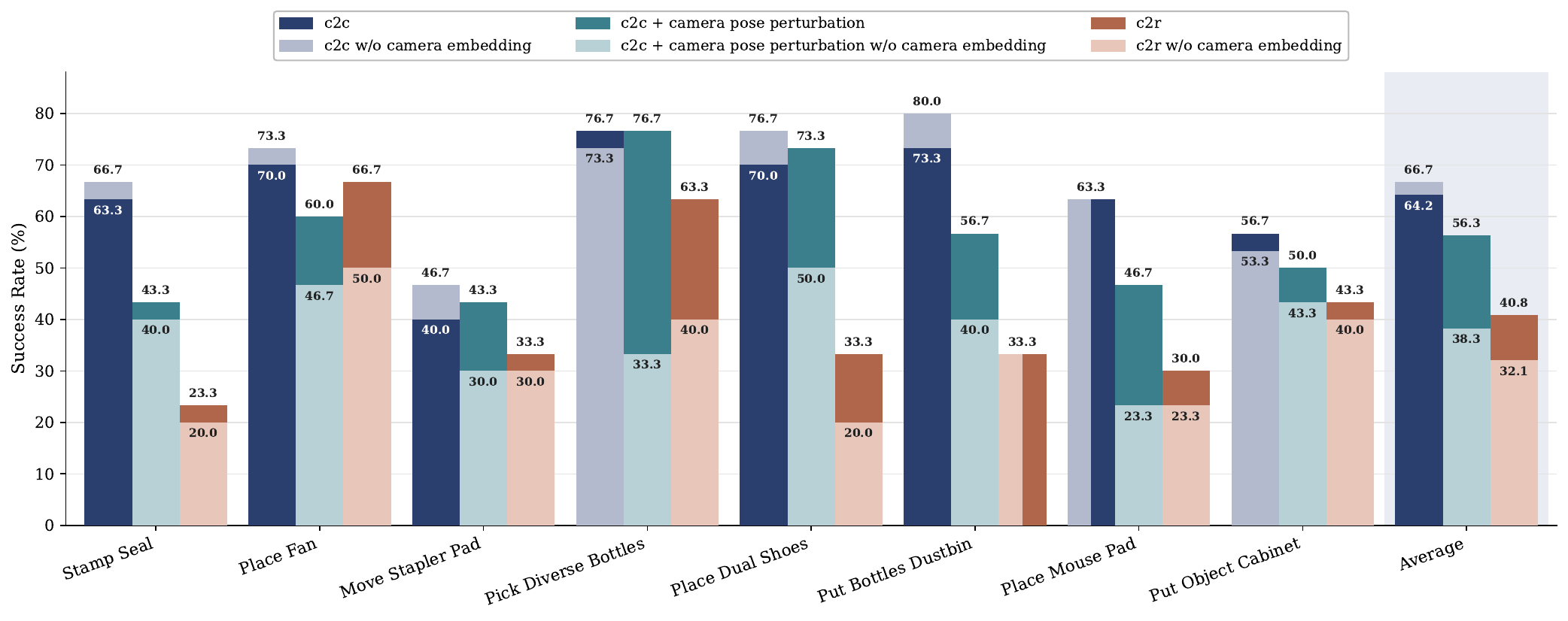} % TODO: confirm folder; extension omitted so .pdf or .png both work
    \caption{
    \textbf{Ablations on camera parameter inputs on RoboTwin~2.0.}
    We report success rates on 8 tasks and their average under Clean2Clean (c2c), Clean2Clean with camera pose perturbation, and Clean2Random (c2r). Dark bars denote the baseline with camera parameters, while light bars denote the model without camera parameters.
    }
    \label{fig:robotwin_cam_ablation}
\end{figure}

\paragraph{Camera Pose Robustness in Manipulation.}
We further examine the role of camera geometry encoding on RoboTwin~2.0~\citep{robotwin}.
The baseline is post-trained on the clean demonstrations from RoboTwin~2.0; the compared model uses exactly the same training configuration, except that the ray input is replaced with the missing-calibration embedding during post-training, so that camera intrinsics and extrinsics are no longer provided.
We select 8 tasks whose success rates under the Clean2Clean setting lie in the intermediate range, and evaluate about 30 episodes per task under each of three settings:
\begin{itemize}
  \item \textbf{Clean2Clean.} Training and testing on the clean demonstrations;
  \item \textbf{Clean2Clean with Camera Pose Perturbation.} Applying a random translation (at most 5\,cm) and a random rotation (at most 5$^\circ$) to the head camera, where the perturbation is determined by the episode seed so that both models face identical camera poses;
  \item \textbf{Clean2Random.} Testing on the randomized scenes, where the background, tabletop clutter, lighting, and table height vary randomly, and instructions unseen during training are used.
\end{itemize}
As shown in \autoref{fig:robotwin_cam_ablation}, under the Clean2Clean setting where camera poses match training, the two models achieve similar average success rates (64.2\% and 66.7\%), with no significant difference between them.
Under camera pose perturbation, the average success rate of the baseline drops only from 64.2\% to 56.3\%, whereas the model without camera parameters drops from 66.7\% to 38.3\%, with declines on all 8 tasks.
Under the Clean2Random setting, the average success rates of the baseline and the model without camera parameters are 40.8\% and 32.1\%, respectively.
This indicates that, when camera poses are fixed, the model can implicitly adapt to the fixed camera geometry from images, and camera parameter inputs bring limited gains; once camera poses deviate from the training distribution, explicit ray encoding allows the model to interpret images according to the actual camera poses and thus maintain manipulation performance, consistent with the conclusion on zero-shot cross-platform transfer in autonomous driving.

\subsubsection{Ablations on Training Objectives}
\label{sec:training_objectives}
\begin{figure}[t]
  \centering
  \includegraphics[width=\linewidth]{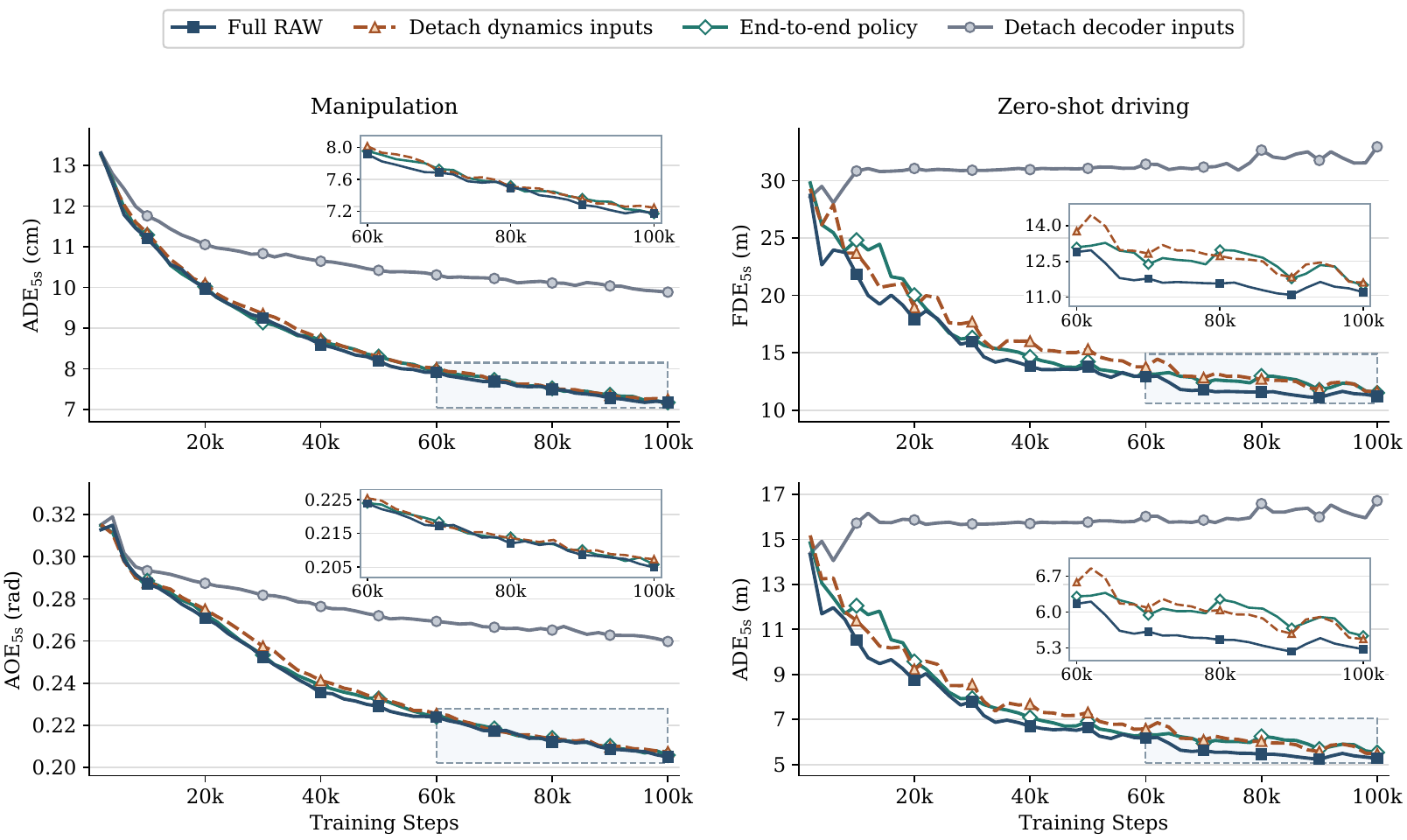}
  \caption{\textbf{Open-loop prediction errors over the first 100k training steps.}
  We evaluate manipulation (left) and zero-shot driving (right) every 2,000 steps.
  Insets magnify the three curves in the dashed boxes from 60k to 100k.}
  \label{fig:training_objectives}
\end{figure}

\begin{table}[!t]
  \centering
  \caption{\textbf{Median open-loop errors over the first 100k training steps.}
  Entries summarize the 50 checkpoint averages in~\autoref{fig:training_objectives}. Parentheses give the relative increase over Full RAW.
  Bold marks the lowest error in each column.}
  \label{tab:training_objectives}
  \small
  \setlength{\tabcolsep}{4pt}
  \renewcommand{\arraystretch}{1.1}
  \begin{tabular*}{\linewidth}{@{\extracolsep{\fill}}@{}lcccc@{}}
    \toprule
    \multirow{2}{*}{\textbf{Training Objective}} & \multicolumn{2}{c}{\textbf{Manipulation}} & \multicolumn{2}{c}{\textbf{Zero-Shot Driving}} \\
    \cmidrule(lr){2-3}\cmidrule(l){4-5}
    & \textbf{ADE$_{5\text{s}}$} (cm) $\downarrow$ & \textbf{AOE$_{5\text{s}}$} (rad) $\downarrow$ & \textbf{ADE$_{5\text{s}}$} (m) $\downarrow$ & \textbf{FDE$_{5\text{s}}$} (m) $\downarrow$ \\
    \midrule
    \textbf{Full RAW}      & \textbf{8.127} & \textbf{0.2278} & \textbf{6.426} & \textbf{13.403} \\
    Detach Dynamics Inputs & 8.260 (+1.64\%) & 0.2323 (+1.99\%) & 7.043 (+9.61\%) & 14.824 (+10.60\%) \\
    End-to-End Policy      & 8.259 (+1.63\%) & 0.2317 (+1.73\%) & 6.640 (+3.33\%) & 13.639 (+1.76\%) \\
    Detach Decoder Inputs  & 10.406 (+28.05\%) & 0.2714 (+19.16\%) & 15.769 (+145.39\%) & 31.062 (+131.74\%) \\
    \bottomrule
  \end{tabular*}
\end{table}

To isolate the contribution of each loss term and compare RAW against standard end-to-end policy pretraining under an identical architecture and training budget, we conduct an ablation study over the training objective in~\autoref{eq:training-objective}.
In \textbf{Full RAW}, action reconstruction, latent state prediction, and latent action prediction are optimized jointly: the inverse dynamics encoder infers the posterior latent action $\mathbf{a}_t = g_\psi(\mathbf{s}_t,\mathbf{s}_{t+1})$, both the forward dynamics predictor and the action decoder condition on $(\mathbf{s}_t,\mathbf{a}_t)$, and the latent action prior learns to predict $\mathbf{a}_t$ from $\mathbf{s}_t$ alone.
We compare Full RAW against three ablated variants:

\begin{itemize}
  \item \textbf{Detach Dynamics Inputs.} We apply stop-gradient to both inputs of the forward dynamics predictor, preventing $\mathcal{L}_{\mathrm{dynamics}}$ from updating the observation and inverse dynamics encoders while leaving action reconstruction and latent action prediction intact.

  \item \textbf{End-to-End Policy.} We retain the exact same observation encoder, latent action prior, and action decoder architectures, but disable the inverse dynamics encoder and $\mathcal{L}_{\mathrm{policy}}$, detach both inputs to the forward dynamics predictor, and feed the prior mean of $p_\theta(\mathbf{a}_t \mid \mathbf{s}_t)$ directly into the decoder. Consequently, $\mathcal{L}_{\mathrm{action}}$ alone trains the policy end to end from observations to physical actions.

  \item \textbf{Detach Decoder Inputs.} We retain all three objectives but stop gradients at both inputs to the action decoder. The decoder still learns to reconstruct the physical action chunk $\mathbf{u}_t$, but action-reconstruction gradients can no longer propagate back into either encoder.
\end{itemize}

\paragraph{Evaluation Protocol.}
All four models are trained from scratch using the same data-sampling distribution and learning-rate schedule.
In the first two variants, $\mathcal{L}_{\mathrm{dynamics}}$ still trains the forward dynamics predictor in isolation so that all models support multi-step latent rollouts at inference.
During evaluation, each model decodes actions from the prior mean and rolls the latent state forward using its learned dynamics.
We evaluate 50 checkpoints at 2,000-step intervals through step 100,000. As in Section~\ref{sec:pretraining_performance}, we use a 5\,s horizon and average each metric equally across validation sets within each domain (ADE and AOE for manipulation, ADE and FDE for driving).

\paragraph{Forward dynamics supervision improves zero-shot transfer.}
As shown in~\autoref{tab:training_objectives}, detaching the dynamics inputs increases median FDE and ADE by 10.60\% and 9.61\% on zero-shot driving, compared with more modest increases of 1.64\% in ADE and 1.99\% in AOE on manipulation.
Across the training trajectory, Full RAW achieves lower zero-shot driving FDE at 49 of 50 matched checkpoints and lower ADE at all 50 (\autoref{fig:training_objectives}).
This pronounced domain asymmetry indicates that gradients from latent state prediction encourage the encoders to capture predictive structure about future scene evolution that transfers effectively to unseen driving environments.

\paragraph{RAW outperforms end-to-end policy learning.}
Full RAW achieves lower median errors than the end-to-end policy across all four metrics, where the end-to-end baseline incurs 1.63\%--3.33\% higher error.
Across individual checkpoints, Full RAW yields lower manipulation ADE at 36 of 50 checkpoints and lower AOE at 43 of 50. On zero-shot driving, Full RAW yields lower FDE at 46 of 50 checkpoints and lower ADE at all 50.
Jointly optimizing latent dynamics and latent action prediction alongside action reconstruction therefore delivers consistent gains over purely supervised policy learning in both domains.

\paragraph{Action reconstruction is essential for shaping latent representations.}
Detaching the decoder inputs causes by far the severest degradation. On manipulation, median ADE rises from 8.127 to 10.406\,cm (+28.05\%) and median AOE from 0.2278 to 0.2714\,rad (+19.16\%). On zero-shot driving, median FDE more than doubles from 13.403 to 31.062\,m (+131.74\%), with driving ADE increasing by 145.39\%.
Even with a supervised action decoder, accurate open-loop control depends critically on allowing action-reconstruction gradients to flow back into the encoders, directly underscoring the value of action-centric representation learning.

\paragraph{Summary.}
Taken together, these ablations show that RAW's three objectives play complementary and indispensable roles. Action reconstruction gradients are critical for grounding the latent representations in physical control, while forward dynamics supervision injects predictive structure that substantially strengthens zero-shot transfer. Optimizing these objectives jointly within a unified latent-action framework consistently outperforms naive end-to-end policy learning under the same architecture and training budget.

\subsection{Qualitative Analysis}

\subsubsection{Pixel Reconstruction Probing from Frozen Representations}
\label{sec:pixel-reconstruction}

RAW pretraining relies solely on action reconstruction and latent prediction, without explicit pixel-level supervision.
To investigate what visual information emerges from the action-centric objective, we freeze all parameters of ORIGIN-0 and train an image decoder to reconstruct the corresponding RGB frame directly from the latent state $s_t$. Our goal is to probe the visual information retained in the representation rather than to maximize the perceptual quality of the reconstructions. To this end, we train the decoder solely with a pixel-wise mean squared error (MSE) loss, without propagating gradients back to WoT.

\paragraph{Decoder Design.}
The latent state $s_t$ consists of $N_s = 512$ tokens with no predefined spatial correspondence to image patches, precluding a direct token-to-patch mapping. % TODO: replace with the bib key of reference [25]
Specifically, we partition the output image into non-overlapping $16 \times 16$ patches and associate each patch with a query formed by adding a learnable embedding to a 2D positional encoding. This yields a grid of $18 \times 32$ queries for an output resolution of $288 \times 512$. The decoder consists of 8 transformer blocks, each comprising a cross-attention layer, a self-attention layer, and a SwiGLU feed-forward network, with width $C = 1024$, 16 attention heads, and Pre-RMSNorm. A final RMSNorm followed by a linear projection maps each query to a $16 \times 16 \times 3$ RGB patch. The training objective is the mean squared error in the $[-1, 1]$ pixel space:
\begin{equation}
    \mathcal{L}_{\text{pix}} = \frac{\sum_{t} m_{t} \left\Vert D_{\text{img}}\big(\mathrm{sg}(s_{t})\big) - x_{t} \right\Vert_{2}^{2}}{\sum_{t} m_{t}},
\end{equation}
where $D_{\text{img}}$ denotes the image decoder, $\mathrm{sg}(\cdot)$ is the stop-gradient operator, $x_t$ is the ground-truth RGB frame, and $m_t $ is a binary mask that excludes padded frames. The training data comprise a mixture of nuPlan, PhysicalAI-AV, and Waymo. Each sample contains 15 frames at a resolution of $288 \times 512$, sampled at 0.5s intervals. The decoder is trained using AdamW with a learning rate of $10^{-4}$ and a weight decay of 0.01. The learning rate schedule consists of a 1k-step warmup followed by 100k steps of cosine decay.

\autoref{fig:pixel} presents pixel reconstructions from the frozen latent state across nuPlan, PhysicalAI-AV, and Waymo. Each pair shows the ground-truth frame and its reconstruction result. Despite the absence of pixel-level supervision during the pretraining stage, the reconstruction results preserve a wide range of visual cues relevant to driving:

\begin{figure}[!t]
    \centering
    \includegraphics[width=\linewidth]{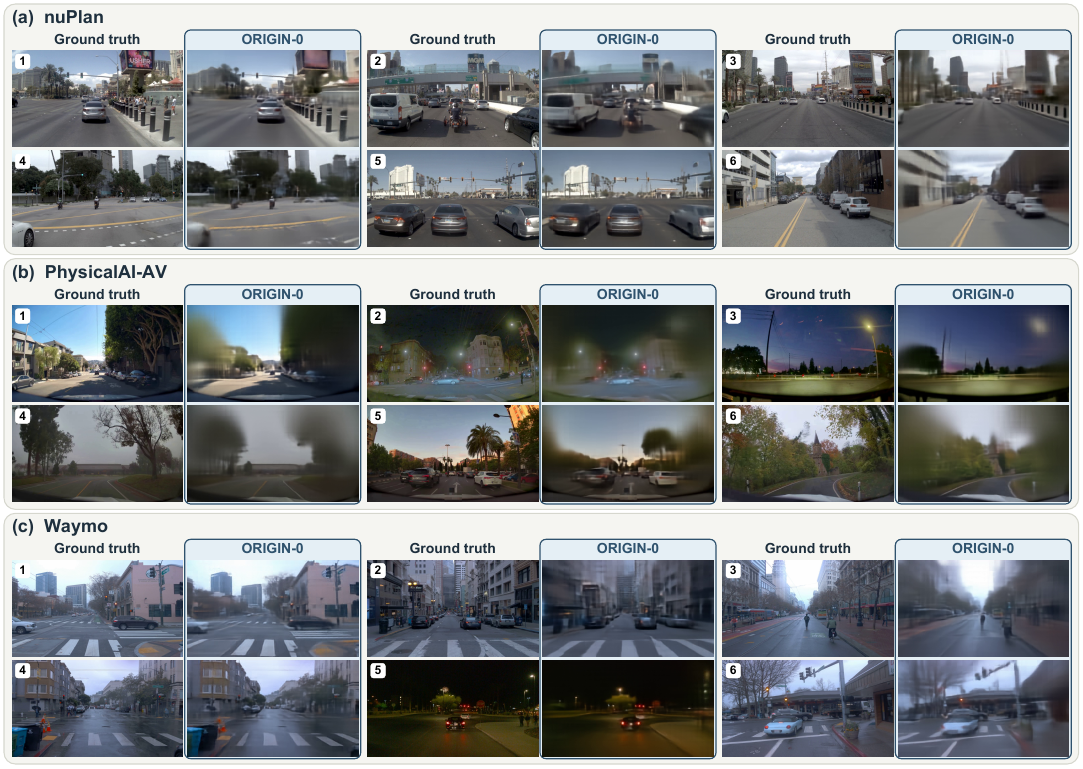}
    \caption{
    \textbf{Pixel decoding from the frozen representations of ORIGIN-0.}~Qualitative results on (a) nuPlan, (b) PhysicalAI-AV, and (c) Waymo. Each pair shows the ground-truth RGB frame (left) and its reconstruction decoded from the latent state $s_t$ (right).
    }
    \label{fig:pixel}
\end{figure}

\begin{itemize}
    \item \textbf{Traffic Participants.}
    Leading vehicles, adjacent vehicles, and vehicles at intersections are all recovered, with consistent positions, scales, and colors. The white van and the black sedan on the right in \autoref{fig:pixel}~(a.2), the three vehicles stopped side by side before the stop line in \autoref{fig:pixel}~(a.5), and the light-blue convertible making a turn in \autoref{fig:pixel}~(c.6).
    Vulnerable road users are preserved as well: the two motorcycles at the intersection in \autoref{fig:pixel}~(a.4), the cyclist in the bike lane and the pedestrian in the middle of the road in \autoref{fig:pixel}~(c.3), and the pedestrian crossing the street with an umbrella in the rain in \autoref{fig:pixel}~(c.4) all have clear contours and correct positions in the reconstructions.
    In contrast, in \autoref{fig:pixel}~(c.5), the distant pedestrians, who pose no conflict with the ego vehicle, are blurred out in the reconstruction, while the leading vehicle in the same scene is clearly recovered.
    % This indicates that the representation does not treat all traffic participants equally, but automatically determines which elements matter more for driving in the current scene.
    \item \textbf{Road Structure.}
    The geometry of lane markings, crosswalks, and curbs is fully recovered, including the double yellow lines and curves in \autoref{fig:pixel}~(a.6) and \autoref{fig:pixel}~(b.6), and the crosswalks in \autoref{fig:pixel}~(c.1) and \autoref{fig:pixel}~(c.2).
    The ground arrows indicating driving directions remain recognizable in \autoref{fig:pixel}~(b.5); the roadside bollards (\autoref{fig:pixel}~(a.1) and \autoref{fig:pixel}~(a.3)) and construction cones (\autoref{fig:pixel}~(c.4)) also appear one by one in the reconstructions.
    \item \textbf{Traffic Signals.}
    The positions and colors of traffic lights are preserved: the row of traffic lights spanning the intersection in \autoref{fig:pixel}~(a.6), the red light at the nighttime intersection in \autoref{fig:pixel}~(b.2), the yellow light in \autoref{fig:pixel}~(c.6), and the stop sign at night in \autoref{fig:pixel}~(c.5) can all be identified in the reconstructions. Conversely, traffic lights that are irrelevant to the ego vehicle's behavior are largely suppressed in the reconstructions. Examples include the pedestrian signals in \autoref{fig:pixel}~(c.1) and \autoref{fig:pixel}~(c.4), and the red light on the left side of \autoref{fig:pixel}~(b.2).

\end{itemize}
Another category of content is systematically smoothed out in the reconstructions: the foliage textures of roadside tree canopies (\autoref{fig:pixel}~(b.1) and \autoref{fig:pixel}~(b.4)), the window grids of building facades (\autoref{fig:pixel}(c.2)), the text on billboards and signs (\autoref{fig:pixel}~(a.1) and \autoref{fig:pixel}~(a.3)), license plates (\autoref{fig:pixel}(a.5)), and reflections on the windshield (\autoref{fig:pixel}(b.3)). 
These high-frequency details occupy a large number of pixels but contribute little to planning driving actions.
Since the decoder has sufficient capacity to fit these textures, this trade-off originates from $s_t$ itself.
RAW only requires the representation to reconstruct actions and predict future latent states; under the limited capacity of $N_s \times C$, the model spontaneously allocates capacity to action-relevant elements and discards action-irrelevant appearance details, consistent with our motivation in Section~\ref{sec:ssl}.
No pixel, geometric, or semantic supervision is used throughout this process; the action-centric compression emerges naturally from the training objective.

High-frequency details account for a substantial fraction of the image yet offer limited information for decision-making. 
The selective preservation of visual information suggests that ORIGIN-0 prioritizes action-relevant scene elements over fine-grained appearance details. By jointly reconstructing actions and predicting future latent states, RAW encourages action-centric visual compression to emerge naturally, without explicit pixel-level or semantic supervision during pretraining.

\subsubsection{Depth Probing from Frozen Representations}
Physical interaction requires perceiving the geometric structure of surrounding scenes and anticipating how the scene will change based on the motion. Although RAW pretraining involves no explicit depth supervision, its joint objectives of action reconstruction and latent prediction encourage the representation to capture spatial relationships and their temporal evolution. To examine the geometric information retained in the latent state $s_t$, we freeze all parameters of ORIGIN-0 and train a lightweight decoder to predict both current and future depth maps. For a comparison, we use the DINOv3 ViT-S+/16 encoder as a reference. Both frozen encoders receive the same RGB history of up to 15 frames from the main camera and five from each wrist camera, sampled at 1 s intervals. The ORIGIN-0 probe reads the 512 latent state tokens at $t$, while the DINOv3 probe reads the final-layer patch tokens of all input images.

Both probes follow the architecture described in Section~\ref{sec:pixel-reconstruction}, with the number of cross-attention layers reduced from eight to two. Each probe is conditioned on the target camera and temporal offset, allowing a single decoder to predict depth maps across different viewpoints and temporal horizons. We train both probes on RoboDojo demonstrations using an $L_1$ loss on log depth over pixels with valid ground truth. Each training sample provides supervision for the current frame and two future frames, with temporal offsets sampled uniformly from $(0, 0.5]$~s and $(0.5, 1.0]$~s, respectively.

\begin{figure}[!t]
  \centering
  \includegraphics[width=\linewidth]{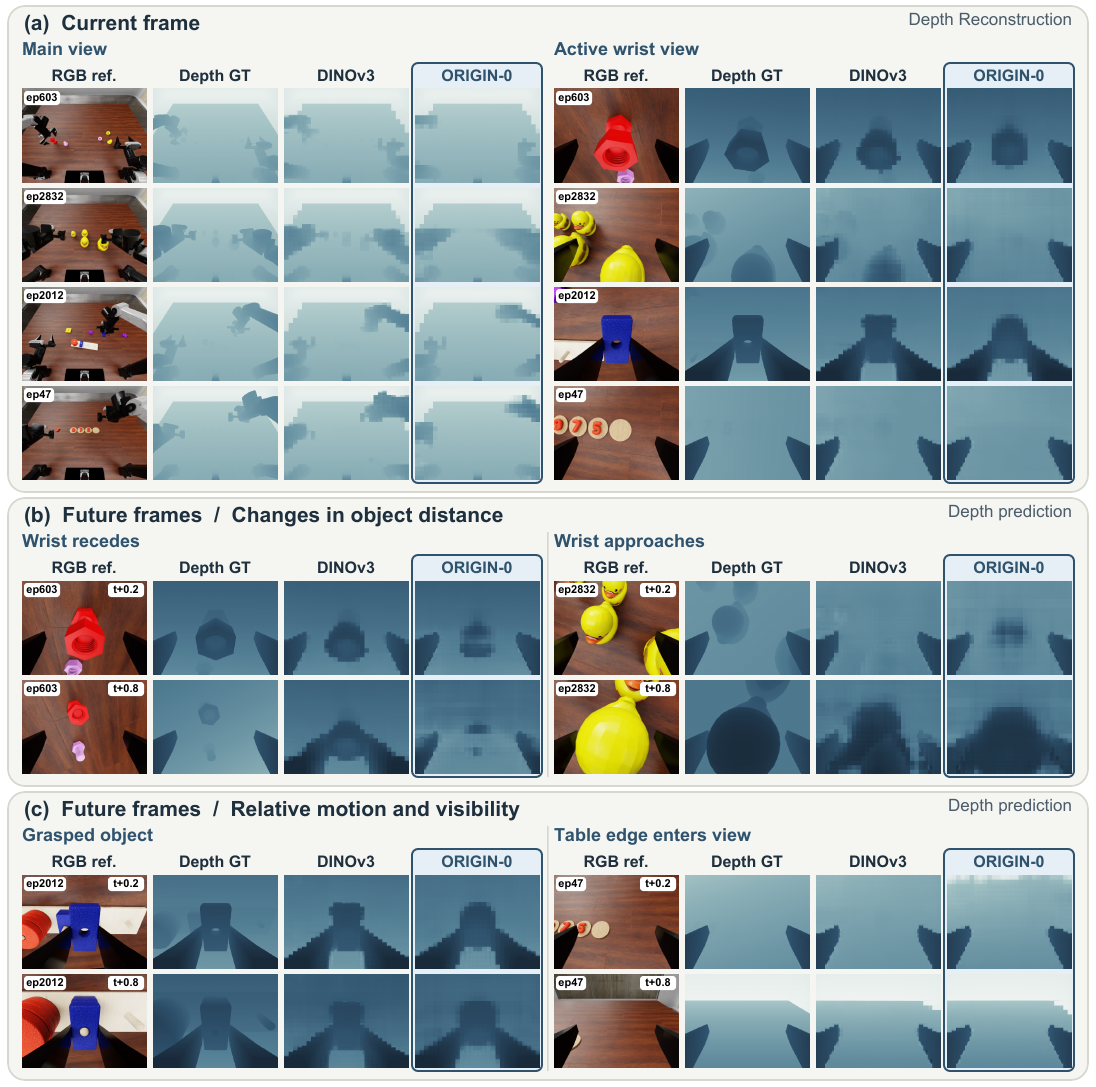}
  \caption{\textbf{Depth probing of ORIGIN-0.}
(a) Current-frame depth reconstruction. (b) Future depth prediction under different directions of wrist motion, as the gripper moves away and approaches the target.
(c) Future depth prediction involving relative motion between a grasped object and its surroundings and the emergence of a previously unseen table edge. In (b) and (c), the top and bottom rows correspond to $t+0.2$~s and $t+0.8$~s, respectively.}
  \label{fig:depth-probe}
\end{figure}

\autoref{fig:depth-probe} present depth predictions on four held-out manipulation sequences involving substantial wrist motion. Given observations only up to time $t$, both probes predict depth maps at $t$, $t+0.2$~s, and $t+0.8$~s. As the wrist cameras move with the grippers, the resulting changes in viewpoint provide a natural setting for examining how well the frozen representations capture scene geometry and its temporal evolution.

\begin{itemize}
    \item \textbf{Current Scene Geometry.}
    \autoref{fig:depth-probe}~(a) shows that both probes recover the overall geometric structure of the scene in both the main and wrist views. In the main view, they capture the spatial layout of the tabletop, the robot arms, and the surrounding background. In the wrist views, both probes distinguish the red nut from the underlying tabletop, recover the relative depth of the gripper fingers and the tabletop during doll sorting, and localize the blue toy piece held between the fingers. They also recover the nearly uniform depth of the tabletop around the digit tiles.
    \item \textbf{Changes in Object Distance.} \autoref{fig:depth-probe}~(b) illustrates two opposite directions of wrist motion. The left wrist retreats from the red nut, nearly doubling the distance to the visible surfaces within 0.8~s. The ORIGIN-0 probe captures this increase in depth, whereas the DINOv3 prediction remains close to the current depth map. The right wrist approaches the yellow doll, which gradually fills the wrist view. Both probes capture the decreasing distance to the doll and the increasing spatial extent between the gripper fingers.
    \item \textbf{Changes in Background Depth.}
    Beyond the objects being manipulated, both probes also recover the depth of surrounding surfaces and anticipate how it changes with wrist motion. In~\autoref{fig:depth-probe}~(c) left, the gripper carries a blue toy piece toward the stacking base. Both probes predict a nearly constant depth for the grasped piece while capturing the decreasing depth of the surfaces behind it as the gripper approaches the base. In~\autoref{fig:depth-probe}~(c) right, the wrist moves away from the row of digits, gradually revealing the far edge of the table and the distant background. By $t+0.8$~s, both probes accurately predict the location of the table edge and the sharp depth discontinuity beyond it, even though the edge is outside the wrist view at $t$.
\end{itemize}

% \begin{figure}[H]
%   \centering
%   \includegraphics[width=\linewidth]{assets/depth-probe/ep2832.pdf}
%   \caption{\textbf{Sorting nesting dolls (RoboDojo ep2832-frame472).}
%   The right wrist approaches the yellow nesting doll.}
%   \label{fig:depth-2832}
% \end{figure}

% \begin{figure}[H]
%   \centering
%   \includegraphics[width=\linewidth]{assets/depth-probe/ep2012.pdf}
%   \caption{\textbf{Stacking a toy piece (RoboDojo ep2012-frame575).}
%   The right gripper carries the blue toy piece toward the stacking base.}
%   \label{fig:depth-2012}
% \end{figure}

% \begin{figure}[H]
%   \centering
%   \includegraphics[width=\linewidth]{assets/depth-probe/ep47.pdf}
%   \caption{\textbf{Arranging digits (RoboDojo ep47-frame529).}
%   The right wrist pulls back, revealing the far edge of the table and the distant background.}
%   \label{fig:depth-47}
% \end{figure}

Through WoT, ORIGIN-0 compresses a history of multi-view RGB observations into a single latent state $s_t$ consisting of 512 tokens. Despite using only 512 latent tokens compared with 14,700 patch tokens for DINOv3, the ORIGIN-0 probe yields qualitatively comparable depth predictions across the examples. The latent state retains both the geometric structure of the current scene and cues about how it evolves over time. These findings suggest that jointly reconstructing actions and predicting future latent states encourages ORIGIN-0 to learn spatiotemporal representations essential for physical interaction.

\begin{figure}[!b]
  \centering
  \includegraphics[width=\linewidth]{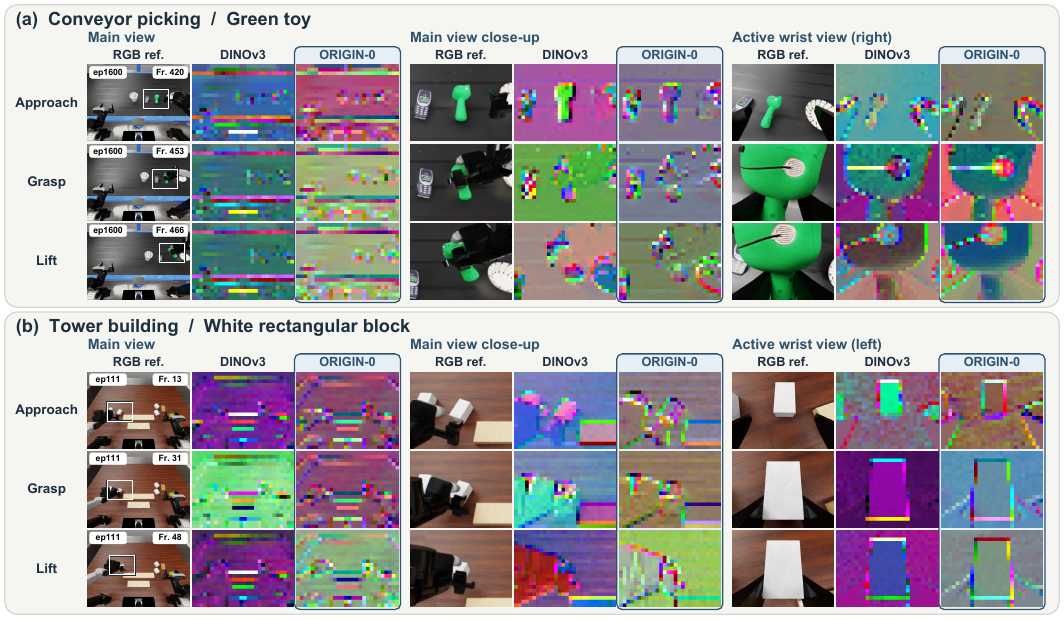}
  \caption{\textbf{PCA visualization of patch embeddings: Object contours.}
(a)~Conveyor picking with a green toy.
(b)~Tower building with a white rectangular block. Both models reveal increasingly detailed object contours as the objects occupy more patches, and ORIGIN-0 emphasizes the boundaries. White boxes indicate the regions used for close-ups.}
  \label{fig:pca}
\end{figure}
\subsubsection{PCA Analysis of Patch Embeddings}
ORIGIN-0 learns visual representations from scratch through action-centric pretraining, without relying on a pretrained visual encoder or explicit pixel-level supervision. To investigate how low-level visual features emerge under this objective, we examine the patch embeddings of ORIGIN-0 using principal component analysis~(PCA), with DINOv3 as a reference. We extract the patch embeddings, such that each embedding depends solely on the pixels within its corresponding patch..

\begin{figure}[!t]
  \centering
  \includegraphics[width=\linewidth]{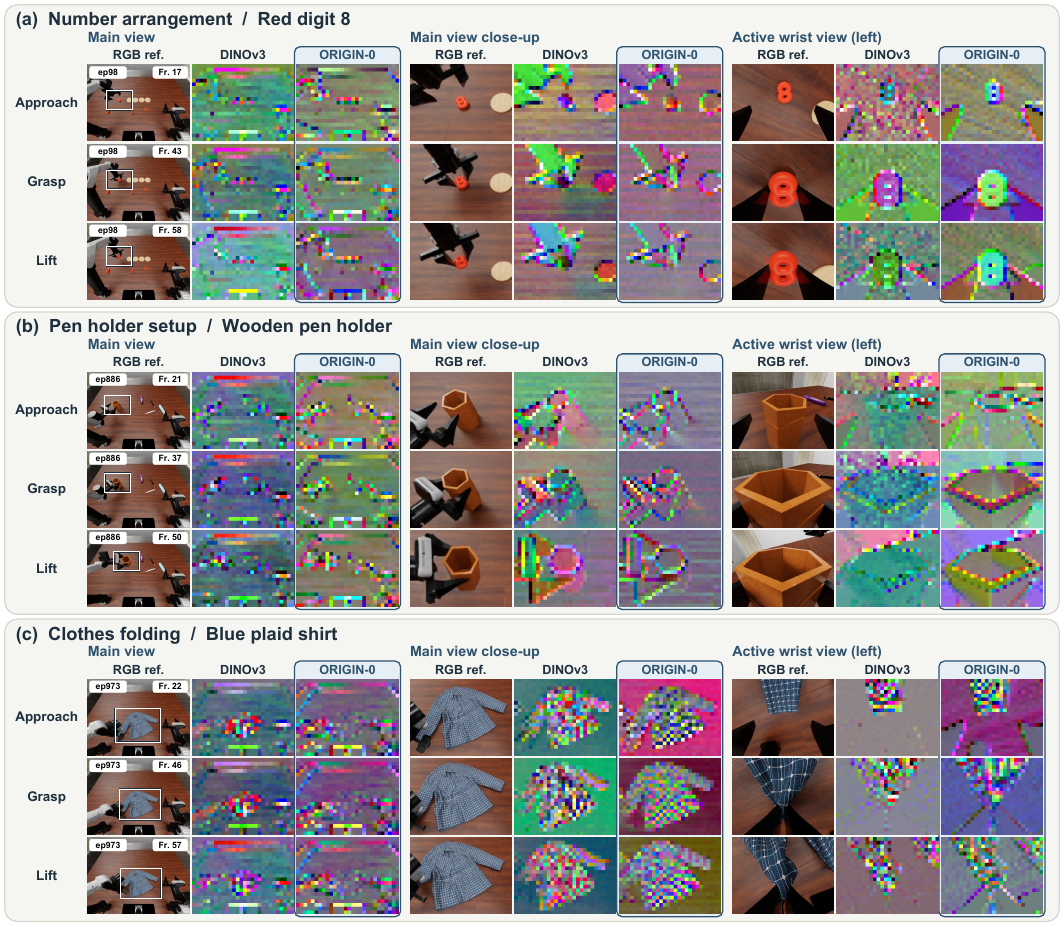}
  \caption{\textbf{PCA visualization of patch embeddings: Fine-grained geometry and texture.}
(a) Number arrangement with a red digit eight.
(b) Pen holder setup with a wooden pen holder.
(c) Clothes folding with a blue plaid shirt.
The PCA maps reveal fine-grained visual structures, including the two openings of the digit eight, the polygonal rim of the pen holder, and local texture variations in the plaid fabric.
Each PCA map is computed independently, so colors are not directly comparable across panels.}
  \label{fig:pca_2}
\end{figure}

DINOv3 ViT-S+/16 and ORIGIN-0 receive identical $448 \times 336$ RGB images with model-specific normalization. Both models use non-overlapping $16 \times 16$ patches, yielding a $28 \times 21$ grid of 384- and 1,024-dimensional patch embeddings, respectively. From each of 38 RoboDojo trajectories, we select one frame at each of three manipulation stages (approach, grasp, and lift), yielding 114 frames. \autoref{fig:pca} and~\autoref{fig:pca_2} show five examples that cover objects of different sizes, shapes, and textures. In each figure, rows correspond to the three stages, and columns are grouped into the main view, a target-centered close-up, and the wrist view of the active arm. The close-up is cropped from the original main-view image, upsampled to the input resolution, and encoded independently by both models. The qualitative analysis focuses on two complementary aspects of the visual information captured by the patch embeddings:

\begin{itemize}
    \item \textbf{Object Contours across Scales.}
    Both models reveal the overall shape of small objects more clearly as the objects occupy more patches. The green toy in \autoref{fig:pca}~(a) spans only a few patches in the main view. In the close-up, both models distinguish its broad head from its narrow handle. The white block in \autoref{fig:pca}~(b) retains its rectangular outline in both models across all three stages. DINOv3 shows stronger contrast between the face of the block and the background, while ORIGIN-0 highlights the edges of the block.
    \item \textbf{Fine-Grained Geometry and Texture.}
    The close-up and wrist views reveal both internal contours and surface patterns. In \autoref{fig:pca_2}~(a), the two openings in the red digit eight are difficult to resolve in the main view but clearly visible in both models' wrist-view PCA maps. During grasping and lifting, ORIGIN-0 traces the front edge of the wooden pen holder's polygonal rim particularly clearly (\autoref{fig:pca_2}~(b)). Both models also capture the shirt's repeated plaid pattern in the close-up and show how the pattern changes as the fabric folds between the gripper fingers
    (\autoref{fig:pca_2}~(c)).
\end{itemize}

Across these five examples, ORIGIN-0 and DINOv3 exhibit qualitatively similar spatial patterns at the patch embedding layer, including object contours, fine-grained geometric structures, and surface textures. Despite these similarities, the two models differ in the relative prominence of object boundaries and interior regions in their leading principal components.

\subsection{Real-World Deployment: Zero-Shot Transfer across Tasks, Scenarios, and Embodiments}
We deploy ORIGIN-0 on two types of real-world tasks, including wheeled-legged robot navigation and robotic arm manipulation, to examine whether the pretrained representation and the generalist action interface transfer to real hardware in a \textit{zero-shot} manner.

\begin{figure}[H]
    \centering
    \includegraphics[width=\linewidth]{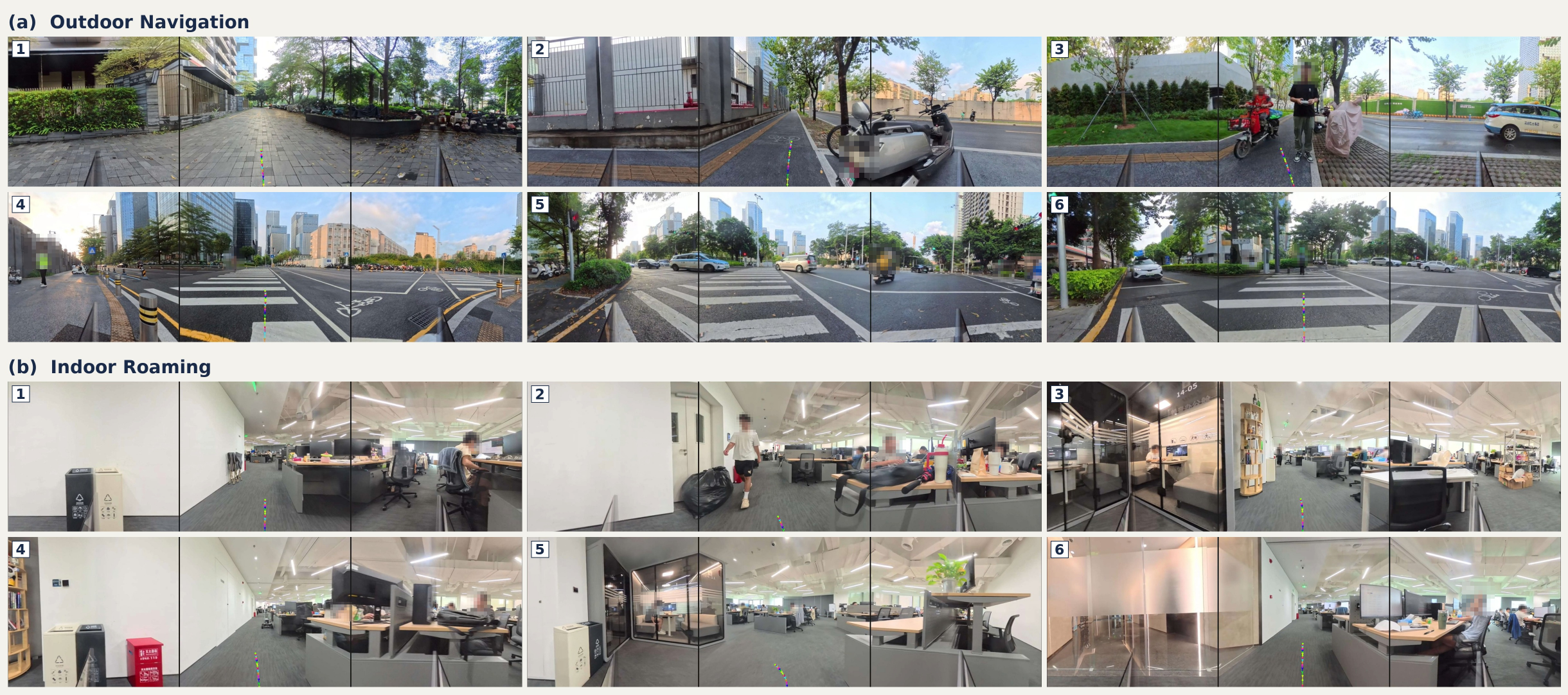}
    \caption{
    \textbf{Real-world navigation deployment of ORIGIN-0 on Unitree Go2-W.}
    (a) Outdoor navigation. (b) Indoor roaming.
    Each panel shows the left, front, and right camera views from left to right, and the colored dotted line in the front view is the trajectory predicted by the model.
    Faces and license plates have been blurred.
    }
    \label{fig:real_nav}
\end{figure}

\paragraph{Mobile Navigation.}
The navigation platform is a Unitree Go2-W wheeled-legged robot.
The onboard controller of the robot handles low-level motion control and provides proprioceptive states; ORIGIN-0 runs on a computing unit mounted on the back of the robot (a single NVIDIA RTX 5090), with all computation performed on board.
Visual input comes from an external Insta360 X5 panoramic camera, whose panoramic image is split into left, front, and right views before being fed to the model; task instructions are given as goal points and navigation maps.
The model outputs future spatial trajectories in the agent-centric frame, which are executed by the onboard controller.
We test the robot in two types of scenarios: outdoor roads and an indoor office area.
As shown in \autoref{fig:real_nav}(a), in outdoor scenes, ORIGIN-0 autonomously cruises along sidewalks and bike lanes (\autoref{fig:real_nav}(a)1), steers around parked electric scooters on the roadside (\autoref{fig:real_nav}(a)2), yields in time to pedestrians and electric scooters ahead (\autoref{fig:real_nav}(a)3), and recognizes traffic lights at intersections and crosses the street along crosswalks (\autoref{fig:real_nav}(a)4--6), finally reaching the goal point.
As shown in \autoref{fig:real_nav}(b), in the indoor office area, ORIGIN-0 moves between workstations, glass booths, and narrow corridors, and avoids oncoming pedestrians (\autoref{fig:real_nav}(b)2).

\begin{figure}[t]
    \centering
    \includegraphics[width=\linewidth]{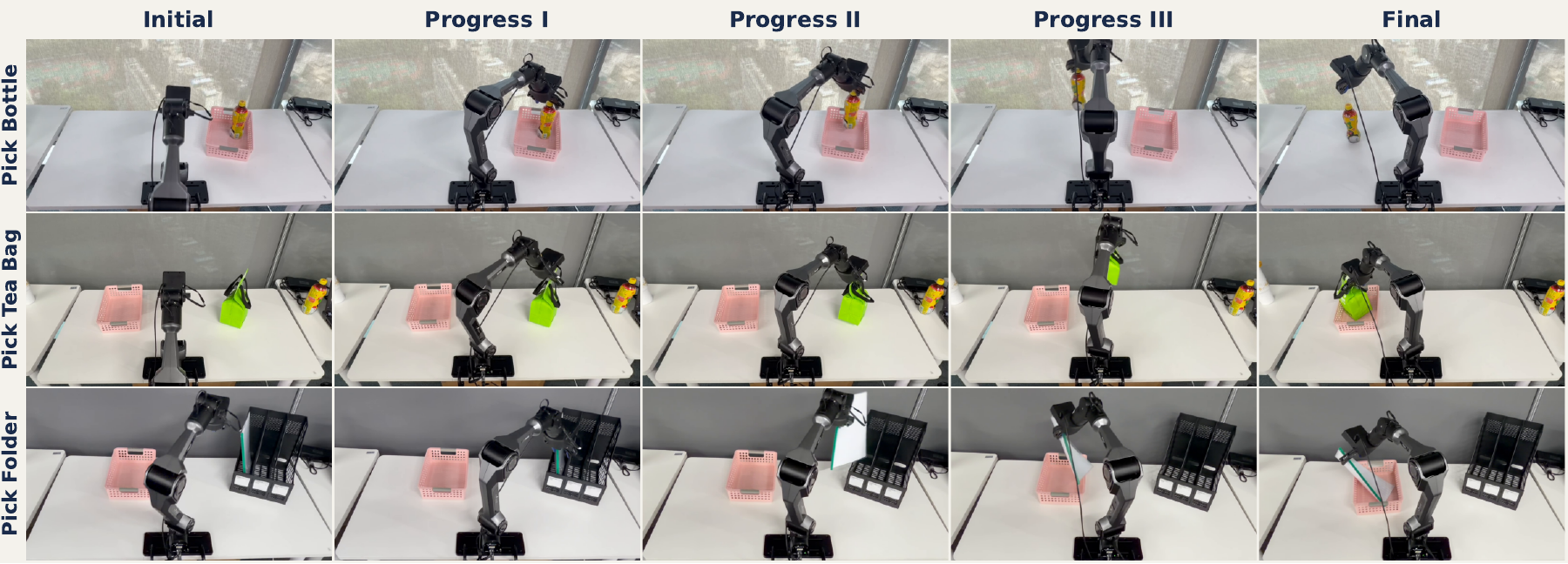}
    \caption{
    \textbf{Zero-shot manipulation deployment of ORIGIN-0 on the PiPER robotic arm.}
    Each row corresponds to one task, showing the initial state, three intermediate stages, and the final state from left to right.
    The images are taken from a third-person view for illustration only; the model receives only wrist-camera images.
    }
    \label{fig:real_piper}
\end{figure}

\paragraph{Robotic Arm Manipulation.}
The manipulation platform is an AgileX PiPER six-axis robotic arm equipped with a DAS Gripper V4 as the end effector.
The visual input of the model comes only from the wrist-mounted fisheye camera on the gripper (native resolution $1600 \times 1296$, 30\,FPS), without any third-person view, and is resized to $320 \times 400$ before being fed to the model.
Actions are output as joint targets, i.e., the 6-dimensional absolute joint angles of PiPER plus a 1-dimensional gripper command; inference runs on a PC equipped with an NVIDIA RTX 5090.
We directly deploy the pretrained model without training on any data collected on this platform, i.e., in a zero-shot manner.
The evaluation includes three tasks: taking a plastic bottle out of a storage basket and placing it on the table, putting a milk tea bag into the storage basket, and taking a folder out of a file rack and putting it into the storage basket.
As shown in \autoref{fig:real_piper}, ORIGIN-0 completes all three tasks in the zero-shot setting using only the wrist-mounted fisheye view.

% Describe the experimental setup and report results. Reference tables and
% figures with \verb|\autoref{tab:example}| and \verb|\autoref{fig:example}|.
\section{Conclusion}
\label{sec:conclusion}

In this work, we revisited a foundational question for Physical AI: what learning principle and model architecture can unlock true scaling in the physical world? Rather than inheriting Digital AI's language-first or pixel-generation assumptions, we proposed \textbf{Representation-Action-World (RAW)} learning---an action-centric, pixel-free joint-embedding predictive paradigm that unifies representation learning, world modeling, and policy pretraining in latent space. Paired with the physics-native \textbf{World Transformer (WoT)} backbone and a universal data engine spanning 28,000 hours of driving, manipulation, navigation, and egocentric data, this formulation gives rise to \textbf{ORIGIN-0}. Trained entirely from scratch, in a single stage, and without knowledge distillation, ORIGIN-0 demonstrates at a compact 1B-parameter scale that an end-to-end JEPA can move beyond toy domains to achieve frontier performance across diverse autonomous driving and embodied benchmarks, establishing a shared System-1 foundation across heterogeneous tasks and embodiments.

As its name suggests, ORIGIN-0 represents an initial milestone along a broader scaling trajectory. Looking ahead, three directions are particularly promising: (i)~scaling both model capacity and the closed-loop data flywheel well beyond 1B parameters and 28,000 hours, unlocking the vast reservoir of action-free real-world and internet videos; (ii)~coupling ORIGIN-0's fast, physics-native System-1 execution and latent-space imagination with System-2 reasoning and reinforcement learning post-training for long-horizon, open-ended tasks; and (iii)~expanding unified control to richer dexterous, mobile-manipulation, and whole-body humanoid embodiments in unstructured physical environments. We hope that RAW learning and ORIGIN-0 provide a clean, scalable starting point toward generalist physical intelligence.

\clearpage

\section*{Author List}

\noindent\textbf{Core Contributors:} 
Zikang~Zhou\textsuperscript{*,$\diamond$,$\dagger$}, Chantong~Wang\textsuperscript{*}, Hongxin~Chen\textsuperscript{*}, Liang~Zhong\textsuperscript{*}, Yangxin~Wu\textsuperscript{*}, \\
Ruixiang~Sun\textsuperscript{*}, Yiming~Wan, Bin~Zhang, Yi~Sun, Kai~Liang, Ruoyu~Chen, Hua~Hu\textsuperscript{$\ddagger$}, Xingtai~Gui\textsuperscript{$\ddagger$}

\vspace{0.6em}
\noindent\textbf{Contributors} {\small\textit{(ordered alphabetically)}}: 
Chuangrong~Chen, Jianming~Li, Hao~Sun, Haokun~Wang, Linjunhao~Xiao, Lu~Zhang, Wei~Zhang, Zhaoyuan~Zou

\vspace{0.6em}
\noindent\textbf{Advisors:} 
Zichao~Guo, Peiliang~Li\textsuperscript{$\dagger$}, Xiaozhi~Chen

\vspace{0.8em}
\noindent\rule{0.35\linewidth}{0.4pt}
\vspace{0.3em}

\noindent{\footnotesize
\textsuperscript{*}Equal Contribution \quad
\textsuperscript{$\diamond$}Project Lead \quad
\textsuperscript{$\dagger$}Corresponding Authors \quad
\textsuperscript{$\ddagger$}Research Interns at ZYT
}

\clearpage
\bibliographystyle{assets/plainnat}\bibliography{references}
\clearpage\appendix\renewcommand{\thesection}{\Alph{section}}
% \section*{Appendix}
% \input{section/appendix_content.tex}
\end{document}